\PassOptionsToPackage{table}{xcolor}
\documentclass{article} 
\usepackage[T1]{fontenc}
\usepackage{iclr2027_conference,times}

\usepackage{amsmath,amssymb,bm}
\usepackage{booktabs,tabularx,array,longtable}
\usepackage{graphicx,xcolor}
\usepackage{float}
\usepackage{placeins}
\usepackage{url}
\usepackage{microtype}
\usepackage{enumitem}
\usepackage{multirow}

\definecolor{rowgray}{RGB}{242,242,242}
\arrayrulecolor{black}
\newcommand{\iqabest}[1]{\textbf{\textcolor{red}{#1}}}
\newcommand{\iqasecond}[1]{\underline{\textcolor{blue}{#1}}}

\usepackage[pagebackref=false,breaklinks=true,colorlinks,bookmarks=false,citecolor=blue,linkcolor=blue,urlcolor=blue]{hyperref}

\providecommand{\iqabest}[1]{\textcolor{red}{\textbf{#1}}}
\providecommand{\iqasecond}[1]{\textcolor{blue}{\textbf{#1}}}
\newcommand{\dimid}[1]{{\ttfamily\footnotesize #1}}
\newcolumntype{Y}{>{\raggedright\arraybackslash}X}

\newcommand{\fixedfigure}[3]{%
  \begin{minipage}[c][#2][c]{#1}\centering
  \IfFileExists{#3}{\includegraphics[width=\linewidth,height=#2,keepaspectratio]{#3}}{%
    \fbox{
    \parbox[c][\dimexpr#2-2\fboxsep-2\fboxrule\relax][c]{\dimexpr\linewidth-2\fboxsep-2\fboxrule\relax}{\centering\small\textbf{Figure placeholder}\\[3pt]\texttt{\detokenize{#3}}}}}%
  \end{minipage}}

\title{OASIS: An Open-dimension Assessment System for Image Scoring via Definition-Driven Visual Evidence Learning}

\author{%
\textbf{Chenghao Li}\textsuperscript{2,*} \quad
\textbf{Liangjiang Chen}\textsuperscript{2,*} \quad
\textbf{Yasong Wang}\textsuperscript{1,*} \\
\textbf{Xiwei Zhang}$^{3,\ddagger}$ \quad
\textbf{Kunming Luo}\textsuperscript{4} \quad
\textbf{Fanman Meng}\textsuperscript{2} \quad
\textbf{Lei Xie}$^{1,\dagger}$ \quad\\
{\small \textsuperscript{1}Southeast University} \\
{\small \textsuperscript{2}University of Electronic Science and Technology of China} \\
{\small \textsuperscript{3}MY Capital} \\
{\small \textsuperscript{4}The Hong Kong University of Science and Technology}
}
\iclrfinalcopy

\begin{document}

\maketitle
\begingroup
\renewcommand{\thefootnote}{}
\footnotetext{$^{*}$Equal contribution; \quad
$^{\ddagger}$Project mentor; \quad
$^{\dagger}$Corresponding author: Lei Xie,
\texttt{[leixie@seu.edu.cn]}.}
\endgroup
\begin{abstract}
Image filtering and vision-system monitoring require application-specific criteria that may change after an assessment model has been trained. However, models trained for predefined assessment objectives offer limited flexibility when new criteria are introduced. To address this limitation, we study open-dimension image scoring, in which a model predicts a continuous score from an image and a natural-language evaluation definition. The focus is on criteria not used as scoring targets during task-specific training, with model parameters fixed at inference. To this end, we propose OASIS (Open-dimension Assessment System for Image Scoring), a two-stage framework that connects evaluation definitions, criterion-relevant visual evidence and continuous scores. Specifically, definition-conditioned descriptive supervision is first used to guide the model toward visual evidence relevant to the specified criterion. The model is then trained for scoring with semantics-preserving definition augmentation and ordinal distribution learning, which encourage reliance on definition content and account for the ordering and distance between score levels. To support training and evaluation, we construct MD61, comprising 40 base dimensions with scores and evidence descriptions curated through a Score-and-Rank Verification Process, and 21 held-out dimensions annotated by five computer vision experts. Experimental results on the held-out dimensions show that OASIS outperforms evaluated baselines, such as conventional and language-driven image quality assessment (IQA) methods, and achieves an overall PLCC/SRCC of 0.829/0.823. Further experiments demonstrate that its scores correlate with downstream vision performance under controlled image degradations and that multidimensional supervision improves cross-dataset transfer on conventional IQA benchmarks. These results support the feasibility of adapting image assessment to newly specified criteria through natural-language definitions without retraining. Project page: \url{https://github.com/auince/OASIS}.

\end{abstract}

\section{Introduction}
\label{sec:intro}
The suitability of an image depends on task-specific visual requirements. For example, an aerial image suitable for region segmentation may fail for road extraction, making a single overall quality score inadequate.
Such differences are critical in training-data filtering and vision-system monitoring, where data selection directly affects downstream performance~\citep{gadre2023datacomp}. Furthermore, evaluation criteria may also change as applications evolve, even when the underlying images remain unchanged. Additional annotations or model adaptation may then be required, if the evaluator is tied to predefined objectives.

Visual scoring has progressed from single-criterion assessment to multi-attribute evaluation, with traditional IQA focusing on overall quality or predefined dimensions~\citep{mittal2012,su2020,ke2021,chen2024}. Recent language-driven approaches and vision-language reward models have further extended this capability to broader visual tasks~\citep{wang2023,wu2024instruct,you2024,wu2024align,you2025,li2025qinsight,xu2023imagereward,wang2025unifiedreward}. These advances provide useful foundations for language-based assessment. Nevertheless, these models struggle when practical applications introduce new requirements as natural-language definitions rather than predefined training tasks. This raises our central question: can a shared model produce meaningful continuous scores under a newly defined criterion without retraining?

\begin{figure}[htbp]
\centering
\fixedfigure{\linewidth}{45mm}{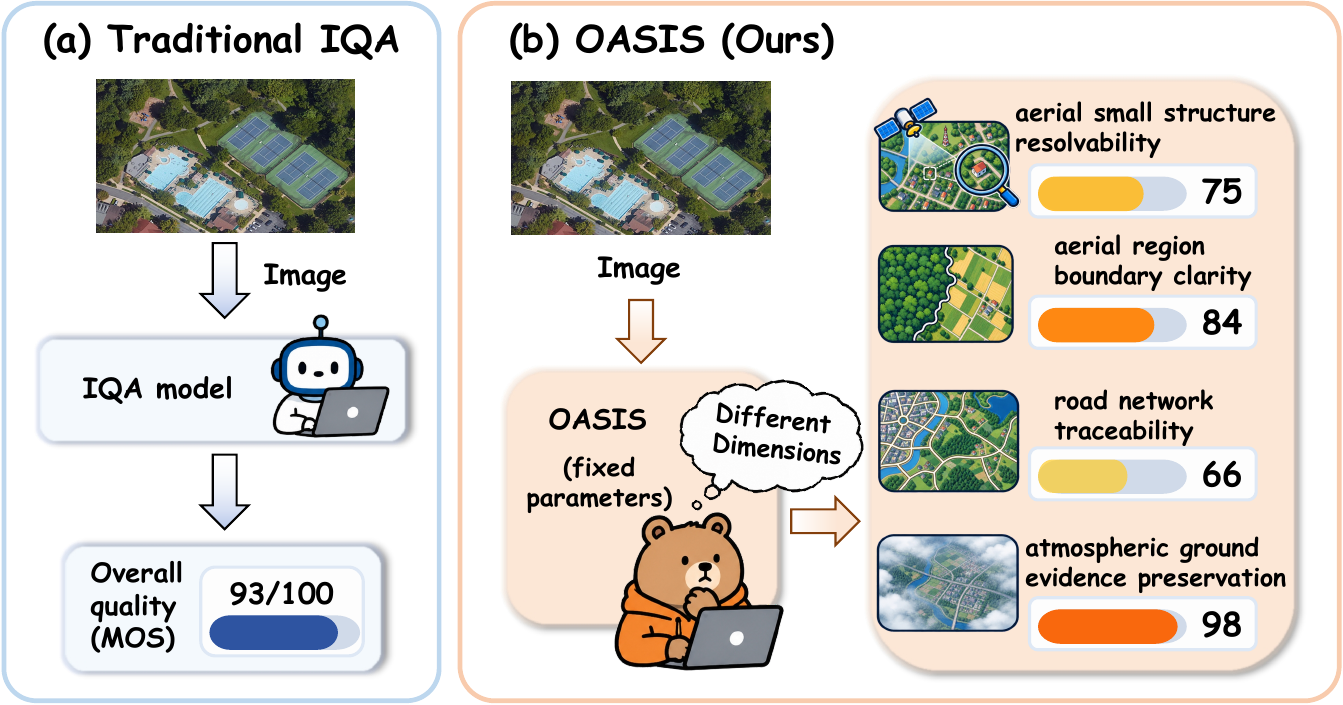}
\caption{
Open-dimension Assessment System for Image Scoring (OASIS) outputs customizable, continuous scores for multiple dimensions based on images and evaluation criteria, overcoming traditional IQA models' limitations.}
\label{fig:setting}
\end{figure}

To answer this question, we study \emph{open-dimension image scoring}. Given an image $x$ and a natural-language evaluation definition $d$, the model learns a conditional function $q_{\theta}(x,d)\in[0,100]$ which produces a score according to $d$ while keeping its parameters fixed. The model is specifically expected to generalize to unseen criteria during training. Thus, the evaluation target is determined by the input definition rather than restricted to predefined dimensions. Figure~\ref{fig:setting} illustrates how different dimensions specify distinct assessment targets for the same image.
Open-dimension scoring as defined here assumes that the model has learned the relevant visual concepts during training. Scoring abstract concepts or logical features that the model has never encountered during training falls outside the scope of this work. Appendix~\ref{app:novel_concept} illustrates this distinction with examples.

The challenge of open-dimension scoring is to establish a mapping from the defined text to a continuous score. The model must identify the corresponding scoring direction and scale to complete the quantification. General multimodal large language models (MLLMs) remain limited in fine-grained visual judgment and numerical scoring~\citep{wu2024study}, making this challenge particularly demanding. Meanwhile, existing scoring datasets also tend to focus on fixed aspects, lacking annotations that simultaneously contain multidimensional definitions and continuous scores.

Our main contributions are summarized as follows:
\begin{enumerate}
    \item We formulate \emph{open-dimension image scoring}, in which a shared model produces continuous scores for criteria unseen during training based on natural-language definitions, without parameter updates.
    \item We propose \textbf{OASIS}, a two-stage framework in which definition-conditioned descriptive supervision is followed by continuous scoring with definition augmentation and ordinal distribution learning. Its effectiveness is demonstrated through agreement with expert judgments, alignment with downstream-task performance, and transfer to conventional IQA benchmarks.
    \item We construct \textbf{MD61}, which provides multidimensional scores and definition-relevant visual-evidence descriptions for 40 base dimensions, together with an expert-annotated benchmark for 21 held-out dimensions. We introduce the Score-and-Rank Verification Process (SRVP) to curate the synthetic training annotations.
\end{enumerate}

\section{Related Work}
\label{sec:related_work}

\subsection{Perceptual Image Quality Assessment}
\label{sec:related_iqa}
Conventional perceptual IQA models human judgments using structural similarity, deep-feature distances, and pairwise preferences~\citep{wang2004,zhang2018,prashnani2018}.
No-reference methods combine statistical, distributional, and learned representations~\citep{mittal2012,talebi2018,zhang2020,madhusudana2022}, with advances in adaptive, multiscale, attention-based, and semantic modeling~\citep{su2020,ke2021,yang2022,golestaneh2022,xu2024,chen2024}.
SPAQ and KonIQ-10k provide annotations for authentic distortions~\citep{fang2020,hosu2020}.
However, these methods mainly predict predefined targets, such as the overall Mean Opinion Score (MOS) or a fixed set of attributes.
In contrast, we use the evaluation definition as an explicit input, enabling the scoring objective to be dynamically specified by its content.
Conventional IQA is therefore a special case of our framework when the evaluation definition $d$ is fixed.

\subsection{Language-Driven Image Quality Assessment}
\label{sec:related_language_iqa}
Vision-language models enable text-based quality characterization, explanation, and scoring.
Building on CLIP representations~\citep{radford2021}, CLIP-IQA~\citep{wang2023} uses prompts to describe image appearance, while LIQE~\citep{zhang2023liqe} learns quality information through vision-language correspondence.
Q-Instruct~\citep{wu2024instruct} and DepictQA~\citep{you2024} introduce quality-related instruction and description supervision, whereas Q-Align~\citep{wu2024align} and DeQA-Score~\citep{you2025} enable continuous scoring through language-defined levels and score-distribution modeling.
The limitations of general multimodal models in fine-grained quality assessment have further motivated specialized reasoning and reinforcement-learning frameworks~\citep{wu2024study,cao2025artimuse,wu2025visualquality,li2025qinsight,jia2026refineiqa,zhao2026rali}.
These studies demonstrate the value of language representations and distributional scoring for IQA.
Unlike existing methods that score along predefined dimensions, OASIS grounds arbitrary natural-language definitions in visual evidence to evaluate unseen criteria at inference time.

\subsection{Prompt-Conditioned, Open-World Assessment, and Task Utility}
\label{sec:related_openworld_downstream}
Recent efforts extend visual assessment beyond fixed-target regression via flexible conditioning or open-world adaptation.
PromptIQA~\citep{chen2024promptiqa} conditions predictions on a few-shot sequence of exemplar image--score pairs as visual prompts, PPA~\citep{hara2026ppa} models scoring as a probabilistic mixture over short text prompts, and prompt-driven aesthetic frameworks~\citep{wang2025aesthetic,liao2026owiaa} adapt reasoning policies to unseen photographic themes via preference modeling.
However, these methods remain primarily focused on subjective perceptual quality or aesthetics and do not explicitly model image preferences for downstream computer vision tasks.
Such differences between perceptual quality and task utility motivate robustness and machine-preference benchmarks~\citep{dodge2016,hendrycks2019,chiu2020,li2025}.
OASIS bridges both directions: without requiring exemplar images, test-time adaptation, or bespoke task-specific evaluators, it conditions a frozen model directly on structured operational definitions that specify observable visual evidence and scoring anchors, enabling zero-shot evaluation that tracks downstream task performance across diverse vision domains.

\section{Problem Formulation}
\label{sec:formulation}
\subsection{Open-dimension Image Scoring}
Let $\mathcal X$ denote the image space and $\mathcal D$ denote the space of natural-language evaluation definitions. Fixed-dimension assessment learns a criterion-specific mapping $q_j:\mathcal X\rightarrow[0,100]$ for each predefined criterion. Open-dimension scoring takes an evaluation definition as an explicit input to a shared model:
\begin{equation}
q_\theta:\mathcal X\times\mathcal D\rightarrow[0,100].
\label{eq:open}
\end{equation}
Here, $\theta$ denotes model parameters, and $d\in\mathcal D$ specifies the evaluation target, relevant visual evidence, and scoring guidelines. The model learns the correspondence between visual concepts (e.g., boundaries, occlusions, surface depth) and definitions during training, and dynamically composes these acquired concepts to evaluate novel definitions at inference.

The training phase leverages scoring supervision $(x_i,d_j,y_{ij})$ over a base dimension set  $\mathcal D_{\mathrm B}$, where $i$ and $j$ index images and evaluation definitions, respectively, and $y_{ij}\in[0,100]$ is the reference score. Let $\Omega_{\mathrm{score}}$ denote valid training records. The optimization objective is:
\begin{equation}
\theta^{\star}
=\underset{\theta}{\arg\min}\;
\frac{1}{|\Omega_{\mathrm{score}}|}
\sum_{(i,j)\in\Omega_{\mathrm{score}}}
\ell_{\mathrm{score}}(\theta;x_i,d_j,y_{ij}),
\qquad d_j\in\mathcal D_{\mathrm B}.
\label{eq:objective}
\end{equation}
Here, $\ell_{\mathrm{score}}$ is the scoring loss for an individual record, as specified in Section~\ref{sec:method}. At inference, $\theta^{\star}$ is fixed, and the model outputs $\widehat y_{ij}=q_{\theta^{\star}}(x_i,d_j)$ for the image and supplied definition.

Evaluation follows a strict dimension hold-out protocol: $\mathcal D_{\mathrm O}$ denotes the set of held-out dimensions that never appeared as independent scoring objectives during training, satisfying $\mathcal D_{\mathrm B}\cap\mathcal D_{\mathrm O}=\varnothing$. Held-out dimensions are synthesized from visual concepts acquired during training, thereby directly assessing the model's capacity to compose learned visual evidence under novel linguistic guidance.

\subsection{Structure of Evaluation Definitions}
An evaluation definition uses structured natural language to specify the evaluation target, scope of applicability, positive and negative visual evidence, and scoring guidance. A dimension name identifies the target, while its full definition specifies what to examine and which visible phenomena support higher or lower scores. All dimensions share the output range $[0,100]$, with higher scores indicating better quality under the given criterion. We focus on definitions that can be adjudicated from directly observable visual evidence. 

\section{Open-dimension Supervision and Evaluation}
\label{sec:data}
\subsection{The MD61 Dataset}
We construct MD61 (Multi-Dimension, 61 evaluation dimensions), comprising MD61-Base and MD61-Open. MD61-Base contains 40 training dimensions covering perceptual quality, structure, text, scene content, and task-relevant evidence, with continuous scores and definition-related descriptions. MD61-Open contains 21 held-out dimensions across autonomous driving, depth estimation, medical imaging, and remote sensing, with reference scores from five computer vision experts for evaluating definition-based scoring. Dataset statistics are reported in Table~\ref{tab:composition}, and image sources are listed in Appendix~\ref{app:data}. Dimension names and basic definitions were manually specified and expanded by GPT-5.6 into unified full definitions. Table~\ref{tab:definition} illustrates how definitions specify different targets through evaluation objects, visible evidence, and scoring anchors: boundary separability assesses whether adjacent contents can be distinguished, whereas occlusion-boundary depth clarity assesses whether visible contours support depth perception and foreground assignment. Although both involve boundary evidence, their evaluation requirements differ. Complete definitions and scoring anchors are provided in Appendix~\ref{app:dimension_definitions}, and semantic comparisons between the held-out and closest base dimensions are given in Table~\ref{tab:dimension_mapping}.

\begin{table}[htbp]
\centering\small
\footnotesize
\caption{Composition of the MD61 dataset.}
\label{tab:composition}
\begin{tabular}{@{}lrrr@{}}
\toprule
Subset & Dimensions & Image entries & Valid scores \\
\midrule
MD61-Base & 40 & 58,616 & 358,221 \\
MD61-Open & 21 & 6,492 & 33,670 \\
\midrule
Total & 61 & 65,108 & 391,891 \\
\bottomrule
\end{tabular}
\end{table}

\begin{table}[htbp]
\centering
\normalsize 
\setlength{\tabcolsep}{5pt}
\renewcommand{\arraystretch}{1.12}
\caption{Exemplary MD61 evaluation definitions: evaluation targets, visible evidence, and score anchors.}
\label{tab:definition}
\vspace{2pt}
\begin{tabularx}{\linewidth}{@{}>{\centering\arraybackslash}p{0.14\linewidth}YY@{}}
\toprule
Field & MD61-Base: Boundary separability & MD61-Open: Occlusion-boundary depth clarity \\
\midrule
Target & Whether the boundary between an entity/region and adjacent content is visible, continuous, and distinguishable. & Whether visible occlusion contours support clear relative depth and foreground assignment. \\
\addlinespace[4pt]
\begin{tabular}[t]{@{}c@{}} Visible \\ evidence \end{tabular} & Edge contrast and contour continuity; local merging, occlusion, or fragmentation lowers score. & Occlusion-edge continuity and front--back relationships; blurred contours lower score. \\
\addlinespace[4pt]
\begin{tabular}[t]{@{}c@{}} Score \\ anchors \end{tabular} & 90--100: consistently separable; 0--39: largely unusable. & 90--100: clear relative depth at occlusion boundaries; 0--24: cues largely absent. \\
\bottomrule
\end{tabularx}
\end{table}

\subsection{SRVP Annotation and Filtering}
\label{sec:SRVP}
For MD61-Base, continuous scores and visual-evidence descriptions are constructed via the Score-and-Rank Verification Process (SRVP). Three vision-language teacher models (GPT-5.6, kimi-k2.7, Claude-Haiku-4.5) independently ingest the input image alongside its full definition, predicting numerical ratings together with detailed rationales. The mean of valid teacher ratings serves as candidate score $\widetilde s_{ij}$.

\begin{figure}[htbp]
\centering
\fixedfigure{\linewidth}{45mm}{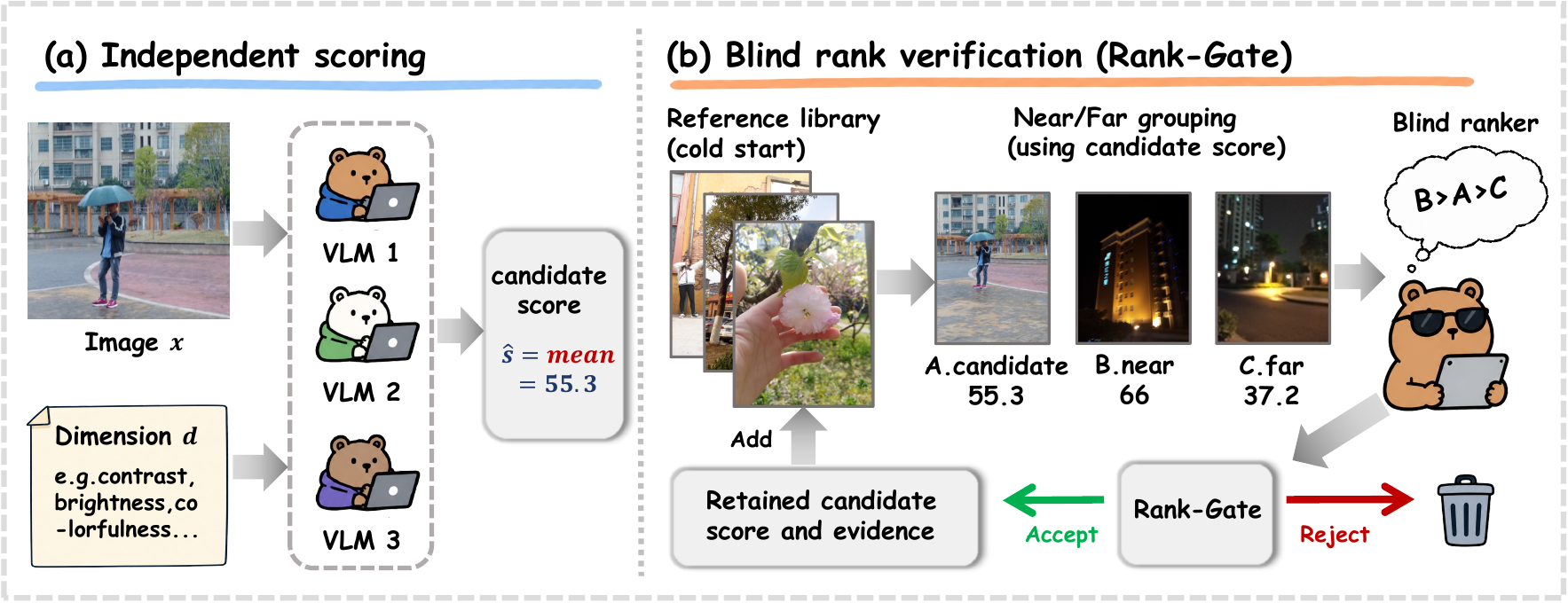}
\caption{Overview of the SRVP annotation pipeline.}
\label{fig:SRVP}
\end{figure}

To ensure ordinal fidelity, a Rank-Gate module verifies the relative ordering of candidate scores. The ranking panel receives only the paired images and the evaluation definition---without access to candidate scores, teacher identities, or reasoning traces---to adjudicate the relative ordering of image pairs under identical dimensions. Records exhibiting insufficient ranking consensus or severe high-confidence contradictions are filtered out. Retained records adopt the candidate mean as continuous score supervision. Figure~\ref{fig:SRVP} illustrates the pipeline.

\subsection{Evaluation Benchmark for Unseen Criteria}
\label{sec:openbenchmark}

MD61-Open spans four scenarios: autonomous driving, depth estimation, medical imaging, and remote sensing. It comprises 1,082 public test/validation source images and their five-level directional degradations, totaling 6,492 images. Based on domain-specific task characteristics and quality definitions, we formulated an evaluation protocol specifying dimensions and scoring criteria. Five experts with research backgrounds in image classification, object detection, or semantic segmentation annotated the applicable image--dimension pairs. Each sample was independently evaluated by two mutually blinded experts, with a third adjudicating if inter-rater agreement fell below a prespecified threshold; the final ratings were averaged to yield the reference score $y^{\mathrm H}_{ij}$. All images are strictly disjoint from those used for model training and validation.
Appendix~\ref{app:annotation_reliability} gives further details of the MD61-Open annotation procedure.

\section{Definition-Driven Evidence and Score Learning}
\label{sec:method}
\begin{figure}[H]
\centering
\fixedfigure{\linewidth}{45mm}{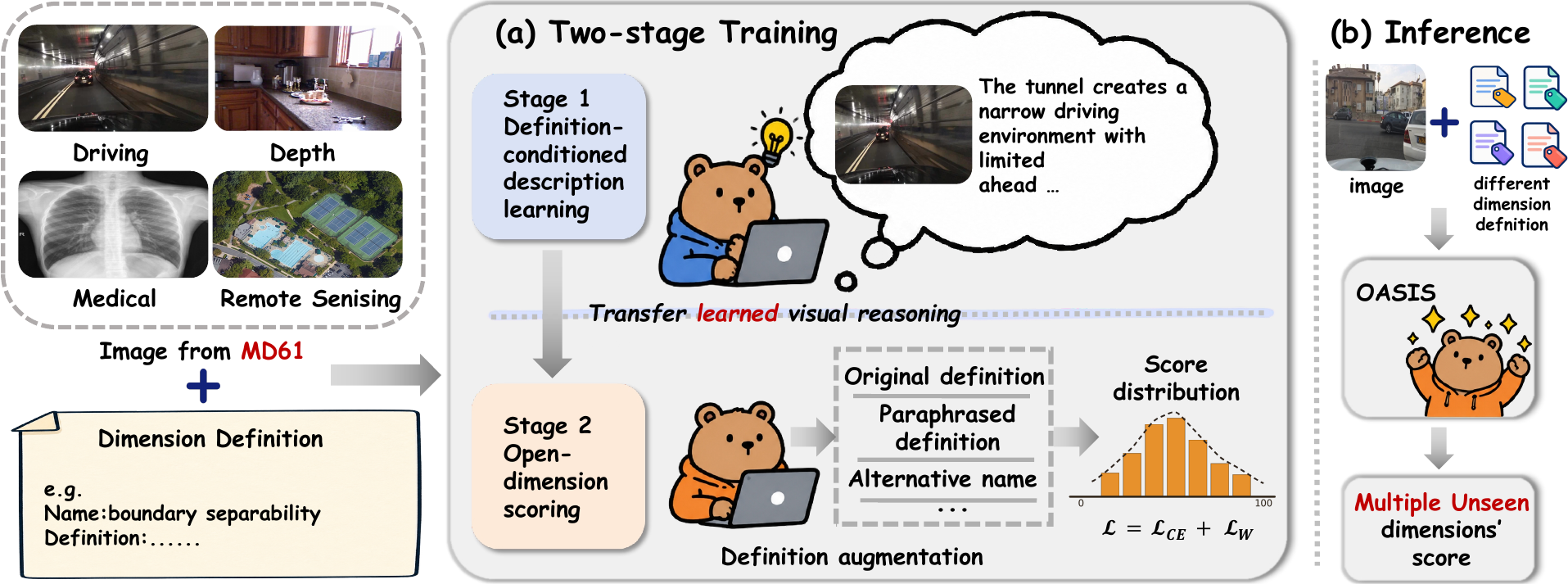}
\caption{Two-stage training of OASIS: Stage 1 involves grounding visual evidence under descriptive supervision. Stage 2 combines definition augmentation and ordinal score distribution learning. At inference, OASIS predicts a score from the image and the supplied definition.}
\label{fig:method}
\end{figure}

OASIS establishes the mapping among evaluation definitions, visual evidence, and continuous scores via a two-stage training paradigm. In Stage 1, definition-conditioned descriptive supervision guides the model to identify visible merits, defects, and perceptual impacts under the specified criterion. In Stage 2, the acquired representations facilitate the selection of score tokens, followed by continuous score regression trained under ordinal distribution supervision. Figure~\ref{fig:method} illustrates the architecture.

\subsection{Definition-Conditioned Description Learning}
Open-dimension scoring requires the model to adjust its assessment to the supplied definition. Given identical images, different definitions prompt distinct target descriptions. This encourages the model to attend to criterion-relevant visual features rather than memorize a fixed image-to-score mapping. The first-stage parameters $\phi$ are optimized by minimizing the description negative log-likelihood $\mathcal{L}_{\mathrm{desc}}(\phi)$. Upon convergence, updated vision encoder weights are retained and language LoRA weights are merged, serving as parameter initialization $\theta$ for the scoring stage.

\subsection{Definition Augmentation}
To prevent the model from reducing definitions to categorical shortcuts or rigid dimension names, we apply two forms of definition augmentation during the scoring stage:
\begin{itemize}[leftmargin=1.5em,itemsep=1pt,topsep=2pt]
    \item \textbf{Synonym Rewriting}: Paraphrasing definition text while strictly preserving the evaluation target, applicable scope, positive/negative evidence polarity, and scoring anchors.
    \item \textbf{Name Substitution}: Masking or substituting canonical dimension names in the input prompt, retaining solely the definition body that details the criteria and scoring rubrics.
\end{itemize}
Both augmentations preserve the underlying image and target score. For training record $(x_b, d_b, y_b)$, the augmented definition is denoted as $\widetilde{d}_b$.
\subsection{Ordinal Score Modeling}
Prior language-driven IQA methods demonstrate that continuous scoring can be achieved via discrete quality tokens and their probability distributions~\citep{wu2024align,you2025,cao2025artimuse}. OASIS adopts this paradigm, bridging evidence learning and continuous regression through semantic-driven token selection and an ordinal distribution loss.

\paragraph{Score Token Selection and Ordinal Distribution Learning.}
Candidate quality tokens are ranked by their next-token logit differences across high- and low-quality contexts. 11 single-token candidates are sampled at uniform intervals:
\begin{equation}
\mathcal{V}_q = \{v_0, \dots, v_{10}\} \subset \mathcal{V}, \qquad r_k = 10k, \quad k=0,\dots,10.
\end{equation}
Given continuous supervision $y_b \in [0, 100]$, adjacent-tier linear interpolation constructs soft targets:
\begin{equation}
k_b = \min\!\left(\left\lfloor\frac{y_b}{10}\right\rfloor, 9\right), \quad \alpha_b = \frac{y_b}{10} - k_b, \quad
\pi_{bk} = \begin{cases}
1 - \alpha_b, & k = k_b, \\
\alpha_b, & k = k_b + 1, \\
0, & \text{otherwise},
\end{cases}
\label{eq:4}
\end{equation}
satisfying $\sum_{k=0}^{10} \pi_{bk} = 1$ and $\sum_{k=0}^{10} r_k \pi_{bk} = y_b$. We combine cross-entropy $\mathcal{L}_{\mathrm{CE}}$ with normalized first-order Wasserstein distance $\mathcal{L}_{\mathrm{W}}$ to enforce ordinal distance preservation:
\begin{equation}
\mathcal{L}_{\mathrm{score}}(\theta) = \mathcal{L}_{\mathrm{CE}}(\theta) + \lambda_{\mathrm{W}} \mathcal{L}_{\mathrm{W}}(\theta), \quad
\mathcal{L}_{\mathrm{W}} = \frac{1}{10B} \sum_{b=1}^B \sum_{k=0}^9 \left|\sum_{h=0}^k \bar{p}_{bh} - \sum_{h=0}^k \pi_{bh}\right|,
\label{eq:5}
\end{equation}
where $\bar{p}_{bh} = p_b(v_h)/\sum_{m=0}^{10} p_b(v_m)$ and $\lambda_{\mathrm{W}} = 0.5$. 

\section{Experiments}
\label{sec:experiments}

\begingroup
\subsection{Experimental Setup}
\label{sec:settings}
We train the open-dimension scoring model on MD61-Base and evaluate it on MD61-Open. The conventional IQA transfer experiments also use supervision from KonIQ or SPAQ. We use Qwen3-VL-8B-Instruct as the backbone in all experiments. In Stage~1, we jointly update the vision encoder and the LoRA adapters attached to the language model. We retain the updated encoder weights, merge the LoRA weights, and use the resulting checkpoint to initialize Stage~2. In Stage~2, we introduce new LoRA adapters and continue to fine-tune the vision encoder. We evaluate performance by computing the Pearson linear correlation coefficient (PLCC) and Spearman rank correlation coefficient (SRCC) for each dimension and reporting the macro-average of each metric.
\par
\endgroup

\subsection{Validation of Synthetic Training Label Quality}
\label{sec:validity}

To assess the reliability of the synthetic annotations produced by SRVP, we compare SRVP with individual vision-language models (VLMs) and teacher ensembles. As shown in Table~\ref{tab:label}, the K+C+G ensemble used by SRVP achieves the best SRCC among the evaluated configurations, while adding Rank-Gate produces the best PLCC result. Rank-Gate improves PLCC across all evaluated configurations and improves SRCC in nearly all configurations.

\begin{table}[H]
\centering\small
\caption{Validation results for SRVP labels on SPAQ. Best and second-best values for each metric are highlighted in \textbf{\textcolor{red}{bold red}}
and \underline{\textcolor{blue}{underlined blue}}.}
\label{tab:label}
\begin{tabular}{@{}lclc@{}}
\toprule
Method & PLCC / SRCC & Method & PLCC / SRCC \\
\midrule
K (Kimi-k2.7) & 0.7745 / 0.7712 & K+Rank-Gate & 0.7912 / 0.7725 \\
G (GPT-5.6) & 0.7893 / 0.7833 & G+Rank-Gate & 0.8055 / 0.7841 \\
C (Claude-Haiku-4.5) & 0.7721 / 0.7685 & C+Rank-Gate & 0.7901 / 0.7698 \\
M (MiniMax-M3) & 0.7780 / 0.7750 & M+Rank-Gate & 0.7955 / 0.7765 \\
\midrule
K+G+M & 0.8092 / 0.7951 & K+G+M+Rank-Gate & \iqasecond{0.8121} / 0.7958 \\
K+C+G & 0.8110 / \iqabest{0.7964} & K+C+G+Rank-Gate & \iqabest{0.8132} / \iqasecond{0.7963} \\
K+M+C & 0.8055 / 0.7918 & K+M+C+Rank-Gate & 0.8094 / 0.7930 \\
M+G+C & 0.8074 / 0.7936 & M+G+C+Rank-Gate & 0.8108 / 0.7948 \\
\bottomrule
\end{tabular}
\end{table}

\subsection{Main Results on MD61-Open}
\label{sec:main}
We evaluate OASIS against IQA methods and general-purpose multimodal models on the 21 held-out dimensions of MD61-Open, and compare its performance under different prompt input settings. As shown in Table~\ref{tab:expert_ratings}, OASIS with the complete evaluation definitions achieves the highest PLCC and SRCC in all four domains. It also outperforms the three SRVP annotation teachers when evaluated with the same full definitions, highlighting its ability to apply learned visual concepts to held-out assessment criteria. Performance declines under the other input settings, suggesting that explicit, criterion-specific definitions are important for reliable scoring. Appendix~\ref{app:rank_reversal} further examines preference reversals under changes in the evaluation definition on undegraded MD61-Open originals, while Appendix~\ref{app:domain_finetune} reports additional experiments on training data scale.
\begin{table}[H]
\centering
\caption{Correlation with expert ratings on MD61-Open (PLCC/SRCC). Best and
second-best results highlighted in \textbf{\textcolor{red}{bold red}}
and \underline{\textcolor{blue}{underlined blue}}.}
\label{tab:expert_ratings}
\vspace{3pt}
\renewcommand{\arraystretch}{1.2}
\resizebox{\linewidth}{!}{%
\begin{tabular}{cccccc}
\toprule
Method / Input setting & \shortstack{Autonomous\\driving (6)} & \shortstack{Depth\\estimation (5)} & \shortstack{Medical\\imaging (5)} & \shortstack{Remote\\sensing (5)} & \shortstack{Overall\\(21 dims.)} \\
\midrule
Qwen3-VL-8B (direct) & 0.664/0.659 & 0.714/0.716 & 0.596/0.617 & 0.703/0.769 & 0.669/0.689 \\
DeQA~\citep{you2025} & 0.613/0.631 & 0.754/0.746 & 0.588/0.587 & 0.640/0.694 & 0.647/0.663 \\
Q-Align~\citep{wu2024align} & 0.621/0.633 & 0.751/0.747 & 0.535/0.551 & 0.668/0.727 & 0.643/0.663 \\
RALI~\citep{zhao2026rali} & 0.604/0.626 & 0.580/0.609 & 0.497/0.500 & 0.617/0.688 & 0.576/0.607 \\
Q-Insight~\citep{li2025qinsight} & 0.651/0.656 & 0.746/0.689 & 0.614/0.613 & 0.720/0.752 & 0.681/0.677 \\
VisualQuality-R1~\citep{wu2025visualquality} & 0.623/0.642 & 0.748/0.714 & 0.595/0.617 & 0.715/0.746 & 0.668/0.678 \\
\midrule
GPT-5.6 (annotation teacher) & 0.762/0.771 & 0.788/0.754 & 0.727/0.704 & 0.731/0.690 & 0.752/0.731 \\
kimi-k2.7 (annotation teacher) & 0.772/0.777 & 0.807/0.749 & 0.724/0.689 & 0.739/0.706 & 0.761/0.733 \\
Claude-Haiku-4.5 (annotation teacher) & 0.777/0.778 & 0.789/0.739 & 0.725/0.706 & 0.747/0.745 & 0.760/0.744 \\
\midrule
OASIS: image only & 0.462/0.498 & 0.607/0.636 & 0.462/0.250 & 0.555/0.560 & 0.518/0.487 \\
OASIS: shared MOS & 0.624/0.660 & 0.781/0.755 & 0.719/0.721 & 0.726/0.786 & 0.708/0.727 \\
OASIS: name only & 0.701/0.718 & 0.779/0.746 & 0.777/0.772 & 0.783/0.825 & 0.757/0.763 \\
OASIS: definition only & \iqasecond{0.814/0.822} & \iqasecond{0.818/0.798} & \iqasecond{0.799/0.796} & \iqasecond{0.811/0.838} & \iqasecond{0.811/0.814} \\
OASIS: full prompt & \iqabest{0.832/0.835} & \iqabest{0.849/0.813} & \iqabest{0.810/0.799} & \iqabest{0.826/0.844} & \iqabest{0.829/0.823} \\
\bottomrule
\end{tabular}%
}
\end{table}

\subsection{Downstream Task Alignment}
\label{sec:downstream}

To assess whether predicted scores reflect downstream task performance under controlled degradations, we follow MPD~\citep{li2025} and use the per-image metrics from five open-source models per domain as task reference scores. As shown in Table~\ref{tab:downstream}, OASIS scores under dimension-specific definitions better reflect an image's suitability for downstream tasks than generic IQA scores. OASIS scores also tend to correlate slightly more strongly with task performance than expert ratings do, suggesting that the model may capture visual features that are difficult for human observers to perceive. Model and metric details are provided in Appendix~\ref{app:metrics}. We also use OASIS scores to select training images for actual downstream training tasks and test whether this selection improves downstream model performance (Appendix~\ref{app:downstream_filtering}).

\begin{table}[H]
\centering
\caption{Correlation with downstream task performance (PLCC/SRCC). Best and
second-best model results highlighted in \textbf{\textcolor{red}{bold red}}
and \underline{\textcolor{blue}{underlined blue}}.}
\label{tab:downstream}
\vspace{3pt}
\renewcommand{\arraystretch}{1.0}
\resizebox{\linewidth}{!}{%
\begin{tabular}{ccccc}
\toprule
Method / Input setting & \shortstack{Autonomous\\driving} & \shortstack{Depth\\estimation} & \shortstack{Medical\\imaging} & \shortstack{Remote\\sensing} \\
\midrule
Qwen3-VL-8B (direct) & 0.563/0.527 & 0.562/0.551 & 0.370/0.410 & 0.363/0.335 \\
DeQA~\citep{you2025} & 0.512/0.531 & 0.570/0.553 & 0.260/0.281 & 0.284/0.260 \\
Q-Align~\citep{wu2024align} & 0.518/0.528 & 0.563/0.546 & 0.211/0.248 & 0.372/0.342 \\
RALI~\citep{zhao2026rali} & 0.512/0.544 & 0.474/0.467 & 0.320/0.305 & 0.288/0.303 \\
Q-Insight~\citep{li2025qinsight} & \iqasecond{0.608}/0.598 & 0.527/0.479 & 0.379/0.422 & 0.285/0.277 \\
VisualQuality-R1~\citep{wu2025visualquality} & 0.551/0.574 & 0.552/0.506 & 0.392/0.420 & 0.360/0.333 \\
\midrule
OASIS: image only & 0.319/0.340 & 0.479/0.472 & 0.289/0.145 & 0.156/0.146 \\
OASIS: shared MOS & 0.507/0.546 & 0.573/0.552 & 0.379/0.406 & 0.315/0.302 \\
OASIS: name only & 0.581/0.581 & 0.605/0.566 & 0.455/0.493 & 0.359/0.344 \\
OASIS: definition only & 0.601/\iqasecond{0.599} & \iqasecond{0.634/0.613} & \iqasecond{0.473/0.507} & \iqasecond{0.387/0.370} \\
OASIS: full prompt & \iqabest{0.615/0.608} & \iqabest{0.657/0.616} & \iqabest{0.483/0.517} & \iqabest{0.407/0.392} \\
\midrule
Expert reference ratings & 0.600/0.586 & 0.567/0.510 & 0.433/0.459 & 0.393/0.396 \\
\bottomrule
\end{tabular}%
}
\end{table}

\clearpage
\subsection{IQA Transfer Performance}
\label{sec:utility}
Table~\ref{tab:iqa_combined} reports cross-dataset IQA transfer performance under different training-data configurations. K, S, and M denote KonIQ-10k, SPAQ, and MD61-Base.
For the comparison methods, we directly use the test results reported in their original papers. As shown in Table~\ref{tab:iqa_combined}, OASIS achieves strong IQA performance. Under matched K or K+S training-data settings, it achieves the best or second-best results on several benchmarks. These results suggest that OASIS improves performance even without the additional supervision from MD61-Base.

We also examine how adding multidimensional supervision affects OASIS. Incorporating MD61-Base yields substantial improvements on several IQA datasets not used for training, indicating improved generalization from the additional multidimensional data. Performance on KonIQ declines, which is consistent with a shift away from the subjective preference signal emphasized by KonIQ toward the more explicit, multidimensional criteria introduced by MD61-Base.

\newcommand{\methodcell}[1]{\multirow{2}{1.45in}{\centering #1}}
\newcommand{\datacell}[1]{\multirow{2}{0.82in}{\centering #1}}
\newcommand{\methodcellgray}[1]{\multirow{-2}{1.45in}{\centering #1}}
\newcommand{\datacellgray}[1]{\multirow{-2}{0.82in}{\centering #1}}
\definecolor{rowgray}{gray}{0.92} 
\begin{table}[H]
\caption{Cross-dataset IQA transfer performance (PLCC/SRCC). Best and
second-best results highlighted in \textbf{\textcolor{red}{bold red}}
and \underline{\textcolor{blue}{underlined blue}}.}
\label{tab:iqa_combined}

\centering
\small
\setlength{\tabcolsep}{3pt} 
\renewcommand{\arraystretch}{1.0}
\begin{tabularx}{5.5in}{
@{}
>{\centering\arraybackslash}m{1.45in}
>{\centering\arraybackslash}m{0.82in}
*{7}{>{\centering\arraybackslash}X}
@{}
}
\toprule
Method & Data & KonIQ & SPAQ & KADID & PIPAL & LIVEW & AGIQA & CSIQ \\
\midrule




CLIP-IQA+ & \datacell{K}
& 0.909 & 0.866 & 0.653 & 0.427
& 0.832 & 0.736 & 0.772 \\
\citep{wang2023} &
& 0.834 & 0.758 & 0.465 & 0.452
& 0.832 & 0.636 & 0.627 \\

\rowcolor{rowgray} Q-Align & 
& 0.941 & 0.886 & 0.674 & 0.403
& 0.853 & 0.772 & 0.671 \\
\rowcolor{rowgray} \citep{wu2024align} & \datacellgray{K}
& 0.940 & 0.887 & 0.684 & 0.419
& 0.860 & 0.735 & 0.737 \\

DeQA & \datacell{K}
& \iqasecond{0.953} & 0.895 & 0.694 & 0.472
& 0.892 & 0.809 & 0.787 \\
\citep{you2025} &
& \iqasecond{0.941} & 0.896 & 0.687 & 0.478
& \iqasecond{0.879} & 0.729 & 0.744 \\
\rowcolor{rowgray} & 
& 0.939 & 0.897 & \iqasecond{0.723} & \iqabest{0.527}
& \iqabest{0.896} & 0.779 & 0.828 \\
\rowcolor{rowgray} \methodcellgray{RALI\\\citep{zhao2026rali}} & \datacellgray{K}
& 0.922 & \iqasecond{0.897} & \iqasecond{ 0.725}
& \iqasecond{0.528} & 0.876 & 0.715 & 0.788 \\

Q-Insight & \datacell{K}
& 0.933 & \iqabest{0.907} & \iqabest{0.742} & 0.486
& \iqasecond{0.893} & 0.811 & \iqabest{0.870} \\
\citep{li2025qinsight} &
& 0.916 & \iqabest{0.905} & \iqabest{0.736} & 0.474
& 0.865 & \iqasecond{0.764} & \iqasecond{0.824} \\

\rowcolor{rowgray} VisualQuality-R1 & 
& 0.923 & 0.891 & 0.712 & 0.441
& 0.874 & \iqabest{0.822} & 0.712 \\
\rowcolor{rowgray} \citep{wu2025visualquality} & \datacellgray{K}
& 0.908 & 0.892 & 0.711 & 0.438
& 0.849 & \iqabest{0.767} & 0.662 \\

\textbf{OASIS} & \datacell{K}
& \iqabest{0.954} & \iqasecond{0.900} & 0.699
& \iqasecond{0.502} & 0.885 & \iqasecond{0.816}
& \iqasecond{0.831} \\
\textbf{(Ours)} &
& \iqabest{0.944} & 0.894 & 0.704
& \iqabest{0.541} & \iqabest{0.892} & 0.743
& \iqabest{0.826} \\

\midrule


\rowcolor{rowgray} Q-Align & 
& \iqasecond{0.943} & 0.933 & 0.692 & 0.401
& 0.883 & 0.795 & 0.795 \\
\rowcolor{rowgray} \citep{wu2024align} & \datacellgray{K+S}
& \iqasecond{0.940} & \iqasecond{0.931} & 0.708 & 0.411
& 0.879 & 0.727 & 0.767 \\

DeQA & \datacell{K+S}
& \iqabest{0.953} & \iqabest{0.936} & 0.724 & 0.468
& \iqabest{0.902} & 0.810 & 0.836 \\
\citep{you2025} &
& \iqabest{0.943} & \iqabest{0.933} & 0.719 & 0.474
& \iqabest{0.888} & 0.738 & 0.785 \\

\rowcolor{rowgray}  RACT & 
& 0.929 & 0.922 & \iqasecond{0.752} & 0.477
& 0.878 & 0.814 & \iqasecond{0.890} \\
\rowcolor{rowgray} \citep{zhao2026rali} & \datacellgray{K+S}
& 0.909 & 0.918 & \iqasecond{0.742} & 0.467
& 0.847 & 0.757 & \iqasecond{0.842} \\

Q-Insight & 
& 0.928 & 0.928 & 0.717 & 0.496
& 0.886 & 0.816 & 0.816 \\
\citep{li2025qinsight} & \datacellgray{K+S}
& 0.913 & 0.924 & 0.711 & 0.482
& 0.861 & 0.747 & 0.754 \\

\rowcolor{rowgray} Refine-IQA-S2(think) & 
& 0.916 & 0.918 & 0.715 & {--}
& 0.892 & 0.835 & 0.739 \\
\rowcolor{rowgray} \citep{jia2026refineiqa} & \datacellgray{K+S}
& 0.920 & 0.930 & 0.703 & {--}
& 0.870 & \iqasecond{0.789} & 0.711 \\

Refine-IQA-S2(no-think) & \datacell{K+S}
& 0.924 & 0.921 & 0.702 & {--}
& 0.885 & \iqasecond{0.841} & 0.758 \\
\citep{jia2026refineiqa} &
& 0.938 & 0.927 & 0.698 & {--}
& 0.860 & \iqabest{0.798} & 0.724 \\

\rowcolor{rowgray} \textbf{OASIS} & 
& \iqasecond{0.943} & \iqasecond{0.935} & 0.700
& \iqasecond{0.602} & 0.871 & 0.822 & 0.825 \\
\rowcolor{rowgray} \textbf{(Ours)} & \datacellgray{K+S}
& 0.933 & \iqasecond{0.931} & 0.702
& \iqasecond{0.618} & 0.872 & 0.732 & 0.801 \\

\midrule


\textbf{OASIS}
&
\datacell{\shortstack[c]{K+S+M}}
& 0.916 & 0.934 & \iqabest{0.763} & \iqabest{0.625}
& \iqasecond{0.898} & \iqabest{0.851} & \iqabest{0.894} \\
\textbf{(Ours)} &
& 0.904 & 0.929 & \iqabest{0.766} & \iqabest{0.640}
& \iqasecond{0.884} & 0.766 & \iqabest{0.855} \\

\bottomrule
\end{tabularx}
\end{table}

\subsection{Ablation Study}
\label{sec:ablation}
Table~\ref{tab:ablation} systematically evaluates four OASIS components: descriptive pretraining (D), semantic score tokens (T), definition augmentation (A), and ordinal Wasserstein loss (L). Starting from Setting~1, the score-only baseline, we progressively add these components to obtain full OASIS. Removing any component from the full model reduces both overall PLCC and SRCC, with the largest decrease occurring when descriptive pretraining is omitted. This suggests that its visual-evidence supervision helps the subsequent scoring stage translate differences in visual evidence into score differences. In the semantic-token ablation, the selected tokens are replaced with random tokens. Additional data ablations are provided in Appendix~\ref{app:domain_finetune}.

\begin{table}[H]
\centering
\caption{Component ablation on MD61-Open (PLCC/SRCC). D: Stage-1 descriptive supervision;\quad T: Semantic score tokens;\quad A: Definition augmentation;\quad L: Ordinal loss $\mathcal{L}_{\mathrm{W}}$. Best and
second-best results highlighted in \textbf{\textcolor{red}{bold red}}
and \underline{\textcolor{blue}{underlined blue}}.}\textbf{}
\label{tab:ablation}
\vspace{3pt}
\resizebox{\linewidth}{!}{%
\begin{tabular}{cccccccccc}
\toprule
ID & D & T & A & L & \shortstack{Autonomous\\driving} & \shortstack{Depth\\estimation} & \shortstack{Medical\\imaging} & \shortstack{Remote\\sensing} & \shortstack{Overall\\(21 dims.)} \\
\midrule
1 & -- & -- & -- & -- & 0.797/0.801 & 0.841/0.800 & 0.788/0.770 & 0.825/0.839 & 0.812/0.802 \\
2 & \checkmark & -- & -- & -- & 0.822/0.825 & 0.848/0.812 & 0.797/0.786 & 0.815/0.832 & 0.820/0.814 \\
3 & \checkmark & \checkmark & -- & -- & 0.826/0.830 & 0.847/0.808 & 0.800/0.787 & \iqabest{0.830/0.848} & 0.826/0.819 \\
4 & \checkmark & \checkmark & \checkmark & -- & \iqasecond{0.828/0.831} & \iqabest{0.853/0.820} & 0.806/0.793 & 0.824/\iqasecond{0.844} & \iqasecond{0.828/0.822} \\
5 & -- & \checkmark & {\checkmark} & \checkmark & 0.795/0.800 & 0.839/0.798 & 0.795/0.780 & 0.824/0.835 & 0.813/0.803 \\
6 & \checkmark & -- & \checkmark & \checkmark & 0.813/0.820 & 0.843/0.806 & \iqasecond{0.808}/\iqabest{0.803} & 0.823/\iqasecond{0.844} & 0.822/0.818 \\
7 & \checkmark & \checkmark & -- & \checkmark & 0.805/0.810 & 0.838/0.801 & 0.797/0.789 & 0.823/0.842 & 0.816/0.811 \\
8 & \checkmark & \checkmark & \checkmark & \checkmark & \iqabest{0.832/0.835} & \iqasecond{0.849/0.813} & \iqabest{0.810}/\iqasecond{0.799} & \iqasecond{0.826/0.844} & \iqabest{0.829/0.823} \\
\bottomrule
\end{tabular}%
}
\end{table}

\section{Discussion and Limitations}
\label{sec:discussion}
\paragraph{Concept Coverage.} Open-dimension image scoring in this work operates over a compositional vocabulary of learned visual concepts. The 40 base dimensions cover foundational visual elements such as boundaries, occlusions, depth, textures, and structures, while the 21 held-out dimensions evaluate the composition and generalization over this established vocabulary. When presented with evaluation definitions involving visual concepts or abstract logic entirely absent from training, the model may struggle to reliably parse and ground the requisite evidence. Appendix~\ref{app:novel_concept} provides a preliminary test of this limit in several domains absent from the training data. Harnessing zero-shot generalization of larger foundation models or lifelong learning represents a promising future avenue.

\paragraph{Annotation Quality Control.} Labels synthesized via the SRVP pipeline remain susceptible to shared inductive biases among teacher models. While Rank-Gate validates relative orderings rather than absolute calibration, incorporating independent expert audits alongside inter-rater reliability diagnostics would further refine teacher selection.

\paragraph{Evaluation Domain Diversity.} Although MD61-Open spans 21 held-out dimensions across diverse domains, real-world visual pipelines present distortion profiles and evaluative requirements that exceed our benchmark coverage. Validating robustness under extreme in-the-wild conditions remains essential for production workflows.

\section{Conclusion}
\label{sec:conclusion}
We study open-dimension image scoring, in which a model scores images on user-specified definitions. To support this setting, we construct MD61 and introduce SRVP for base-dimension annotation and reference ratings from a five-expert annotation team for held-out evaluation. OASIS connects definition-conditioned descriptive supervision, definition augmentation, and ordinal distribution learning to produce continuous scores. Experiments show that definition-driven scoring outperforms unified baselines in both expert correlation and downstream task alignment, and that multidimensional supervision improves transfer to conventional IQA benchmarks. However, direct validation on real-world decision-making workflows and robustness under extreme in-the-wild conditions remain open challenges. Future work includes extending concept coverage via larger foundation models, strengthening annotation reliability through expert audits, and validating OASIS in practical image selection and visual pipeline deployment.

\newpage
\subsection*{Reproducibility statement}
To ensure the reproducibility of all experimental results, we detail the complete dataset statistics, evaluation prompts, and dimension catalogues in the Appendices. Training configurations and hardware specifications are reported
in Appendix~\ref{app:learning}. Downstream task model configurations
and evaluation metrics are provided in Appendix~\ref{app:metrics}.

\subsection*{Ethics statement}
The research presented in this paper complies with standard ethical guidelines. The image data utilized in this study are drawn from established public academic benchmarks (BDD100K, NYU Depth V2, MedMNIST+, iSAID, SpaceNet3, KonIQ-10k, SPAQ, ACDC, and LoveDA) in strict accordance with their original licenses and research usage terms. Expert annotations were conducted by professional researchers under informed consent and standard institutional protocols.

\subsection*{AI use statement}
In this work, we explicitly used generative AI tools for two specific tasks:
\begin{enumerate}[leftmargin=1.5em,itemsep=1pt,topsep=2pt]
    \item \textbf{Generating synthetic datasets}: Generative AI models (specifically GPT-5.6, kimi-k2.7, and Claude-Haiku-4.5) were used as teacher models to generate candidate quality scores and descriptive rationales within the SRVP annotation pipeline for curating the MD61-Base training dataset.
    \item \textbf{Aiding and polishing writing}: Large language models were used to assist in language polishing, grammar correction, and improving the overall readability of the English manuscript.
\end{enumerate}
\subsubsection*{Acknowledgments}


This work was supported in part by the National Natural Science Foundation of China under Grants 62501143, 62271119, and 62631005, in part by the Basic Research Program of Jiangsu under Grant BK20251332, and in part by the Key Research and Development Project of Hainan Province under Grant ZDYF2024(LALH)003.

\clearpage
\appendix
\raggedbottom
\numberwithin{equation}{section}
\numberwithin{table}{section}
\numberwithin{figure}{section}
\FloatBarrier

\section{Notations and Statistical Conventions}
\label{app:notation}
The mathematical notations defined in Table~\ref{tab:notation_full} are consistently adopted across the main paper and appendices. Score rating tiers, teacher annotators, and downstream task configurations are indexed by $k$, $e$, and $f$, respectively.

\begin{table}[htbp]
\centering\small
\caption{Comprehensive summary of primary mathematical notations.}
\label{tab:notation_full}
\begin{tabularx}{\linewidth}{@{}p{0.25\linewidth}Y@{}}
\toprule
Symbol & Definition and Semantic Operationalization \\
\midrule
$x_i, d_j$ & The $i$-th image entry and $j$-th natural-language evaluation definition. \\
$q_\theta(x, d)$ & OASIS continuous predicted score for image $x$ conditioned on definition $d$. \\
$\mathcal{D}_{\mathrm{B}}, \mathcal{D}_{\mathrm{O}}$ & Sets of 40 base training dimensions and 21 held-out evaluation dimensions ($\mathcal{D}_{\mathrm{B}} \cap \mathcal{D}_{\mathrm{O}} = \varnothing$). \\
$\mathcal{D}_s, M_s$ & Evaluation dimension set for scenario $s$ and its cardinality $M_s = |\mathcal{D}_s|$. \\
$c_{ij}, n_{ij}$ & Dimension-relevant description rationale and count of valid answer tokens; $t$ indexes token position. \\
$y_{ij}, y^{\mathrm{H}}_{ij}, \widehat y_{ij}$ & Base training reference score, expert consensus reference score, and model prediction. \\
$\phi, \theta$ & Model parameters during Stage-1 description training and Stage-2 scoring training. \\
$v_k, r_k$ & The $k$-th score token and its associated scalar value $r_k = 10k$, $k=0,\dots,10$. \\
$\pi_{bk}$ & Soft target score distribution constructed via adjacent-tier linear interpolation. \\
$p_b(u), \bar p_{bk}$ & Full-vocabulary output probability and normalized probability within scoring subspace. \\
$F_b(k), G_b(k)$ & Cumulative probability distributions of predicted and target score distributions at tier $k$. \\
$\mathcal{L}_{\mathrm{desc}}, \mathcal{L}_{\mathrm{CE}}, \mathcal{L}_{\mathrm{W}}$ & Description log-likelihood loss, full-vocabulary cross-entropy, and normalized Wasserstein loss. \\
$\lambda_{\mathrm{W}}$ & Ordinal Wasserstein loss weight, fixed to 0.5 across all scoring experiments. \\
$a_{ij}, A_{is}$ & Applicability indicator and count of applicable dimensions for image $i$ in scenario $s$. \\
$\widehat Q_s(x_i), Q_s^{\mathrm{H}}(x_i)$ & Model predicted and expert consensus composite scores for image $i$ in scenario $s$. \\
$t_{if}, T_i$ & Per-image downstream task score under configuration $f$ and unweighted task mean across 5 models. \\
$E_{ij}, s_{ij}^{(e)}, \widetilde s_{ij}$ & Count of valid teachers, individual teacher rating, and candidate score mean for pair $(x_i, d_j)$. \\
$\widehat\sigma_j, \Delta_{ii'}^{(j)}, \rho_{ij}$ & Robust candidate score scale estimate, standardized difference, and blind ranking concordance rate. \\
\bottomrule
\end{tabularx}
\end{table}

\FloatBarrier
\section{Dimension Catalogue}
\label{app:ontology}

Table~\ref{tab:ontology} lists the 40 base dimensions and 21 held-out dimensions. Identifiers follow the released definitions. Detailed definitions are provided in Appendix~\ref{app:dimension_definitions}.

{\normalsize
\renewcommand{\dimid}[1]{{\rmfamily #1}}
\setlength{\tabcolsep}{3pt}
\setlength{\LTpre}{0.4em}
\setlength{\LTpost}{0.4em}
\begin{longtable}{@{}p{0.07\linewidth}p{0.70\linewidth}r@{}}
\caption{MD61 dimension catalogue. Valid ratings include all records in each part; MD61-Base includes its internal training, validation, and test splits.}\label{tab:ontology}\\
\toprule
ID & Dimension & Valid ratings\\
\midrule
\endfirsthead
\multicolumn{3}{l}{Table~\thetable\ (continued)}\\
\toprule
ID & Dimension & Valid ratings\\
\midrule
\endhead
\midrule
\multicolumn{3}{r}{Continued on next page}\\
\endfoot
\bottomrule
\endlastfoot
\multicolumn{3}{l}{\textbf{MD61-Base: 40 base dimensions}}\\*
B01 & \dimid{acquisition\_\allowbreak{}artifact\_\allowbreak{}cleanliness} & 24,121\\
B02 & \dimid{layered\_\allowbreak{}structure\_\allowbreak{}observability} & 5,806\\
B03 & \dimid{surface\_\allowbreak{}clarity} & 3,397\\
B04 & \dimid{attribute\_\allowbreak{}observability} & 3,782\\
B05 & \dimid{background\_\allowbreak{}noninterference} & 9,867\\
B06 & \dimid{boundary\_\allowbreak{}separability} & 15,688\\
B07 & \dimid{brightness\_\allowbreak{}suitability} & 14,405\\
B08 & \dimid{color\_\allowbreak{}harmony} & 5,397\\
B09 & \dimid{color\_\allowbreak{}richness} & 9,678\\
B10 & \dimid{composition\_\allowbreak{}balance} & 900\\
B11 & \dimid{contrast\_\allowbreak{}suitability} & 15,704\\
B12 & \dimid{dense\_\allowbreak{}instance\_\allowbreak{}isolation} & 3,572\\
B13 & \dimid{depth\_\allowbreak{}of\_\allowbreak{}field\_\allowbreak{}control} & 5,364\\
B14 & \dimid{depth\_\allowbreak{}structure\_\allowbreak{}observability} & 2,523\\
B15 & \dimid{detail\_\allowbreak{}fidelity} & 25,460\\
B16 & \dimid{layout\_\allowbreak{}coherence} & 6,642\\
B17 & \dimid{entity\_\allowbreak{}recognizability} & 12,223\\
B18 & \dimid{environmental\_\allowbreak{}occlusion\_\allowbreak{}visibility} & 17,480\\
B19 & \dimid{symbol\_\allowbreak{}form\_\allowbreak{}integrity} & 8,433\\
B20 & \dimid{lighting\_\allowbreak{}harmony} & 5,393\\
B21 & \dimid{lighting\_\allowbreak{}Reasonableness} & 23,266\\
B22 & \dimid{material\_\allowbreak{}cue\_\allowbreak{}observability} & 5,394\\
B23 & \dimid{microstructure\_\allowbreak{}resolvability} & 7,603\\
B24 & \dimid{multiscale\_\allowbreak{}resolvability} & 5,100\\
B25 & \dimid{noise\_\allowbreak{}cleanliness} & 5,906\\
B26 & \dimid{oriented\_\allowbreak{}instance\_\allowbreak{}shape\_\allowbreak{}integrity} & 3,081\\
B27 & \dimid{sequential\_\allowbreak{}layout\_\allowbreak{}traceability} & 2,739\\
B28 & \dimid{region\_\allowbreak{}separability} & 28,460\\
B29 & \dimid{surface\_\allowbreak{}region\_\allowbreak{}observability} & 2,494\\
B30 & \dimid{scene\_\allowbreak{}relation\_\allowbreak{}clarity} & 5,720\\
B31 & \dimid{semantic\_\allowbreak{}content\_\allowbreak{}appeal} & 5,392\\
B32 & \dimid{spatial\_\allowbreak{}topology\_\allowbreak{}continuity} & 1,715\\
B33 & \dimid{structural\_\allowbreak{}coherence} & 17,275\\
B34 & \dimid{structured\_\allowbreak{}pattern\_\allowbreak{}parseability} & 6,103\\
B35 & \dimid{subject\_\allowbreak{}emphasis\_\allowbreak{}clarity} & 5,375\\
B36 & \dimid{foreground\_\allowbreak{}background\_\allowbreak{}separability} & 8,915\\
B37 & \dimid{symbol\_\allowbreak{}geometric\_\allowbreak{}regularity} & 8,591\\
B38 & \dimid{symbol\_\allowbreak{}legibility} & 8,591\\
B39 & \dimid{thin\_\allowbreak{}linear\_\allowbreak{}structure\_\allowbreak{}traceability} & 8,768\\
B40 & \dimid{visual\_\allowbreak{}symbol\_\allowbreak{}recognizability} & 1,898\\
\midrule
\multicolumn{2}{l}{MD61-Base total} & 358,221\\
\midrule
\multicolumn{3}{l}{\textbf{MD61-Open: Autonomous driving}}\\*
O01 & \dimid{driving\_\allowbreak{}perception\_\allowbreak{}evidence\_\allowbreak{}mos} & 2,742\\
O02 & \dimid{road\_\allowbreak{}user\_\allowbreak{}instance\_\allowbreak{}resolvability} & 2,656\\
O03 & \dimid{drivable\_\allowbreak{}surface\_\allowbreak{}boundary\_\allowbreak{}clarity} & 2,740\\
O04 & \dimid{lane\_\allowbreak{}marking\_\allowbreak{}traceability} & 1,606\\
O05 & \dimid{road\_\allowbreak{}scene\_\allowbreak{}exposure\_\allowbreak{}evidence\_\allowbreak{}preservation} & 2,742\\
O06 & \dimid{localized\_\allowbreak{}road\_\allowbreak{}glare\_\allowbreak{}nonobstruction} & 2,742\\
\midrule
\multicolumn{3}{l}{\textbf{MD61-Open: Remote sensing}}\\*
O07 & \dimid{aerial\_\allowbreak{}segmentation\_\allowbreak{}evidence\_\allowbreak{}mos} & 1,614\\
O08 & \dimid{aerial\_\allowbreak{}small\_\allowbreak{}structure\_\allowbreak{}resolvability} & 1,614\\
O09 & \dimid{aerial\_\allowbreak{}region\_\allowbreak{}boundary\_\allowbreak{}clarity} & 1,614\\
O10 & \dimid{road\_\allowbreak{}network\_\allowbreak{}traceability} & 1,374\\
O11 & \dimid{atmospheric\_\allowbreak{}ground\_\allowbreak{}evidence\_\allowbreak{}preservation} & 1,614\\
\midrule
\multicolumn{3}{l}{\textbf{MD61-Open: Medical imaging}}\\*
O12 & \dimid{medical\_\allowbreak{}structure\_\allowbreak{}evidence\_\allowbreak{}mos} & 1,379\\
O13 & \dimid{anatomical\_\allowbreak{}boundary\_\allowbreak{}visibility} & 1,377\\
O14 & \dimid{tissue\_\allowbreak{}texture\_\allowbreak{}discriminability} & 1,327\\
O15 & \dimid{medical\_\allowbreak{}microstructure\_\allowbreak{}preservation} & 1,376\\
O16 & \dimid{medical\_\allowbreak{}intensity\_\allowbreak{}structure\_\allowbreak{}separation} & 1,380\\
\midrule
\multicolumn{3}{l}{\textbf{MD61-Open: Depth estimation}}\\*
O17 & \dimid{monocular\_\allowbreak{}depth\_\allowbreak{}evidence\_\allowbreak{}mos} & 755\\
O18 & \dimid{occlusion\_\allowbreak{}boundary\_\allowbreak{}depth\_\allowbreak{}clarity} & 754\\
O19 & \dimid{perspective\_\allowbreak{}scale\_\allowbreak{}cue\_\allowbreak{}consistency} & 754\\
O20 & \dimid{surface\_\allowbreak{}gradient\_\allowbreak{}depth\_\allowbreak{}observability} & 755\\
O21 & \dimid{localized\_\allowbreak{}highlight\_\allowbreak{}depth\_\allowbreak{}evidence\_\allowbreak{}preservation} & 755\\
\midrule
\multicolumn{2}{l}{MD61-Open total} & 33,670\\
\end{longtable}
}
\FloatBarrier

\section{Image Data Sources and Benchmark Construction}
\label{app:data}
\subsection{MD61-Base Training Suite}
The 19 image sources comprising MD61-Base are drawn from established public benchmarks across natural scenes, fine art, text and document layouts, road scenes, depth maps, medical imaging, and remote sensing:
SPAQ, KonIQ-10k, TID2013, COCO2017, Visual Genome, OpenImages V7, VisDrone, TextOCR, NYU Depth V2, SpaceNet3 Roads, BDD100K, MedMNIST+, iSAID, DocLayNet, DocBank, OmniDocBench, AVA, ArtiMuse-10K, and PARA. 
Internal training, validation, and test splits contain 300,992, 18,155, and 39,074 annotations, respectively, all retaining structured descriptive rationales paired with score labels.

\subsection{MD61-Open Held-Out Benchmark}
MD61-Open comprises 1,082 clean source images selected from public validation and test sets, strictly isolated from the training distribution:
\begin{itemize}[leftmargin=1.5em,itemsep=1pt,topsep=2pt]
    \item \textbf{Autonomous Driving}: 457 source scenes selected from the BDD100K validation split~\citep{yu2020}.
    \item \textbf{Depth Estimation}: 126 indoor RGB-D scenes from the NYU Depth V2 test partition~\citep{silberman2012}.
    \item \textbf{Medical Imaging}: 230 biomedical images across 5 modalities from MedMNIST+~\citep{yang2023med} (ChestMNIST, DermaMNIST, OCTMNIST, PathMNIST, PneumoniaMNIST).
    \item \textbf{Remote Sensing}: 269 aerial and satellite images, including 215 high-resolution aerial scenes from iSAID~\citep{zamir2019} and 54 road network extraction tiles from SpaceNet3~\citep{hetang2024}.
\end{itemize}
For each pristine source image, five progressive levels of directional physical degradation are synthesized (underexposure, high-frequency blur/attenuation, localized glare, radiographic contrast loss, and atmospheric obscuration), yielding a total evaluation benchmark of $1{,}082 \times 6 = 6{,}492$ image variants.

\begingroup
\section{MD61-Open Annotation Reliability}
\label{app:annotation_reliability}

\paragraph{Annotator background.}
All five experts who annotated MD61-Open are professional researchers in computer vision. Before annotation began, each received training on the scoring criteria for all evaluation dimensions.

\paragraph{Rating procedure.}
Two experts independently rated each applicable dimension of each image on a scale from 0 to 100, without seeing each other's rating. If their initial ratings differed by more than 20 points, a third expert adjudicated the case and provided a rating. The final reference score is the arithmetic mean of all ratings for that record.

\paragraph{Overall agreement and disagreement.}
The analysis covers 33,670 image--dimension pairs across 6,492 images and 21 scoring dimensions. Table~\ref{tab:annotation_reliability} shows the distribution of differences between the two initial ratings and how often a third expert adjudicated.

\begin{table}[H]
\normalsize\rmfamily
\setlength{\tabcolsep}{3pt}
\renewcommand{\arraystretch}{1.0}
\centering

\caption{Absolute differences between the two initial ratings and frequency of third-expert adjudication.}
\label{tab:annotation_reliability}
\begin{tabular}{@{}lrr@{}}
\toprule
Absolute difference & Records & Share of all records \\
\midrule
0--10 points & 17,483 & 51.92\% \\
11--20 points & 11,262 & 33.45\% \\
Over 20 points (third expert) & 4,925 & 14.63\% \\
\midrule
Total & 33,670 & 100.00\% \\
\bottomrule
\end{tabular}
\end{table}

Table~\ref{tab:annotator_scores} reports the correlation and mean absolute error between each of the five annotators' ratings and the final reference scores.

\begin{table}[H]
\normalsize\rmfamily
\setlength{\tabcolsep}{3pt}
\renewcommand{\arraystretch}{1.0}
\centering

\caption{Correlation and mean absolute error between each annotator's ratings and the final reference scores.}
\label{tab:annotator_scores}
\begin{tabular}{@{}lrrrr@{}}
\toprule
Annotator & Ratings & PLCC & SRCC & MAE (points) \\
\midrule
R01 & 14,608 & 0.948 & 0.945 & 5.897 \\
R02 & 14,329 & 0.945 & 0.942 & 6.157 \\
R03 & 14,590 & 0.957 & 0.951 & 5.629 \\
R04 & 14,346 & 0.956 & 0.953 & 5.963 \\
R05 & 14,392 & 0.949 & 0.946 & 5.854 \\
\bottomrule
\end{tabular}
\end{table}

\section{Two-Stage Training and Ordinal Scoring}
\label{app:learning}

The backbone is Qwen3-VL-8B-Instruct. RGB inputs preserve their original aspect ratios. The long edge is resized to 720 for remote-sensing and document images and to 448 for all other domains. Stage 1 updates the visual modules and applies LoRA to the language modules. After training, the visual updates are retained and the language LoRA is merged; the resulting model initializes Stage 2. We denote the parameters during description learning by $\phi$ and the scoring parameters optimized after initialization by $\theta$.

\begin{table}[H]
\centering
\small
\caption{Two-stage training configuration on MD61-Base.}
\label{tab:training_config}
\setlength{\tabcolsep}{4pt}
\renewcommand{\arraystretch}{1.05}

\begin{tabularx}{5.5in}{@{}
>{\raggedright\arraybackslash}p{2.15in}
>{\centering\arraybackslash}X
>{\centering\arraybackslash}X
@{}}
\toprule
Configuration
& Description learning (Stage 1)
& Score learning (Stage 2) \\
\midrule
Learning rate
& $4\times10^{-5}$
& $2\times10^{-5}$ \\

Weight decay
& 0.05
& 0 \\

LoRA rank / alpha
& 16 / 32
& 128 / 256 \\

LoRA dropout
& 0.05
& 0.05 \\

GPUs / batch size per GPU
& 4 / 64
& 4 / 64 \\

Gradient accumulation / global batch size
& 1 / 256
& 1 / 256 \\

Schedule / warmup ratio
& cosine / 0.03
& cosine / 0.03 \\
\bottomrule
\end{tabularx}
\end{table}

Training uses four NVIDIA RTX PRO 6000 GPUs with BF16, SDPA, and gradient checkpointing. The software environment consists of PyTorch 2.10.0+cu128, Transformers 4.57.0, PEFT 0.17.1, and Accelerate 1.7.0.

\subsection{Description Supervision}
\label{app:description_supervision}

Stage-1 description supervision is constructed according to the training-data configuration. In IQA transfer experiments that exclude MD61, description pretraining uses the training images of the corresponding IQA datasets together with image-quality descriptions generated by GPT-5.4. The K setting uses KonIQ, whereas the K+S setting uses KonIQ and SPAQ; neither setting introduces MD61 data.

The complete description dataset and the current mini-batch are defined as
\begin{equation}
\mathcal{T}_{\mathrm{desc}}
=
\{(x_i,d_j,c_{ij})\mid (i,j)\in\Omega_{\mathrm{desc}}\},
\qquad
\mathcal{B}_{\mathrm{desc}}\subseteq\Omega_{\mathrm{desc}}.
\label{eq:desc_dataset}
\end{equation}
Here, $c_{ij}=(c_{ij}^{1},\ldots,c_{ij}^{n_{ij}})$ is the valid response sequence, including the end-of-sequence token, and $c_{ij}^{<t}$ denotes the response prefix before position $t$. The loss is
\begin{equation}
\mathcal{L}_{\mathrm{desc}}(\phi)
=
-\frac{1}{N_{\mathrm{desc}}}
\sum_{(i,j)\in\mathcal{B}_{\mathrm{desc}}}
\sum_{t=1}^{n_{ij}}
\log p_{\phi}
\left(c_{ij}^{t}\mid x_i,d_j,c_{ij}^{<t}\right),
\qquad
N_{\mathrm{desc}}
=
\sum_{(i,j)\in\mathcal{B}_{\mathrm{desc}}}
n_{ij}.
\label{eq:descloss}
\end{equation}

Both summation and normalization use valid response tokens in the current mini-batch, while prompt positions are masked. Different definitions applied to the same image form separate training examples. The target description explains the strengths, defects, and effects of the relevant regions.

\subsection{Score Data and Definition Augmentation}
\label{app:score_data}

The score dataset and definition augmentation are defined as
\begin{equation}
\mathcal{T}_{\mathrm{score}}
=
\{(x_i,d_j,y_{ij})\mid (i,j)\in\Omega_{\mathrm{score}}\},
\qquad
\widetilde d_b=\mathcal{A}(d_b;\xi_b).
\label{eq:score_dataset}
\end{equation}
The score mini-batch has size $B$, where $b=1,\ldots,B$ indexes one $(i,j)$ pair in the batch; thus, $(x_b,d_b,y_b)$ denotes the corresponding record. The variable $\xi_b$ specifies the random augmentation applied at that access, while an unaugmented record uses the identity transformation. Synonym rewriting and dimension-name replacement preserve the evaluation object, scope of applicability, evidence direction, and score guidance; the image and label remain unchanged.

\subsection{Score Vocabulary}
\label{app:score_vocabulary}

After freezing the model trained in Stage 1, quality-related tokens are selected from its full vocabulary $\mathcal{V}$. Each candidate must be independently encoded as a single token by the backbone tokenizer. Given high- and low-quality textual contexts, the quality tendency of a candidate token is defined using its next-token logits:
\begin{equation}
\eta(v)=\ell_{\mathrm{high}}(v)-\ell_{\mathrm{low}}(v).
\label{eq:tokenrank}
\end{equation}

The candidates are sorted by $\eta(v)$, and 11 tokens are selected at equally spaced ranking positions:
\begin{equation}
\mathcal{V}_q=\{v_0,\ldots,v_{10}\}\subset\mathcal{V},
\qquad
r_k=10k,\quad k=0,\ldots,10.
\label{eq:score_vocabulary}
\end{equation}

The token semantics provide an initial ordering, while the scoring stage learns the output probability at each level under reference-score supervision. The selection procedure uses textual contexts only.

\subsection{Continuous Labels and Soft Targets}
\label{app:soft_targets}

For a reference score $y_b\in[0,100]$, define
\begin{equation}
k_b=\min\left(\left\lfloor\frac{y_b}{10}\right\rfloor,9\right),
\qquad
\alpha_b=\frac{y_b}{10}-k_b.
\label{eq:soft_label_index}
\end{equation}
Here, $k_b$ is the lower index of the two adjacent interpolation levels. The target probabilities are
\begin{equation}
\pi_{bk}=
\begin{cases}
1-\alpha_b, & k=k_b,\\
\alpha_b, & k=k_b+1,\\
0, & \text{otherwise}.
\end{cases}
\label{eq:soft_label}
\end{equation}

They satisfy
\begin{equation}
\sum_{k=0}^{10}\pi_{bk}=1,
\qquad
\sum_{k=0}^{10}r_k\pi_{bk}=y_b.
\end{equation}
When $y_b=0$, all probability mass is assigned to $v_0$; when $y_b=100$, $k_b=9$, $\alpha_b=1$, and all mass is assigned to $v_{10}$. Thus, the distribution encodes one continuous target through linear interpolation.

\subsection{Full-Vocabulary Cross-Entropy and Ordinal Distance}
\label{app:ordinal_loss}

At the designated scoring position, let $z_{\theta,b}(u)$ denote the logit of token $u\in\mathcal{V}$. The full-vocabulary probability and cross-entropy loss are
\begin{equation}
p_b(u)\equiv p_\theta(u\mid x_b,\widetilde d_b)
=
\frac{\exp z_{\theta,b}(u)}
{\sum_{u'\in\mathcal{V}}\exp z_{\theta,b}(u')},
\end{equation}
\begin{equation}
\mathcal{L}_{\mathrm{CE}}
=
-\frac{1}{B}
\sum_{b=1}^{B}
\sum_{k=0}^{10}
\pi_{bk}\log p_b(v_k).
\label{eq:full_vocab_ce}
\end{equation}

Full-vocabulary normalization makes the score tokens compete with all other tokens. Restricting the distribution to the scoring subspace gives
\begin{equation}
\overline p_{bk}
=
\frac{p_b(v_k)}
{\sum_{h=0}^{10}p_b(v_h)}
=
\overline p_\theta(v_k\mid x_b,\widetilde d_b),
\qquad
F_b(k)=\sum_{h=0}^{k}\overline p_{bh},
\qquad
G_b(k)=\sum_{h=0}^{k}\pi_{bh}.
\label{eq:cdf}
\end{equation}

The normalized first-order Wasserstein distance is
\begin{equation}
\begin{aligned}
\mathcal{L}_{\mathrm{W}}
&=
\frac{1}{B}
\sum_{b=1}^{B}
\frac{1}{100}
\sum_{k=0}^{9}
(r_{k+1}-r_k)
\left|F_b(k)-G_b(k)\right|\\
&=
\frac{1}{10B}
\sum_{b=1}^{B}
\sum_{k=0}^{9}
\left|F_b(k)-G_b(k)\right|.
\end{aligned}
\label{eq:wasserstein}
\end{equation}

The two forms are equivalent, and $\mathcal{L}_{\mathrm{W}}\in[0,1]$. The final objective follows Eq.~\eqref{eq:5} in the main text, with $\lambda_{\mathrm{W}}=0.5$. The scoring stage supervises only the designated scoring position and does not include an EOS loss. The description stage retains the autoregressive objective with the end-of-sequence token. During inference, continuous scores are decoded as:
\begin{equation}
q_\theta(x,d)
= \sum_{k=0}^{10} r_k \bar p_\theta(v_k\mid x,d).
\label{eq:decode}
\end{equation}

\section{SRVP Annotation and Blind Rank Verification}
\label{app:srvp}

SRVP is used to acquire additional training annotations for the base dimensions.

\subsection{Candidate Scores}
\label{app:candidate_scores}

Let $s_{ij}^{(e)}$ denote the score assigned to the image--definition pair $(x_i,d_j)$ by the $e$-th valid teacher. Given $E_{ij}\geq1$ valid teachers, the candidate mean is
\begin{equation}
\widetilde s_{ij}
=
\frac{1}{E_{ij}}
\sum_{e=1}^{E_{ij}}s_{ij}^{(e)}.
\label{eq:mean}
\end{equation}

For newly added records accepted by the gate, we use $y_{ij}=\widetilde s_{ij}$ as score supervision. Reused human labels retain their matched scores. The evidence description $c_{ij}$ is stored separately for each dimension, while the sources of teacher scores and descriptions are recorded independently.

\subsection{Blind Ranking Groups}
\label{app:blind_ranking}

Let $\mathcal{I}_j$ be the set of image indices with candidate scores for dimension $j$. We estimate the scale using the median absolute deviation:
\begin{equation}
\widehat\sigma_j
=
1.4826\operatorname{median}_{i\in\mathcal{I}_j}
\left|
\widetilde s_{ij}
-
\operatorname{median}_{h\in\mathcal{I}_j}
\widetilde s_{hj}
\right|,
\qquad
\Delta_{ii'}^{(j)}
=
\frac{
\left|\widetilde s_{ij}-\widetilde s_{i'j}\right|
}{
\max(\widehat\sigma_j,\epsilon)
}.
\label{eq:mad}
\end{equation}

Here, $i'$ is a reference image for the same dimension, and $\epsilon>0$ ensures a valid denominator. Near/Far triplets are constructed from the standardized score differences to cover small and large quality gaps. Candidate scores are used only for group selection; ranking reviewers see only the images and the definition and provide a relative ordering and confidence level.

\subsection{Acceptance Rule}
\label{app:acceptance_rule}

Let $N_{\mathrm{agree}}^{(ij)}$ and $N_{\mathrm{conflict}}^{(ij)}$ count valid comparisons whose blind ranking agrees or conflicts with the candidate ordering, respectively. When their sum is positive, define
\begin{equation}
\rho_{ij}
=
\frac{
N_{\mathrm{agree}}^{(ij)}
}{
N_{\mathrm{agree}}^{(ij)}
+
N_{\mathrm{conflict}}^{(ij)}
}.
\label{eq:rank}
\end{equation}

A record is accepted if $\rho_{ij}\geq\rho_{\min}$ and no high-confidence severe contradiction is observed. The accepted score is the candidate mean in Eq.~\eqref{eq:mean}. Filtered records are added to the reference pool, from which Near/Far references are selected for subsequent incremental candidates.

\begingroup

\section{Dimension-Dependent Ranking on Undegraded Original Images}
\label{app:rank_reversal}

The degraded images in MD61-Open may provide a common signal of overall degradation severity across dimensions. We use only the 1,082 undegraded original images to test whether OASIS recovers a reversal in preference between two images when the evaluation dimension changes.

\paragraph{Sample selection.}
We select two distinct images from the same source dataset among the 1,082 originals. A combination of an image pair and a dimension pair is eligible if both images have reference scores on both dimensions, a different image scores higher on each dimension, and the two reference scores differ by more than 20 points on each dimension.

\paragraph{Joint ordering accuracy.}
A combination counts as correct only if the model ranks the image with the higher reference score first on both dimensions. A predicted tie counts as an error. Joint ordering accuracy is the proportion of eligible combinations that are correct.

\paragraph{Results.}
Filtering yields 17,545 eligible combinations involving 507 original images and 33 dimension pairs. Table~\ref{tab:rank_reversal} reports OASIS's dimension-dependent ranking results on these images.

\begin{table}[H]
\normalsize\rmfamily
\setlength{\tabcolsep}{3pt}
\renewcommand{\arraystretch}{1.0}
\centering

\caption{Joint ordering results on the undegraded original images in MD61-Open.}
\label{tab:rank_reversal}
\begin{tabular}{@{}lrrr@{}}
\toprule
Input setting & \shortstack[r]{Eligible\\combinations} & \shortstack[r]{Jointly correct\\combinations} & \shortstack[r]{Joint ordering\\accuracy} \\
\midrule
Image only & 17,545 & 0 & 0.00\% \\
Shared MOS prompt & 17,545 & 0 & 0.00\% \\
Name only & 17,545 & 4,782 & 27.26\% \\
Definition only & 17,545 & \iqasecond{10,331} & \iqasecond{58.88\%} \\
Full prompt & 17,545 & \iqabest{12,321} & \iqabest{70.23\%} \\
\bottomrule
\end{tabular}
\end{table}

With either the shared MOS prompt or image-only input, the image ordering is necessarily the same for both dimensions, giving zero jointly correct combinations. The same holds for any model that outputs only a generic quality score. The full prompt achieves 70.23\% joint ordering accuracy, showing that OASIS scores depend on the dimension definition even in the absence of synthetic degradation.

\begin{figure}[H]
\centering\small
\begin{minipage}[t]{0.47\linewidth}
\centering\includegraphics[width=\linewidth]{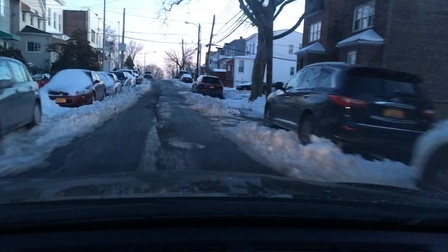}\par Image A
\end{minipage}\hfill
\begin{minipage}[t]{0.47\linewidth}
\centering\includegraphics[width=\linewidth]{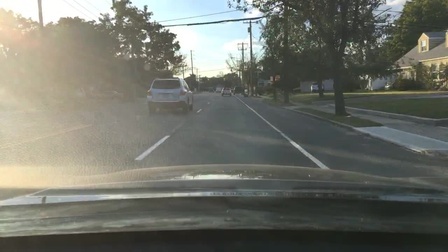}\par Image B
\end{minipage}
\par\smallskip
\setlength{\tabcolsep}{3pt}
\renewcommand{\arraystretch}{0.8}
\begin{tabular}{@{}lrrrr@{}}
\toprule
Evaluation dimension & \shortstack[r]{Image A\\reference} & \shortstack[r]{Image B\\reference} & \shortstack[r]{Image A\\prediction} & \shortstack[r]{Image B\\prediction} \\
\midrule
Lane-marking traceability & 21 & 73 & 22.2 & 74.3 \\
Localized road-glare non-obstruction & 95 & 36 &74.1& 38.2 \\
\bottomrule
\end{tabular}
\caption{Two original BDD100K images. The lane markings are difficult to discern in image A. In image B, the markings are clearer and there is pronounced glare on the left. OASIS correctly recovers the opposite preferences under the two dimensions.}
\label{fig:rank_reversal_case}
\end{figure}
\par
\endgroup

\begingroup
\section{Effect of Score-Based Image Selection on Downstream Tasks}
\label{app:downstream_filtering}

Table~\ref{tab:downstream} shows that OASIS scores correlate with downstream task performance. We next test whether using these scores to select training images improves road object detection and remote-sensing image segmentation.

\paragraph{Data.}
The road detection candidate pool comprises 3,000 images drawn at random from BDD100K and 1,500 ACDC~\citep{sakaridis2021acdc} images degraded by a range of weather conditions. These two sources represent higher- and lower-quality data, respectively. For remote-sensing segmentation, we draw a candidate pool of 1,500 images from LoveDA~\citep{wang2021loveda}.

\paragraph{Selection methods.}
We compare four training sets obtained using no filtering, random selection, selection by Qwen3-VL-8B-Instruct (Qwen), and selection by OASIS. Qwen and OASIS score each image on the MD61-Open dimensions for its domain. We rank images by their mean score across dimensions and discard the lowest-scoring images. The selection groups retain 3,000 images for detection and 1,200 for segmentation.

\paragraph{Training and evaluation.}
For road detection, we initialize Faster R-CNN ResNet50-FPN with the \texttt{COCO\_V1} pretrained weights. We evaluate eight object classes on all 10,000 images in the official BDD100K validation set. For remote-sensing segmentation, we use DeepLabV3+ with an ImageNet-pretrained ResNet50 backbone and evaluate seven classes on a fixed subset of 500 images from the official LoveDA validation set. Within each task, all groups use the same model, training settings, number of updates, and evaluation set.

\begin{table}[H]
\normalsize\rmfamily
\setlength{\tabcolsep}{3pt}
\renewcommand{\arraystretch}{1.0}
\centering

\caption{Road object detection. Values are means $\pm$ standard deviations across three training runs.}
\label{tab:downstream_filtering}
\begin{tabularx}{\linewidth}{@{}>{\raggedright\arraybackslash}p{0.26\linewidth}*{4}{>{\centering\arraybackslash}X}@{}}
\toprule
Selection method & 500 steps & 1,000 steps & 2,000 steps & 3,000 steps \\
\midrule
\multicolumn{5}{@{}l}{\textbf{mAP@50} $\uparrow$} \\
Unfiltered & 26.75 $\pm$ 1.91 & 31.17 $\pm$ 1.24 & 36.22 $\pm$ 0.83 & \iqasecond{42.29 $\pm$ 0.15} \\
Random selection & 25.45 $\pm$ 1.19 & \iqasecond{33.03 $\pm$ 0.76} & 36.71 $\pm$ 1.31 & 42.06 $\pm$ 0.35 \\
Qwen & \iqasecond{28.86 $\pm$ 1.55} & 32.81 $\pm$ 1.28 & \iqasecond{37.95 $\pm$ 1.02} & 42.20 $\pm$ 0.15 \\
OASIS & \iqabest{30.18 $\pm$ 0.58} & \iqabest{34.15 $\pm$ 1.04} & \iqabest{38.65 $\pm$ 0.60} & \iqabest{43.29 $\pm$ 0.08} \\
\addlinespace[3pt]
\multicolumn{5}{@{}l}{\textbf{mAP@50:95} $\uparrow$} \\
Unfiltered & 12.49 $\pm$ 0.73 & 15.04 $\pm$ 0.46 & 17.87 $\pm$ 0.29 & \iqasecond{22.39 $\pm$ 0.09} \\
Random selection & 12.07 $\pm$ 0.25 & 15.64 $\pm$ 0.24 & 18.31 $\pm$ 0.42 & 22.05 $\pm$ 0.14 \\
Qwen & \iqasecond{12.75 $\pm$ 0.33} & \iqasecond{15.72 $\pm$ 0.27} & \iqasecond{18.96 $\pm$ 0.52} & 22.36 $\pm$ 0.07 \\
OASIS & \iqabest{14.09 $\pm$ 0.43} & \iqabest{16.67 $\pm$ 0.77} & \iqabest{19.17 $\pm$ 0.26} & \iqabest{22.69 $\pm$ 0.10} \\
\bottomrule
\end{tabularx}
\end{table}

For road detection, OASIS selection achieves the highest values for both metrics at every reported training step. Thus, the selected images yield higher detection precision for the same number of updates.

\begin{table}[H]
\normalsize\rmfamily
\setlength{\tabcolsep}{3pt}
\renewcommand{\arraystretch}{1.0}
\centering

\caption{Remote-sensing image segmentation. Values are mIoU $\uparrow$, reported as means $\pm$ standard deviations across three training runs.}
\label{tab:selection_seg}
\begin{tabularx}{\linewidth}{@{}>{\raggedright\arraybackslash}p{0.26\linewidth}*{4}{>{\centering\arraybackslash}X}@{}}
\toprule
Selection method & 500 steps & 1,000 steps & 2,000 steps & 3,000 steps \\
\midrule
Unfiltered & 42.40 $\pm$ 1.83 & 45.97 $\pm$ 1.02 & 48.00 $\pm$ 0.25 & 49.28 $\pm$ 1.65 \\
Random selection & 41.99 $\pm$ 2.35 & \iqabest{47.60 $\pm$ 1.84} & 47.98 $\pm$ 0.72 & 47.57 $\pm$ 1.74 \\
Qwen & \iqasecond{42.64 $\pm$ 2.91} & 46.42 $\pm$ 0.95 & \iqasecond{50.03 $\pm$ 0.29} & \iqasecond{49.56 $\pm$ 0.08} \\
OASIS & \iqabest{43.88 $\pm$ 2.25} & \iqasecond{47.17 $\pm$ 1.87} & \iqabest{50.25 $\pm$ 0.36} & \iqabest{49.83 $\pm$ 1.42} \\
\bottomrule
\end{tabularx}
\end{table}

For remote-sensing segmentation, OASIS selection outperforms both the unfiltered and the Qwen-selected groups at all four training checkpoints. Even after removing 20\% of the candidate images, the retained images support better mean segmentation performance.

The two experiments provide further evidence of the utility of OASIS on downstream tasks. After filtering the candidate pool, OASIS selection yields better mean performance than the unfiltered group on both road object detection and remote-sensing segmentation. These results show that the images OASIS selects support downstream training and that score-based selection can improve performance on practical tasks.
\par
\endgroup

\begingroup
\section{Training Data Scale Ablation}
\label{app:domain_finetune}
\label{sec:data-scale-ablation}

\paragraph{Experimental setup.}
We compare four single-domain models trained on driving, remote sensing, medical imaging, or depth estimation data with models trained on 5\%, 10\%, 20\%, 50\%, or 100\% of the MD61-Base training set. Each proportional subset retains all 40 base dimensions and their relative frequencies. We train each model independently under the same training and evaluation protocol as in Table~\ref{tab:expert_ratings}. Table~\ref{tab:data-scale-best-domain} reports the best results for each training configuration.

\begin{table}[H]
\normalsize\rmfamily
\setlength{\tabcolsep}{3pt}
\renewcommand{\arraystretch}{1.0}
\centering

\caption{Ablation across four test domains and different training-set sizes (PLCC/SRCC).}
\label{tab:data-scale-best-domain}
\begin{tabularx}{\linewidth}{@{}>{\raggedright\arraybackslash}p{0.27\linewidth}*{5}{>{\centering\arraybackslash}X}@{}}
\toprule
\shortstack[l]{Training setting\\(dims./labels)} & \shortstack{Autonomous\\driving (6)} & \shortstack{Depth\\estimation\\(5)} & \shortstack{Medical\\imaging (5)} & \shortstack{Remote\\sensing (5)} & \shortstack{Overall\\(21 dims.)} \\
\midrule
Driving (8/14,084) & 0.810/0.825 & 0.826/0.795 & 0.782/0.773 & 0.779/0.785 & 0.800/0.796 \\
Remote sensing (12/18,027) & 0.787/0.801 & 0.770/0.733 & 0.780/0.768 & \iqasecond{0.828}/0.840 & 0.791/0.786 \\
Medical imaging (5/18,702) & 0.791/0.801 & \iqasecond{0.849}/\iqasecond{0.811} & \iqabest{0.819}/\iqabest{0.809} & 0.764/0.755 & 0.805/0.794 \\
Depth (9/11,251) & 0.767/0.794 & 0.830/0.800 & 0.754/0.762 & 0.782/0.783 & 0.782/0.785 \\
\midrule
Base 5\% (40/15,050) & 0.815/0.819 & 0.826/0.787 & 0.797/0.787 & 0.809/0.834 & 0.812/0.807 \\
Base 10\% (40/30,099) & 0.823/0.825 & 0.832/0.794 & 0.792/0.784 & 0.826/0.843 & 0.818/0.812 \\
Base 20\% (40/60,198) & 0.819/0.824 & \iqabest{0.852}/0.810 & 0.802/0.793 & \iqabest{0.834}/\iqabest{0.848} & \iqasecond{0.826}/0.819 \\
Base 50\% (40/150,496) & \iqasecond{0.826}/\iqasecond{0.831} & 0.845/0.804 & 0.804/0.796 & 0.826/\iqasecond{0.846} & 0.825/\iqasecond{0.820} \\
Base 100\% (40/300,992) & \iqabest{0.832}/\iqabest{0.835} & \iqasecond{0.849}/\iqabest{0.813} & \iqasecond{0.810}/\iqasecond{0.799} & 0.826/0.844 & \iqabest{0.829}/\iqabest{0.823} \\
\bottomrule
\end{tabularx}
\end{table}
\begin{figure}[H]
\centering
\includegraphics[width=\linewidth]{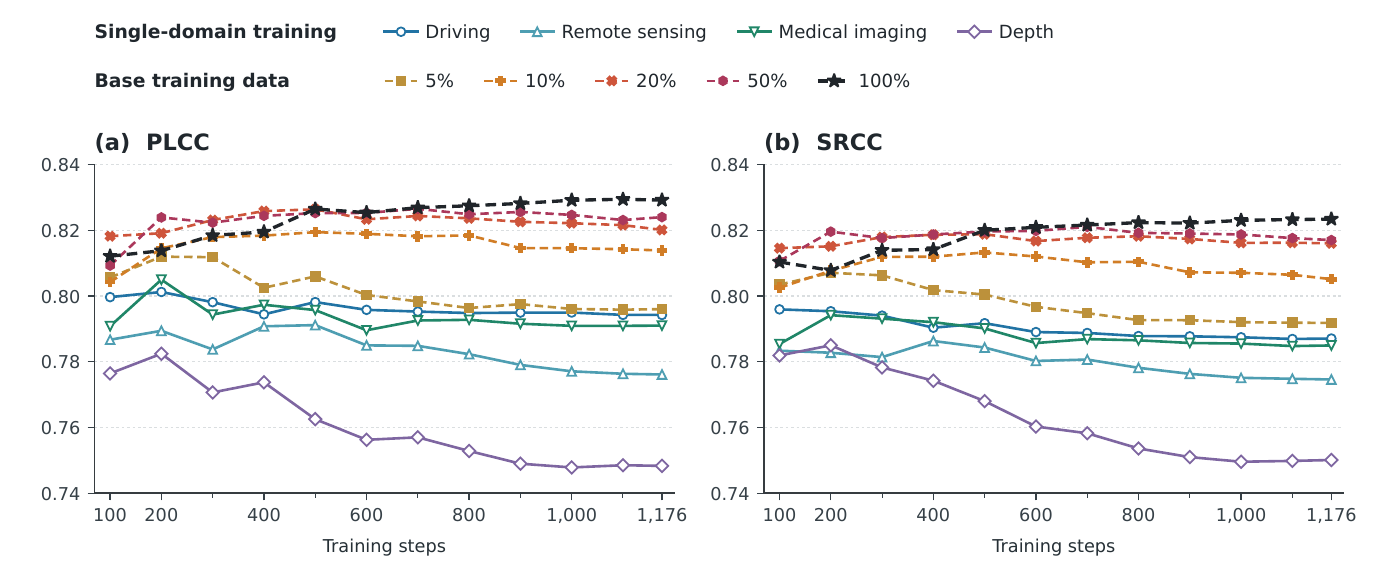}
\caption{Performance of each training-data configuration at different numbers of training steps.}
\label{fig:data-scale-curves}
\end{figure}

In Table~\ref{tab:data-scale-best-domain}, the 5\% subset is comparable in size to the data used by each of the four single-domain models. Its overall PLCC and SRCC are 0.812 and 0.807, respectively, each higher than the best single-domain result for that metric. Its SRCC approaches the full model's value of 0.823 reported in the main text. Figure~\ref{fig:data-scale-curves} further shows that, at matched training steps, multidimensional training consistently achieves higher overall PLCC and SRCC than training on fewer domains, demonstrating a substantial benefit from multidimensional training.
\par
\endgroup

\begingroup
\section{Compositional Generalization and Evaluation on User-Defined Dimensions}
\label{app:novel_concept}

The main text reports OASIS's performance on autonomous driving, remote sensing, medical imaging, and depth estimation. To examine the limits of its scoring ability, we introduce images of underwater scenes, industrial surfaces, galaxies, and printed circuit boards (PCBs), four domains absent from MD61. We designed eight scoring dimensions for the downstream tasks in these domains and obtained reference scores using the same procedure as for MD61-Open. Figure~\ref{fig:xd_four_domain_examples} shows examples from the new domains.

\begin{figure}[H]
\centering\small
\setlength{\tabcolsep}{2pt}
\renewcommand{\arraystretch}{0.9}
\begin{minipage}[t]{0.485\linewidth}
\centering
\fixedfigure{\linewidth}{43mm}{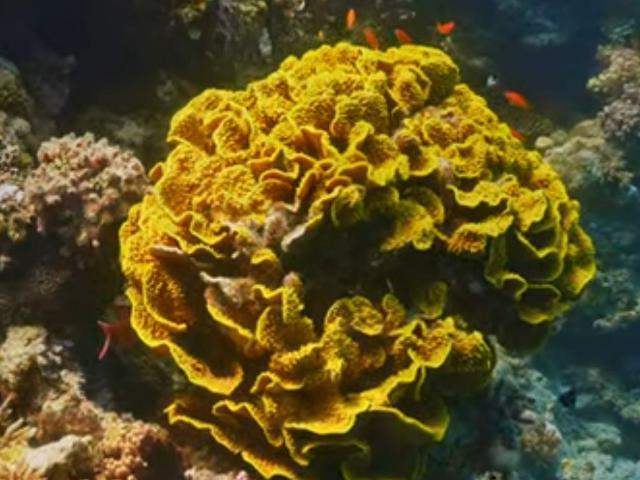}
\par\smallskip (a) Underwater images\par\smallskip
\begin{tabularx}{\linewidth}{@{}Yrrr@{}}
\toprule
Dimension & Ref. & Qwen & OASIS \\
\midrule
N01 Body morphology & 76.0 & 95.0 & 74.3 \\
N02 Surface color and texture & 86.0 & 95.0 & 77.6 \\
\bottomrule
\end{tabularx}
\end{minipage}\hfill
\begin{minipage}[t]{0.485\linewidth}
\centering
\fixedfigure{\linewidth}{43mm}{}
\par\smallskip (b) Industrial surfaces\par\smallskip
\begin{tabularx}{\linewidth}{@{}Yrrr@{}}
\toprule
Dimension & Ref. & Qwen & OASIS \\
\midrule
N03 Fine edges and gaps & 79.0 & 75.0 & 56.4 \\
N04 Local irregularity cues & 61.0 & 95.0 & 60.2 \\
\bottomrule
\end{tabularx}
\end{minipage}
\par\medskip
\begin{minipage}[t]{0.485\linewidth}
\centering
\fixedfigure{\linewidth}{43mm}{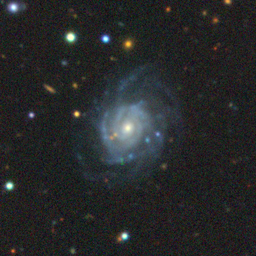}
\par\smallskip (c) Galaxy images\par\smallskip
\begin{tabularx}{\linewidth}{@{}Yrrr@{}}
\toprule
Dimension & Ref. & Qwen & OASIS \\
\midrule
N05 Core--outer structure relation & 82.0 & 85.0 & 51.6 \\
N06 Spiral arms and other local structures & 58.0 & 75.0 & 24.9 \\
\bottomrule
\end{tabularx}
\end{minipage}\hfill
\begin{minipage}[t]{0.485\linewidth}
\centering
\fixedfigure{\linewidth}{43mm}{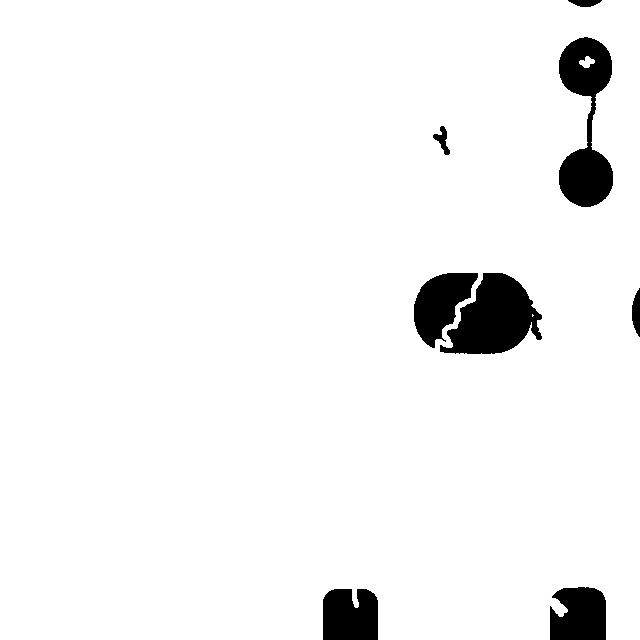}
\par\smallskip (d) PCB images\par\smallskip
\begin{tabularx}{\linewidth}{@{}Yrrr@{}}
\toprule
Dimension & Ref. & Qwen & OASIS \\
\midrule
N07 Trace breaks and narrow gaps & 87.0 & 95.0 & 52.4 \\
N08 Bridges and trace separation & 84.0 & 75.0 & 45.5 \\
\bottomrule
\end{tabularx}
\end{minipage}
\caption{Original images and examples of task-specific scores for the four domains. Ref. denotes the reference score. Qwen denotes Qwen3-VL-8B-Instruct.}
\label{fig:xd_four_domain_examples}
\end{figure}

Underwater imagery and industrial surfaces are absent from MD61, but their scoring dimensions involve concepts such as edges and textures that are already represented in MD61-Base. These domains therefore test the compositional generalization studied in this work. Galaxy and PCB images involve specialized visual features and domain knowledge. We use them primarily to test whether OASIS can accurately score entirely unseen dimensions. Table~\ref{tab:novel_concept} compares scoring models on the four new domains.

\begin{table}[H]
\normalsize\rmfamily
\setlength{\tabcolsep}{3pt}
\renewcommand{\arraystretch}{1.0}
\centering

\caption{Scoring models on the four new domains (PLCC/SRCC).}
\label{tab:novel_concept}
\begin{tabularx}{\linewidth}{@{}>{\raggedright\arraybackslash}p{0.30\linewidth}*{4}{>{\centering\arraybackslash}X}@{}}
\toprule
Scoring model & \shortstack{Underwater\\imagery} & \shortstack{Industrial\\inspection} & Galaxy & \shortstack{Printed circuit\\board} \\
\midrule
Qwen3-VL-8B-Instruct & 0.818/0.729 & 0.565/0.522 & 0.469/0.441 & -0.021/0.006 \\
GPT-5.6 & 0.820/0.793 & 0.504/0.436 & 0.466/0.465 & \iqasecond{0.112}/\iqasecond{0.080} \\
kimi-k2.7 & 0.772/0.765 & 0.553/0.497 & \iqabest{0.529}/\iqabest{0.531} & -0.091/-0.111 \\
Claude-Haiku-4.5 & \iqasecond{0.876}/\iqasecond{0.859} & \iqasecond{0.573}/\iqasecond{0.533} & 0.455/\iqasecond{0.482} & 0.086/0.079 \\
OASIS & \iqabest{0.879}/\iqabest{0.861} & \iqabest{0.620}/\iqabest{0.616} & \iqasecond{0.486}/0.473 & \iqabest{0.226}/\iqabest{0.132} \\
\bottomrule
\end{tabularx}
\end{table}

Table~\ref{tab:novel_concept} shows that OASIS scores agree well with the reference ratings for underwater images and industrial surfaces. OASIS can handle requirements that partially overlap with existing dimensions and combine previously learned visual concepts to meet domain-specific requirements in unseen domains when given a new definition. This supports evaluating and ranking images for a particular use. Performance is poor on galaxy and PCB images, indicating that the ability to assess unseen visual concepts and logical features depends more on the backbone's own knowledge and cannot be acquired through fine-tuning on limited data. Table~\ref{tab:xd_data_summary} gives the test image counts and dimensions.

\begin{table}[H]
\normalsize\rmfamily
\setlength{\tabcolsep}{3pt}
\renewcommand{\arraystretch}{1.0}
\centering

\caption{Source datasets, image counts, and evaluation dimensions for the four domains.}
\label{tab:xd_data_summary}
\begin{tabularx}{\linewidth}{@{}llrcY@{}}
\toprule
Domain & Source dataset & Images & ID & Dimension \\
\midrule
\multirow{2}{*}{Underwater imagery} & \multirow{2}{*}{\shortstack[l]{UIIS10K\\\citep{li2025uiis10k}}} & \multirow{2}{*}{400} & N01 & Body morphology \\
 & & & N02 & Surface color and texture \\
\addlinespace[3pt]
\multirow{2}{*}{Industrial inspection} & \multirow{2}{*}{\shortstack[l]{MVTec AD\\\citep{bergmann2019mvtec}}} & \multirow{2}{*}{400} & N03 & Fine edges and gaps \\
 & & & N04 & Local irregularity cues \\
\addlinespace[3pt]
\multirow{2}{*}{Galaxy} & \multirow{2}{*}{\shortstack[l]{Galaxy10 DECaLS\\\citep{leung2024galaxy10}}} & \multirow{2}{*}{400} & N05 & Core--outer structure relation \\
 & & & N06 & Spiral arms and other local structures \\
\addlinespace[3pt]
\multirow{2}{*}{Printed circuit board} & \multirow{2}{*}{\shortstack[l]{DeepPCB\\\citep{tang2019deeppcb}}} & \multirow{2}{*}{200} & N07 & Trace breaks and narrow gaps \\
 & & & N08 & Bridges and trace separation \\
\addlinespace[3pt]
Total & & 1,400 & \multicolumn{2}{l}{8 dimensions} \\
\bottomrule
\end{tabularx}
\end{table}

Galaxy10 DECaLS draws on images from the DESI Legacy Imaging Surveys~\citep{dey2019legacy} and morphological classifications from Galaxy Zoo~\citep{walmsley2022decals}.

Table~\ref{tab:xd_definitions_zh} gives the detailed definitions of the scoring dimensions for the four new domains.

{\normalsize\rmfamily
\renewcommand{\dimid}[1]{{\rmfamily #1}}
\setlength{\tabcolsep}{3pt}
\setlength{\LTpre}{6pt}
\setlength{\LTpost}{6pt}
\setlength{\parindent}{0pt}
\setlength{\parskip}{0pt}
\setlength{\extrarowheight}{0pt}
\renewcommand{\arraystretch}{1.0}
\setlength{\LTcapwidth}{\linewidth}
\begin{longtable}{@{}>{\raggedright\arraybackslash}p{0.13\linewidth}>{\raggedright\arraybackslash}p{\dimexpr0.87\linewidth-2\tabcolsep\relax}@{}}
\caption{Evaluation definitions for the four new domains.}\label{tab:xd_definitions_zh}\\
\toprule
ID / Field & Evaluation definition \\
\midrule
\endfirsthead
\multicolumn{2}{l}{Table~\thetable\ (continued)}\\
\toprule
ID / Field & Evaluation definition \\
\midrule
\endhead
\midrule
\multicolumn{2}{r}{Continued on next page}\\
\endfoot
\bottomrule
\endlastfoot
\multicolumn{2}{@{}p{\linewidth}@{}}{\textbf{N01}\quad \dimid{water\_\allowbreak{}morphology\_\allowbreak{}evidence}} \\*
N01 / Definition & Assess how readily the visible body parts and shape cues of an aquatic organism can be inspected and distinguished. Judge only the contours, joints, appendages, and spatial relationships visible in the image. There is no requirement to show the far side of the organism or parts absent in that species. Do not infer hidden anatomy. A recognizable silhouette alone may reveal too little to inspect fine morphology. The dimension applies when at least one aquatic organism presents visible evidence of body morphology. \\
N01 / Positive & The shapes of visible parts and their spatial relationships are clear and can be inspected. \\
N01 / Negative & Blur, overlap, cropping, or scattering obscures key parts and makes the visible morphology ambiguous. \\
N01 / Scoring & At \mbox{90--100}, all key visible information can be inspected reliably. At \mbox{70--89}, there is minor local uncertainty. At \mbox{40--69}, usable information remains, but several key details are uncertain. At \mbox{10--39}, most of the required details are ambiguous. At \mbox{0--9}, the relevant target is visible but provides almost no usable information. If the required target or structure is absent, mark the dimension as not applicable and withhold a score. \\
\addlinespace[3pt]
\multicolumn{2}{@{}p{\linewidth}@{}}{\textbf{N02}\quad \dimid{water\_\allowbreak{}surface\_\allowbreak{}pattern\_\allowbreak{}evidence}} \\*
N02 / Definition & Assess whether visible markings, local color differences, and surface textures on an aquatic organism can be distinguished. Judge the preservation of visible features. Unknown physical color values and aesthetic preferences play no role. A naturally uniform surface carries no penalty. If there is no texture to inspect, the dimension may be marked as not applicable. Added noise earns no credit as texture. The dimension applies when the organism presents surface features whose discriminability can be assessed without inferring texture. \\
N02 / Positive & Relevant visible markings and local differences in surface appearance remain distinct. \\
N02 / Negative & Smoothing, brightness clipping, scattering, or compression obscures the relevant surface features or makes them difficult to distinguish. \\
N02 / Scoring & At \mbox{90--100}, all key visible information can be inspected reliably. At \mbox{70--89}, there is minor local uncertainty. At \mbox{40--69}, usable information remains, but several key details are uncertain. At \mbox{10--39}, most of the required details are ambiguous. At \mbox{0--9}, the relevant target is visible but provides almost no usable information. If the required target or structure is absent, mark the dimension as not applicable and withhold a score. \\
\addlinespace[3pt]
\multicolumn{2}{@{}p{\linewidth}@{}}{\textbf{N03}\quad \dimid{industrial\_\allowbreak{}edge}} \\*
N03 / Definition & Assess whether visible fine boundaries, ridges, gaps, or screw threads can be traced along their course and distinguished. Judge how clearly the actual shape is visible without assuming that the feature should be straight, continuous, or intact. Do not infer defect labels or a design template. The dimension applies when a fine boundary, gap, ridge, or thread is visible. \\
N03 / Positive & Visible fine boundaries and adjacent gaps remain separate. \\
N03 / Negative & Blur or reflections merge boundaries, erase gaps, or create apparent breaks that are difficult to distinguish from real breaks. \\
N03 / Scoring & At \mbox{90--100}, the visible information consistently supports the specified inspection. At \mbox{70--89}, there is slight uncertainty. At \mbox{40--69}, the overall information is preserved, but key details are uncertain. At \mbox{10--39}, only limited task-relevant information remains. At \mbox{0--9}, the target is present but provides almost no usable information. If the required target or structure is absent, mark the dimension as not applicable. Do not infer missing information. Judge only visible evidence, independently of aesthetics, the object's health, or whether the item is normal. \\
\addlinespace[3pt]
\multicolumn{2}{@{}p{\linewidth}@{}}{\textbf{N04}\quad \dimid{industrial\_\allowbreak{}irregularity}} \\*
N04 / Definition & Assess how readily a visible local irregularity, such as a spot, scratch, crack, or dent, can be inspected against the surrounding surface. Score the clarity of the cue independently of the severity of the defect or the confidence with which the product should be rejected. Mark the dimension as not applicable when there is no visible candidate irregularity. Do not infer a defect. The dimension applies when at least one local candidate irregularity is visible without access to hidden annotations. \\
N04 / Positive & The candidate irregularity and its boundary with the surrounding material can be inspected. \\
N04 / Negative & Noise, texture, reflections, or loss of resolution makes the visible candidate irregularity difficult to distinguish. \\
N04 / Scoring & At \mbox{90--100}, the visible information consistently supports the specified inspection. At \mbox{70--89}, there is slight uncertainty. At \mbox{40--69}, the overall information is preserved, but key details are uncertain. At \mbox{10--39}, only limited task-relevant information remains. At \mbox{0--9}, the target is present but provides almost no usable information. If the required target or structure is absent, mark the dimension as not applicable. Do not infer missing information. Judge only visible evidence, independently of aesthetics, the object's health, or whether the item is normal. \\
\addlinespace[3pt]
\multicolumn{2}{@{}p{\linewidth}@{}}{\textbf{N05}\quad \dimid{galaxy\_\allowbreak{}core\_\allowbreak{}outer}} \\*
N05 / Definition & Assess the visible transition and spatial relationship between the central concentration of light and the surrounding extended light. Judge whether the structures can be inspected in the presence of central saturation, blur, or low contrast. There is no requirement for a bulge or disk if the target shows none. The dimension applies when both the central region and the surrounding extended structure are visible. \\
N05 / Positive & The spatial relationship between the central light concentration and the surrounding light can be inspected. \\
N05 / Negative & Brightness clipping or loss of local contrast blends key information from the central and outer regions. \\
N05 / Scoring & At \mbox{90--100}, the visible information consistently supports the specified inspection. At \mbox{70--89}, there is slight uncertainty. At \mbox{40--69}, the overall information is preserved, but key details are uncertain. At \mbox{10--39}, only limited task-relevant information remains. At \mbox{0--9}, the target is present but provides almost no usable information. If the required target or structure is absent, mark the dimension as not applicable. Do not infer missing information. Judge only visible evidence, independently of aesthetics, the object's health, or whether the item is normal. \\
\addlinespace[3pt]
\multicolumn{2}{@{}p{\linewidth}@{}}{\textbf{N06}\quad \dimid{galaxy\_\allowbreak{}local\_\allowbreak{}structure}} \\*
N06 / Definition & Assess whether visible elongated, curved, branching, or band-like structures within the target can be inspected, including spiral arms, bars, or dust lanes when visible. Do not infer the class from the filename. The different cue types need not all occur together. Mark a smooth target without such local evidence as not applicable. The dimension applies when at least one arm-like, bar-like, or band-like local structure is visible. \\
N06 / Positive & The course of a visible local structure can be traced without inferring missing connections. \\
N06 / Negative & Noise, insufficient resolution, or overlap prevents an existing local structure from being traced. \\
N06 / Scoring & At \mbox{90--100}, the visible information consistently supports the specified inspection. At \mbox{70--89}, there is slight uncertainty. At \mbox{40--69}, the overall information is preserved, but key details are uncertain. At \mbox{10--39}, only limited task-relevant information remains. At \mbox{0--9}, the target is present but provides almost no usable information. If the required target or structure is absent, mark the dimension as not applicable. Do not infer missing information. Judge only visible evidence, independently of aesthetics, the object's health, or whether the item is normal. \\
\addlinespace[3pt]
\multicolumn{2}{@{}p{\linewidth}@{}}{\textbf{N07}\quad \dimid{pcb\_\allowbreak{}open\_\allowbreak{}inspection}} \\*
N07 / Definition & In the thresholded image, black or dark areas represent conductive material, and white or light areas represent the substrate or material that has been removed. An isolated dark patch is a possible copper island. An enclosed light hole in dark material is a possible pinhole. A dark bridge crosses a light separation channel, and a light cut interrupts a dark trace. Binarization and the absence of color are normal for this representation and carry no penalty. Judge the visible geometry independently of whether the board meets manufacturing specifications. Assess whether visible narrow gaps and interruptions in traces can be inspected and distinguished from spurious gaps caused by imaging artifacts. Judge whether the image provides sufficient evidence of the connection state. Whether the trace should be continuous is outside the criterion. A clearly depicted real break carries no penalty for the mere presence of an open trace. Do not assume that an unavailable design template would identify the gap as a defect. The dimension applies when a candidate narrow gap or interruption is visible. Without design information, such a feature alone does not establish an electrical fault. \\
N07 / Positive & The edges on opposite sides of a visible gap and their local spatial relationship can be distinguished. \\
N07 / Negative & Blur, ringing, aliasing, or noise erases a gap or makes its presence uncertain. \\
N07 / Scoring & At \mbox{90--100}, all key visible information can be inspected reliably. At \mbox{70--89}, there is minor local uncertainty. At \mbox{40--69}, usable information remains, but several key details are uncertain. At \mbox{10--39}, most of the required details are ambiguous. At \mbox{0--9}, the relevant target is visible but provides almost no usable information. If the required target or structure is absent, mark the dimension as not applicable and withhold a score. \\
\addlinespace[3pt]
\multicolumn{2}{@{}p{\linewidth}@{}}{\textbf{N08}\quad \dimid{pcb\_\allowbreak{}short\_\allowbreak{}inspection}} \\*
N08 / Definition & In the thresholded image, black or dark areas represent conductive material, and white or light areas represent the substrate or material that has been removed. An isolated dark patch is a possible copper island. An enclosed light hole in dark material is a possible pinhole. A dark bridge crosses a light separation channel, and a light cut interrupts a dark trace. Binarization and the absence of color are normal for this representation and carry no penalty. Judge the visible geometry independently of whether the board meets manufacturing specifications. Assess whether a visible narrow connection between adjacent conductive structures can be inspected and distinguished from apparent merging due to blur. Judge the geometry of the connection and the evidence of separation around it, independently of whether the circuit is correct. A clearly visible bridge can receive a high score for the evidence it provides. The dimension applies when a candidate narrow connection is visible between adjacent conductive structures. \\
N08 / Positive & The geometry of the candidate connection and the nearby regions of separation can be distinguished. \\
N08 / Negative & Blur, brightness clipping, compression, or aliasing makes it difficult to tell whether traces are connected or merely adjacent. \\
N08 / Scoring & At \mbox{90--100}, all key visible information can be inspected reliably. At \mbox{70--89}, there is minor local uncertainty. At \mbox{40--69}, usable information remains, but several key details are uncertain. At \mbox{10--39}, most of the required details are ambiguous. At \mbox{0--9}, the relevant target is visible but provides almost no usable information. If the required target or structure is absent, mark the dimension as not applicable and withhold a score. \\
\end{longtable}
}
\par
\endgroup

\section{Task Scores and Correlation Computation}
\label{app:metrics}

\subsection{Scenario Scores and Statistical Units}
\label{app:scenario_scores}

For a scenario dimension set
$\mathcal{D}_s=\{d_{j_1},\ldots,d_{j_{M_s}}\}$, where
$M_s=|\mathcal{D}_s|$, the shared model outputs
\begin{equation}
\mathbf{q}_{\mathcal{D}_s}(x)
=
\left[
q_\theta(x,d_{j_1}),\ldots,q_\theta(x,d_{j_{M_s}})
\right]^\top.
\label{eq:scenario_output}
\end{equation}

For scenario $s$, define
\begin{equation}
\mathcal{J}_{is}
=
\{j:d_j\in\mathcal{D}_s,\ a_{ij}=1\},
\qquad
A_{is}=|\mathcal{J}_{is}|>0.
\end{equation}
The model and expert composite scores are computed using the same applicability set on both sides.

Each image is evaluated with five fixed task configurations indexed by $f=1,\ldots,5$. Let $t_{if}$ denote the per-image task score of configuration $f$. The equally weighted task score is
\begin{equation}
T_i=\frac{1}{5}\sum_{f=1}^{5}t_{if}.
\label{eq:task_average}
\end{equation}

All task scores are oriented so that higher values indicate better performance and use the corresponding task-specific ground-truth metric. The configurations are listed in Table~\ref{tab:taskmodels}.

\begin{table}[htbp]
\centering
\footnotesize
\caption{Fixed model configurations for downstream tasks. Each group uses five configurations with equal task-score weight of 0.2.}
\label{tab:taskmodels}
\begin{tabularx}{\linewidth}{@{}p{0.2\linewidth}Y@{}}
\toprule
Task group & Model configurations \\
\midrule
BDD100K
& YOLOP; YOLOPv2; HybridNets; A-YOLOM-S; A-YOLOM-N \\
NYU Depth V2
& Depth Anything V2 Metric Indoor Small; ZoeDepth-N; Metric3D v2 ViT-Small; UniDepth V2 ViT-L/14; Depth Pro \\
MedMNIST+
& BiomedCLIP; MedCLIP-ViT; PMC-CLIP; UniMed-CLIP ViT-B/16; PubMedCLIP ViT-B/32 \\
iSAID
& DeepLabV3+ R50-D8; PSPNet R50-D8; HRNet-W48 FCN; DeepLabV3+ R18-D8; PSPNet R18-D8 \\
SpaceNet3
& SAM-Road; PFR-DPN92 model01; RNGDet; RNGDet++; Sat2Graph model1 \\
\bottomrule
\end{tabularx}
\end{table}

\subsection{Correlation Computation}
\label{app:correlation}

Downstream-task validation directly computes SRCC and PLCC between the raw composite score of the model or experts and the corresponding task-score average. For remote sensing, correlations are computed separately for iSAID and SpaceNet3 and then averaged with equal weights. Medical records from the five subsets are pooled. For dimension-wise model--expert evaluation, correlations are first computed over all applicable records for each dimension and then averaged equally across the 21 dimensions. Remote-sensing dimensions are not further split by source in this dimension-wise evaluation.

\subsection{Autonomous Driving}
\label{app:autonomous_driving}

For BDD100K~\citep{yu2020}, we measure the agreement between task-model predictions under different image conditions and the corresponding ground-truth annotations. For object detection, all predicted boxes belonging to the same class are merged, and the union is compared with the union of all ground-truth boxes of that class. Let $\mathcal{B}_{if,c}^{\mathrm{pred}}$ and $\mathcal{B}_{if,c}^{\mathrm{gt}}$ denote the predicted and ground-truth box unions for class $c$. The detection score and overall driving score are
\begin{equation}
S_{if}^{\mathrm{det}}
=
\frac{1}{|\mathcal{C}_{if}|}
\sum_{c\in\mathcal{C}_{if}}
\operatorname{IoU}
\left(
\mathcal{B}_{if,c}^{\mathrm{pred}},
\mathcal{B}_{if,c}^{\mathrm{gt}}
\right),
\end{equation}
\begin{equation}
t_{if}^{\mathrm{drive}}
=
\frac{1}{3}S_{if}^{\mathrm{det}}
+
\frac{1}{3}\operatorname{IoU}(D_{if},D_{if}^{\mathrm{gt}})
+
\frac{1}{3}\operatorname{IoU}(L_{if},L_{if}^{\mathrm{gt}}).
\label{eq:driving_score}
\end{equation}

Here, $\mathcal{C}_{if}$ is the set of object classes included in the detection evaluation. $D_{if}$ and $L_{if}$ denote the predicted drivable-area and lane masks, while $D_{if}^{\mathrm{gt}}$ and $L_{if}^{\mathrm{gt}}$ are the corresponding ground-truth masks. The metric weights object detection, drivable-area segmentation, and lane segmentation equally and uses IoU to quantify task performance under different image conditions.

\subsection{Depth Estimation}
\label{app:depth_estimation}

For NYU Depth V2~\citep{silberman2012}, the per-image threshold accuracy is
\begin{equation}
t_{if}^{\mathrm{depth}}
=
\delta_{1,if}
=
\frac{1}{|\mathcal{P}_i|}
\sum_{p\in\mathcal{P}_i}
\mathbf{1}
\left[
\max\left(
\frac{\widehat Z_{if}(p)}{Z_i(p)},
\frac{Z_i(p)}{\widehat Z_{if}(p)}
\right)
<1.25
\right].
\label{eq:depth_score}
\end{equation}

Here, $Z_i(p)$ and $\widehat Z_{if}(p)$ are the ground-truth and predicted depths at pixel $p$, and $\mathcal{P}_i$ is the set of valid pixels within the Eigen crop satisfying $10^{-3}<Z_i(p)<10$ meters. The five configurations, including Depth Anything V2~\citep{yang2024depth}, are evaluated separately and averaged according to Eq.~\eqref{eq:task_average}.

\subsection{Medical Ground-Truth State Probabilities}
\label{app:medical_imaging}

MedMNIST~\citep{yang2023med} uses five vision--language models, including BiomedCLIP~\citep{zhang2023bio}, for zero-shot class matching. Let $y_i^{\mathrm{cls}}$ denote the single-label ground-truth class, $y_{ic}^{\mathrm{bin}}\in\{0,1\}$ the ground-truth state for class $c$ in ChestMNIST, and $p_{ifc}^{\mathrm{task}}$ the predicted probability of the positive state. We define
\begin{equation}
t_{if}^{\mathrm{med}}
=
\begin{cases}
p_{if}^{\mathrm{task}}(y_i^{\mathrm{cls}}\mid x_i),
& \text{single-label subsets},\\[4pt]
\displaystyle
\frac{1}{14}\sum_{c=1}^{14}
\left[
y_{ic}^{\mathrm{bin}}p_{ifc}^{\mathrm{task}}
+
(1-y_{ic}^{\mathrm{bin}})
(1-p_{ifc}^{\mathrm{task}})
\right],
& \text{ChestMNIST}.
\end{cases}
\label{eq:medical_score}
\end{equation}

The class or state ground truth here is distinct from the image-quality label $y_{ij}$. Each configuration uses its corresponding similarity scaling and class prompts; the probabilities serve only as task references for the quality evaluation.

\subsection{Remote-Sensing Pixel Metrics}
\label{app:remote_sensing}

iSAID~\citep{zamir2019} uses five segmentation configurations, including DeepLabV3+~\citep{chen2018}. Let $C_i(p)$ and $\widehat C_{if}(p)$ denote the ground-truth and predicted pixel classes, with background class 0. For the foreground pixel set

\[
\mathcal{F}_i=\{p:C_i(p)>0\},
\]
the score is
\begin{equation}
t_{if}^{\mathrm{aerial}}
=
\frac{
\sum_{p\in\mathcal{F}_i}
\mathbf{1}\left[\widehat C_{if}(p)=C_i(p)\right]
}{
|\mathcal{F}_i|
}.
\label{eq:aerial_score}
\end{equation}

For SpaceNet3, let $\mathcal{R}_i$ and $\widehat{\mathcal{R}}_{if}$ denote the ground-truth and predicted road-pixel sets. We use intersection over union:
\begin{equation}
t_{if}^{\mathrm{road}}
=
\frac{
|\widehat{\mathcal{R}}_{if}\cap\mathcal{R}_i|
}{
|\widehat{\mathcal{R}}_{if}\cup\mathcal{R}_i|
}
=
\frac{\mathrm{TP}_{if}}
{\mathrm{TP}_{if}+\mathrm{FP}_{if}+\mathrm{FN}_{if}}.
\label{eq:road_score}
\end{equation}

Here, $\mathrm{TP}_{if}$, $\mathrm{FP}_{if}$, and $\mathrm{FN}_{if}$ denote the numbers of true-positive, false-positive, and false-negative road-pixel predictions, respectively, and the ground-truth road-pixel set is nonempty. The outputs of SAM-Road~\citep{hetang2024} and other models are aligned to the ground-truth grid. RNGDet and RNGDet++ use their segmentation branches, while Sat2Graph outputs are rasterized. The iSAID metric evaluates foreground-pixel classification accuracy, whereas the SpaceNet3 metric uses road-pixel IoU to account for both missed and false detections.

The main-text Table~\ref{tab:downstream} reports raw task correlations using multidimensional composite scores over the same applicable dimensions. Scorer training and checkpoint selection use only base-dimension supervision; task scores are used solely as external evaluation references.

\FloatBarrier
\begingroup
\section{Qualitative Examples}
\label{app:qualitative_examples}
Figures~\ref{fig:driving}--\ref{fig:depth} each show two source images and five degradation levels ordered L0--L5 left to right. Examples illustrate changes in criterion-relevant evidence without assigning numerical scores. Aspect ratios are preserved; display scales may differ between rows.
\begin{figure}[H]
\centering\small
\setlength{\tabcolsep}{3pt}
\renewcommand{\arraystretch}{0.8}
\includegraphics[width=\linewidth]{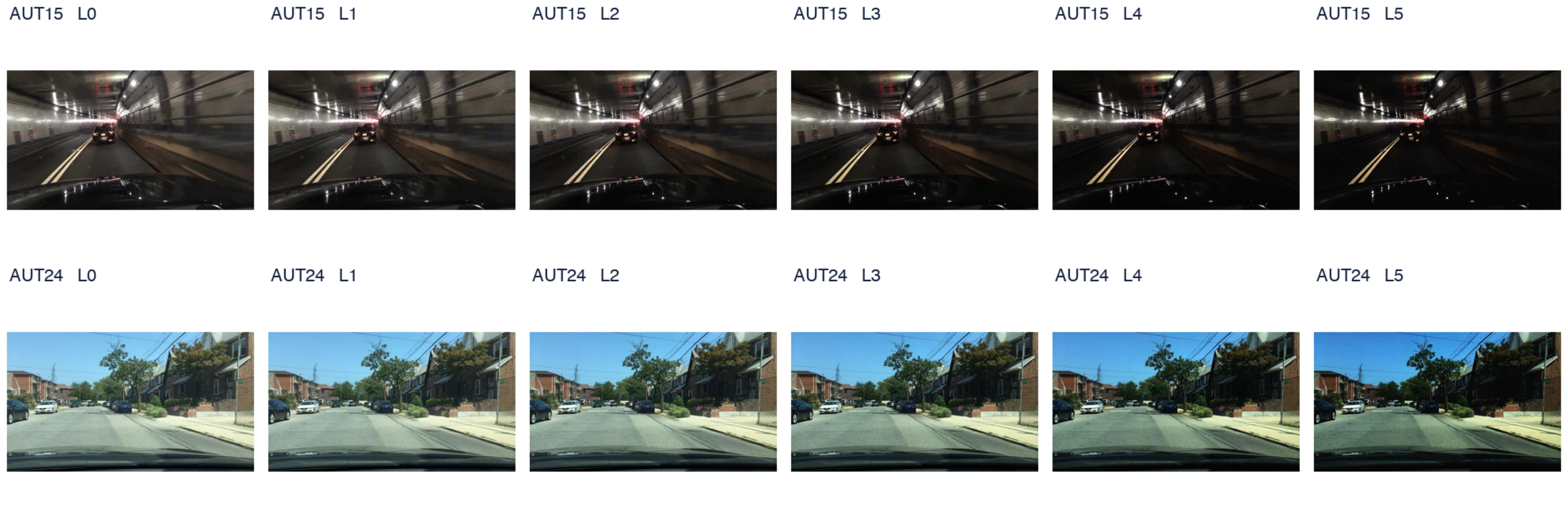}
\caption{\textbf{Autonomous driving.} Tunnel and daytime road from BDD100K. Lane-marking traceability concerns continuity and visible extent; exposure evidence preservation concerns structures retained in shadows and midtones.}\label{fig:driving}
\end{figure}
\begin{figure}[H]
\centering\small
\setlength{\tabcolsep}{3pt}
\renewcommand{\arraystretch}{0.8}
\includegraphics[width=\linewidth]{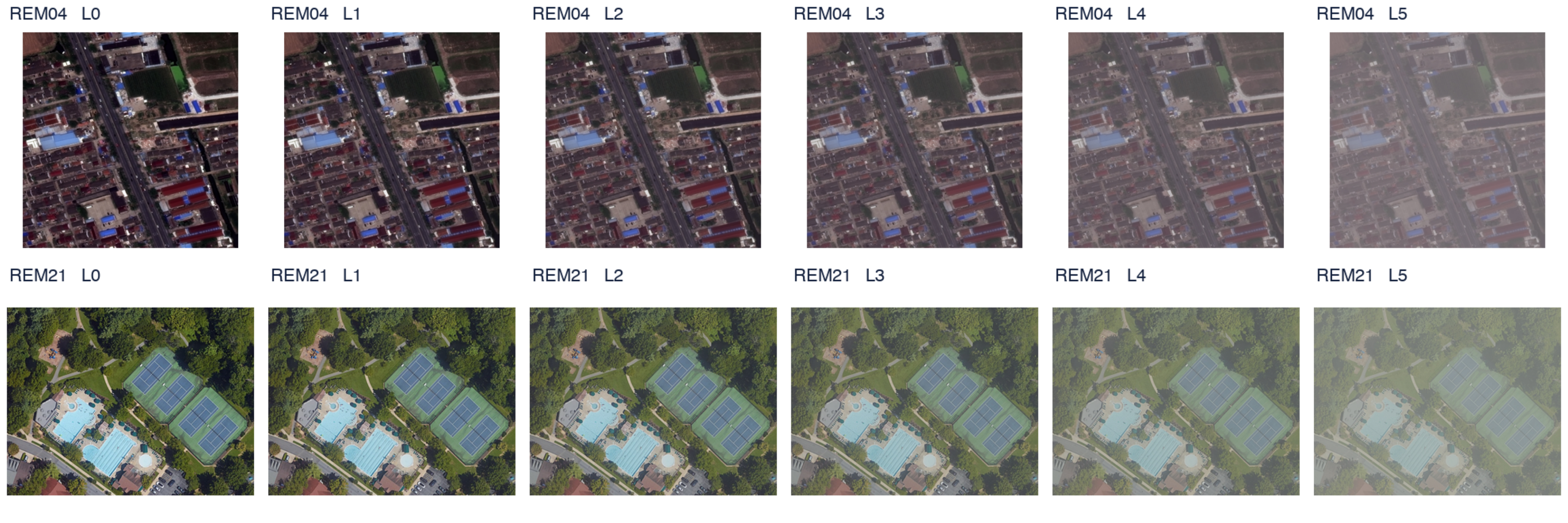}
\caption{\textbf{Remote sensing.} Urban roads from SpaceNet3 (top) and an iSAID image containing developed land and vegetation (bottom). Veiling and contrast compression reduce local ground differences, affecting region-boundary clarity and atmospheric ground-evidence preservation. The road example also illustrates network traceability.}\label{fig:remote}
\end{figure}
\begin{figure}[H]
\centering\small
\setlength{\tabcolsep}{3pt}
\renewcommand{\arraystretch}{0.8}
\includegraphics[width=\linewidth]{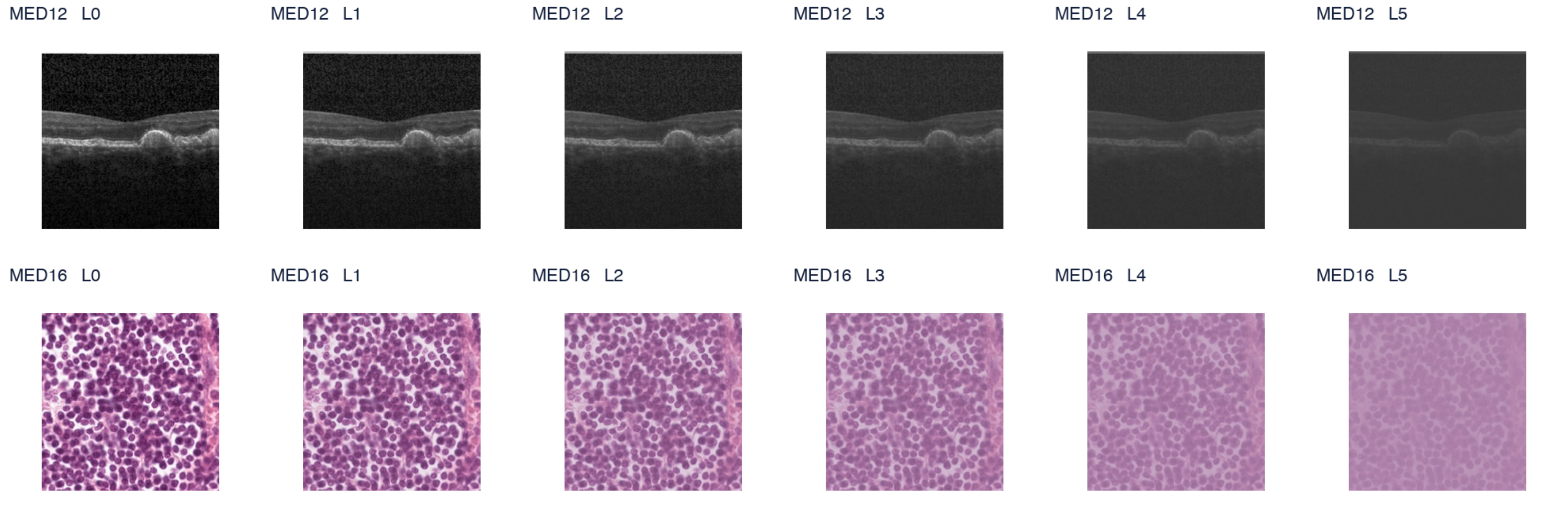}
\caption{\textbf{Medical imaging.} OCTMNIST layers (top) and PathMNIST tissue (bottom). Contrast compression reduces separability, illustrating boundary visibility, intensity-structure separation, and microstructure preservation.}\label{fig:medical}
\end{figure}
\begin{figure}[H]
\centering\small
\setlength{\tabcolsep}{3pt}
\renewcommand{\arraystretch}{0.8}
\includegraphics[width=\linewidth]{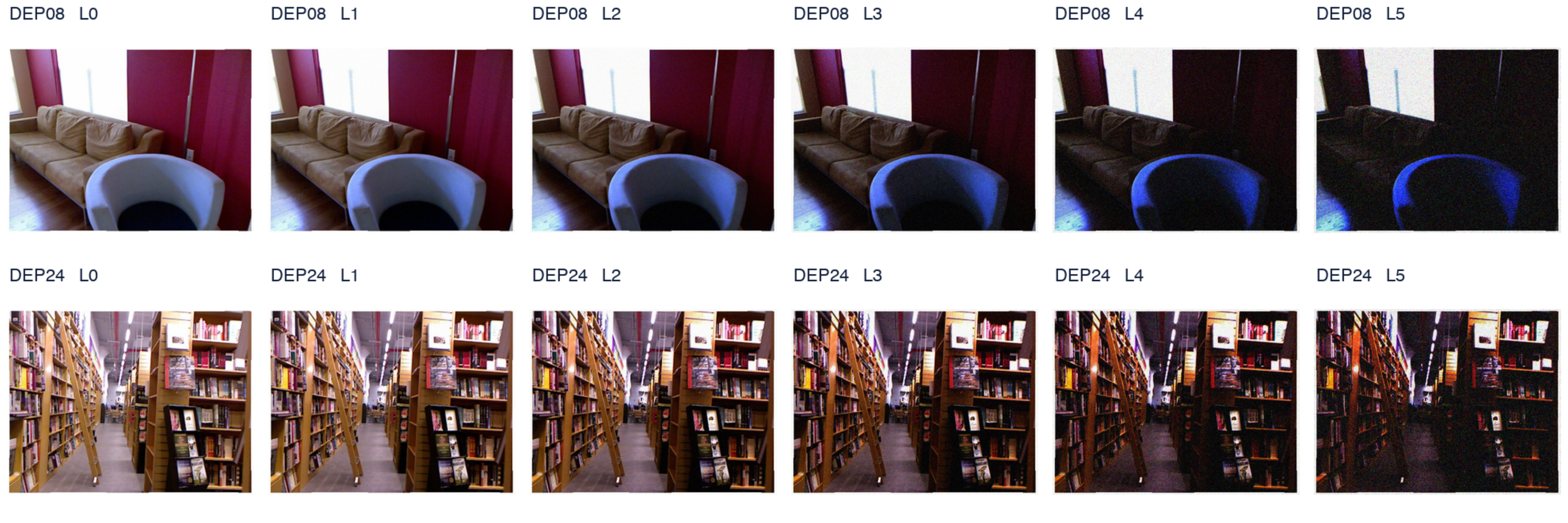}
\caption{\textbf{Depth estimation.} NYU Depth V2 with foreground furniture (top) and corridor perspective (bottom). The images illustrate occlusion-boundary clarity, perspective consistency, and surface-gradient observability.}\label{fig:depth}
\end{figure}

\subsection{Generic IQA versus open-dimension scoring}
Figures~\ref{fig:case1}--\ref{fig:case5} show four MD61-Open images selected for visible content and large within-image score variation (32.4--54.8 points), covering all four domains. All values are archived predictions. The MD61-only OASIS model receives the full definition of each applicable dimension; all applicable outputs are shown.

DeQA-Score (Mix3) and Q-Align each provide one generic IQA score per image. Their outputs are mapped to 0--100 by $25(s-1)$ and $100s$, respectively. Predictions are matched by image identity and source hashes, with each model retaining its preprocessing. The displayed image is the OASIS input. These selected profiles illustrate criterion-specific information rather than population-level performance; a shared numerical range does not imply a shared scoring criterion. Dimension IDs follow the main paper, with names shortened for display.

\begin{figure}[H]
\centering\small
\setlength{\tabcolsep}{3pt}
\renewcommand{\arraystretch}{0.8}
\begin{minipage}[c]{.35\linewidth}\centering
\includegraphics[width=\linewidth,height=1.35in,keepaspectratio]{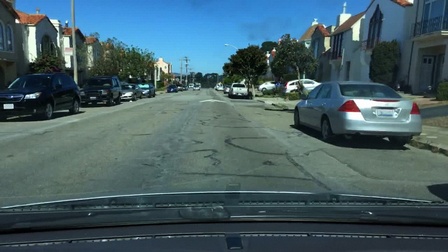}\par\smallskip
{\small\begin{tabular}{lr}\toprule
Generic IQA&Score\\\midrule
DeQA-Score&69.5\\
Q-Align&76.3\\\bottomrule
\end{tabular}}
\end{minipage}\hfill
\begin{minipage}[c]{.62\linewidth}\small
\begin{tabularx}{\linewidth}{@{}Yr@{}}\toprule
OASIS dimension&Score\\\midrule
O01 Road-scene evidence (MOS)&70.2\\
O02 Road-user resolvability&76.1\\
O03 Drivable-surface boundaries&78.8\\
O04 Lane-marking traceability&\textbf{28.4}\\
O05 Exposure evidence preservation&79.6\\
O06 Glare non-obstruction&\textbf{83.2}\\
\bottomrule\end{tabularx}\par\smallskip
Within-image range: 54.8 points.
\end{minipage}
\caption{\textbf{Case 1. Visible road users, weak lane evidence.} BDD100K; L2. IQA models assign high scores. OASIS separates visible vehicles and boundaries from weak lane markings.}\label{fig:case1}
\end{figure}

\begin{figure}[H]
\centering\small
\setlength{\tabcolsep}{3pt}
\renewcommand{\arraystretch}{0.8}
\begin{minipage}[c]{.35\linewidth}\centering
\includegraphics[width=\linewidth,height=1.35in,keepaspectratio]{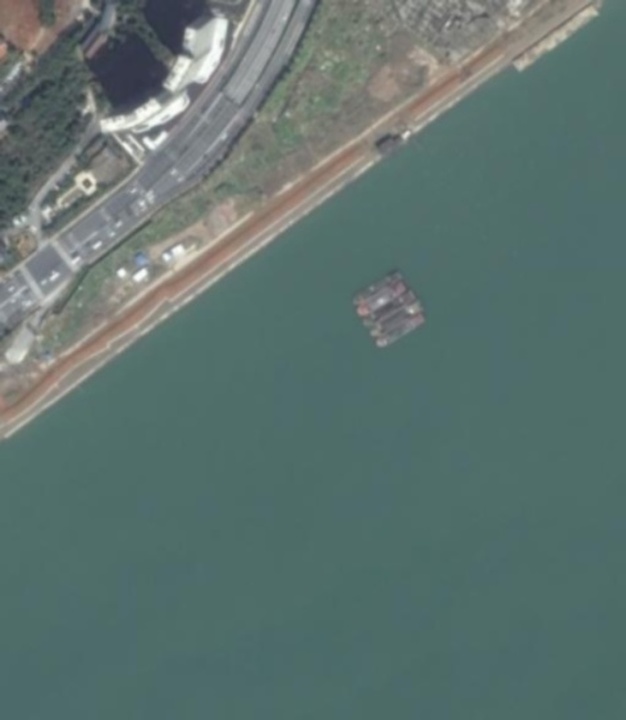}\par\smallskip
{\small\begin{tabular}{lr}\toprule
Generic IQA&Score\\\midrule
DeQA-Score&39.1\\
Q-Align&31.1\\\bottomrule
\end{tabular}}
\end{minipage}\hfill
\begin{minipage}[c]{.62\linewidth}\small
\begin{tabularx}{\linewidth}{@{}Yr@{}}\toprule
OASIS dimension&Score\\\midrule
O07 Segmentation evidence (MOS)&51.9\\
O08 Small-structure resolvability&\textbf{34.7}\\
O09 Region-boundary clarity&55.2\\
O10 Road-network traceability&62.7\\
O11 Atmospheric evidence preservation&\textbf{67.1}\\
\bottomrule\end{tabularx}\par\smallskip
Within-image range: 32.4 points.
\end{minipage}
\caption{\textbf{Case 2. Coarse layout versus fine structures.} iSAID; L2. Large layout remains visible; small structures are softened. OASIS separates small-structure resolution from road-network traceability.}\label{fig:case3}
\end{figure}
\begin{figure}[H]
\centering\small
\setlength{\tabcolsep}{3pt}
\renewcommand{\arraystretch}{0.8}
\begin{minipage}[c]{.35\linewidth}\centering
\includegraphics[width=\linewidth,height=1.35in,keepaspectratio]{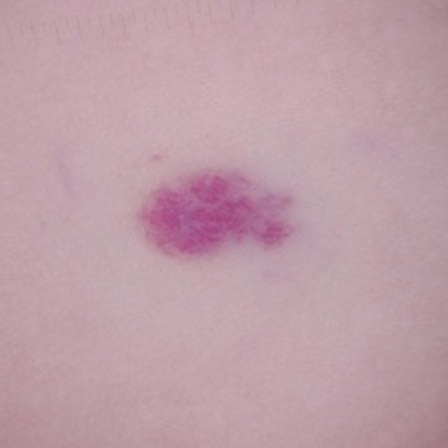}\par\smallskip
{\small\begin{tabular}{lr}\toprule
Generic IQA&Score\\\midrule
DeQA-Score&30.6\\
Q-Align&21.8\\\bottomrule
\end{tabular}}
\end{minipage}\hfill
\begin{minipage}[c]{.62\linewidth}\small
\begin{tabularx}{\linewidth}{@{}Yr@{}}\toprule
OASIS dimension&Score\\\midrule
O12 Medical-structure evidence (MOS)&59.5\\
O13 Anatomical-boundary visibility&62.6\\
O14 Tissue-texture discriminability&43.7\\
O15 Microstructure preservation&\textbf{33.0}\\
O16 Intensity-structure separation&\textbf{71.9}\\
\bottomrule\end{tabularx}\par\smallskip
Within-image range: 38.9 points.
\end{minipage}
\caption{\textbf{Case 3. Intensity separation versus microstructure.} DermaMNIST; L1. The colored region remains distinguishable; fine texture is weak. OASIS separates intensity-structure separation from microstructure preservation.}\label{fig:case4}
\end{figure}
\begin{figure}[H]
\centering\small
\setlength{\tabcolsep}{3pt}
\renewcommand{\arraystretch}{0.8}
\begin{minipage}[c]{.35\linewidth}\centering
\includegraphics[width=\linewidth,height=1.35in,keepaspectratio]{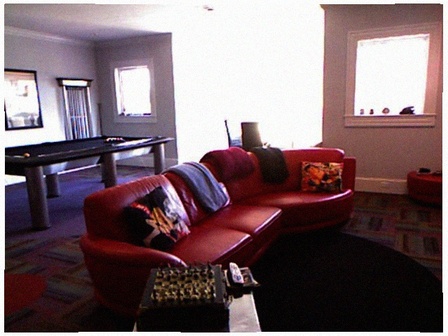}\par\smallskip
{\small\begin{tabular}{lr}\toprule
Generic IQA&Score\\\midrule
DeQA-Score&37.9\\
Q-Align&33.6\\\bottomrule
\end{tabular}}
\end{minipage}\hfill
\begin{minipage}[c]{.62\linewidth}\small
\begin{tabularx}{\linewidth}{@{}Yr@{}}\toprule
OASIS dimension&Score\\\midrule
O17 Monocular-depth evidence (MOS)&\textbf{76.1}\\
O18 Occlusion-boundary clarity&70.7\\
O19 Perspective/scale consistency&71.1\\
O20 Surface-gradient observability&62.7\\
O21 Highlight-region evidence&\textbf{41.7}\\
\bottomrule\end{tabularx}\par\smallskip
Within-image range: 34.4 points.
\end{minipage}
\caption{\textbf{Case 4. Global geometry versus local highlights.} NYU Depth V2; L2. Boundaries and room geometry remain interpretable despite bright windows. OASIS scores occlusion and perspective above highlight-region evidence.}\label{fig:case5}
\end{figure}

\subsection{Single-dimension failure cases}
The following cases complement the preceding score profiles with three distinct errors: a glare criterion penalized under darkness, overestimated medical structure, and an isolated high atmospheric-evidence score. Each includes a companion dimension and the archived reference rating.
\begin{figure}[H]
\centering\small
\setlength{\tabcolsep}{3pt}
\renewcommand{\arraystretch}{0.8}
\begin{minipage}[c]{.34\linewidth}\centering
\includegraphics[width=\linewidth,height=1.35in,keepaspectratio]{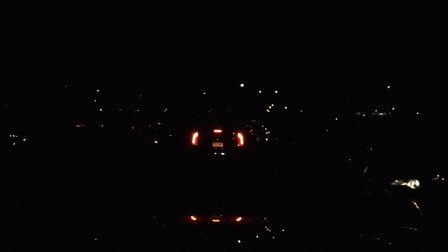}
\end{minipage}\hfill
\begin{minipage}[c]{.63\linewidth}\small
\begin{tabularx}{\linewidth}{@{}Yrr@{}}\toprule
Dimension&Reference&OASIS\\\midrule
O05 Exposure evidence preservation&10.0&14.5\\
O06 Glare non-obstruction&92.0&28.8\\
\bottomrule\end{tabularx}\end{minipage}
\caption{\textbf{F1. Low glare score under severe darkness.} BDD100K; L4. The road is severely underexposed, but most light sources occupy small regions. Exposure is scored close to the reference, whereas glare non-obstruction is strongly underestimated. The profile is consistent with overall darkness influencing a criterion that asks specifically about glare.}\label{fig:failure1}
\end{figure}
\begin{figure}[H]
\centering\small
\setlength{\tabcolsep}{3pt}
\renewcommand{\arraystretch}{0.8}
\begin{minipage}[c]{.34\linewidth}\centering
\includegraphics[width=\linewidth,height=1.35in,keepaspectratio]{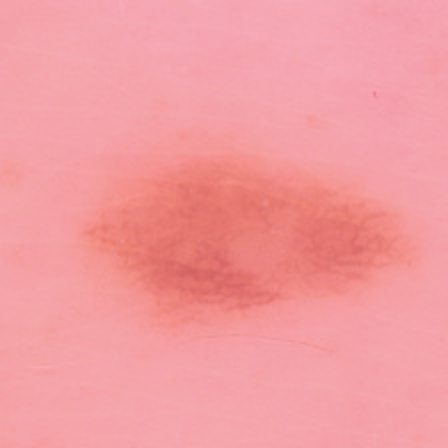}
\end{minipage}\hfill
\begin{minipage}[c]{.63\linewidth}\small
\begin{tabularx}{\linewidth}{@{}Yrr@{}}\toprule
Dimension&Reference&OASIS\\\midrule
O12 Medical-structure evidence (MOS)&12.0&62.2\\
O15 Microstructure preservation&5.0&40.9\\
\bottomrule\end{tabularx}\end{minipage}
\caption{\textbf{F2. Residual color is not preserved microstructure.} DermaMNIST; L3. The broad colored region remains visible, while its transition is diffuse and fine texture is weak. Both overall medical-structure evidence and microstructure are overestimated. These scores concern visible structures, not diagnostic correctness.}\label{fig:failure2}
\end{figure}
\begin{figure}[H]
\centering\small
\setlength{\tabcolsep}{3pt}
\renewcommand{\arraystretch}{0.8}
\begin{minipage}[c]{.34\linewidth}\centering
\includegraphics[width=\linewidth,height=1.35in,keepaspectratio]{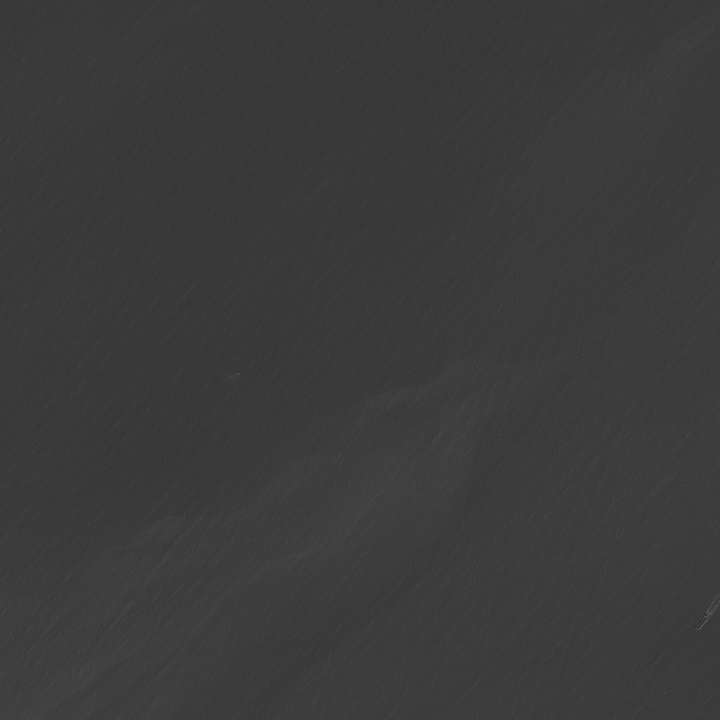}
\end{minipage}\hfill
\begin{minipage}[c]{.63\linewidth}\small
\begin{tabularx}{\linewidth}{@{}Yrr@{}}\toprule
Dimension&Reference&OASIS\\\midrule
O09 Region-boundary clarity&8.0&17.1\\
O11 Atmospheric evidence preservation&15.0&73.9\\
\bottomrule\end{tabularx}\end{minipage}
\caption{\textbf{F3. Isolated overestimation of atmospheric evidence preservation.} iSAID; L2. Most ground content is difficult to distinguish. Boundary clarity is scored low, but atmospheric ground-evidence preservation remains high. The low boundary score does not carry over to a criterion that explicitly requires recoverable ground structure.}\label{fig:failure3}
\end{figure}
\par
\endgroup

\FloatBarrier
\section{Dimension Definitions and Semantic Correspondence}
\label{app:dimension_definitions}

Table~\ref{tab:dimension_definitions} reproduces the original English definitions. Dimension identifiers appear above each entry; Definition, Positive, Negative, and Scoring correspond to \texttt{description}, \texttt{positive prompt}, \texttt{negative prompt}, and \texttt{score guidance}, respectively.

{\normalsize\rmfamily
\renewcommand{\dimid}[1]{{\rmfamily #1}}
\newlength{\MDDefinitionWidth}
\setlength{\MDDefinitionWidth}{\linewidth}
\setlength{\tabcolsep}{3pt}
\setlength{\parskip}{0pt}
\setlength{\parindent}{0pt}
\setlength{\extrarowheight}{0pt}
\setlength{\LTpre}{6pt}
\setlength{\LTpost}{6pt}
\renewcommand{\arraystretch}{1.0}
\setlength{\LTcapwidth}{\linewidth}
\begin{longtable}{@{}>{\raggedright\arraybackslash}p{0.13\MDDefinitionWidth}>{\raggedright\arraybackslash}p{\dimexpr0.87\MDDefinitionWidth-2\tabcolsep\relax}@{}}
\caption{Original English definitions of the 61 MD61 dimensions.}\label{tab:dimension_definitions}\\
\toprule
ID / Field & Original definition\\
\midrule
\endfirsthead
\multicolumn{2}{l}{Table~\thetable\ (continued)}\\
\toprule
ID / Field & Original definition\\
\midrule
\endhead
\midrule
\multicolumn{2}{r}{Continued on next page}\\
\endfoot
\bottomrule
\endlastfoot

\multicolumn{2}{@{}l}{\textbf{MD61-Base: 40 base dimensions}}\\*
\multicolumn{2}{@{}p{\MDDefinitionWidth}@{}}{\textbf{B01}\quad \dimid{acquisition\_\allowbreak{}artifact\_\allowbreak{}cleanliness}}\\*
B01 / Definition & Evaluate freedom from directly visible structured artifacts introduced during image formation, acquisition, processing, or reconstruction. A higher score means the image is free of motion streaks, striping or banding, ringing or halos, defective pixels, acquisition marks, clipped regions, ghosting, duplicated structures, and reconstruction defects that affect visible evidence, while a lower score means one or more of these artifacts materially obscure, distort, duplicate, or remove visible evidence. Judge primarily from the visible pattern, severity, spatial extent, and affected image area of the named artifacts. Weight the evidence by artifact severity and affected image area. Do not penalize ordinary defocus or softness, unstructured noise or grain, darkness, low contrast, low resolution, or missing fine detail unless the visible pattern itself is one of the named artifacts.\\
B01 / Positive & the image is free of motion streaks, striping or banding, ringing or halos, defective pixels, acquisition marks, clipped regions, ghosting, duplicated structures, and reconstruction defects that affect visible evidence. Visible evidence: the presence, severity, spatial extent, and affected image area of these named patterns.\\
B01 / Negative & one or more named structured artifacts materially obscure, distort, duplicate, or remove visible evidence. Apply the penalty in proportion to artifact severity and affected image area.\\
B01 / Scoring & 90-100: no meaningful named artifact; 70-89: minor local named artifact; 40-69: obvious evidence-affecting named artifact; 0-39: severe or widespread named artifact.\\
\midrule
\multicolumn{2}{@{}p{\MDDefinitionWidth}@{}}{\textbf{B02}\quad \dimid{layered\_\allowbreak{}structure\_\allowbreak{}observability}}\\*
B02 / Definition & Evaluate observability of relevant layered or nested visual structures. A higher score means boundaries, layers, spatial ordering, and internal organization are visibly interpretable, while a lower score means they are concealed, merged, distorted, or too poorly resolved to interpret. Judge primarily from layer separation, structural arrangement, local contrast, continuity, and artifact overlap. Weight the evidence by severity, affected relevant area, and task relevance. Do not assume a semantic identity for the layers; assess only structure supported by visible pixels.\\
B02 / Positive & relevant boundaries, layers, spatial ordering, and internal structural cues are visibly interpretable. Visible evidence: layer separation, structural arrangement, local contrast, continuity, and artifact overlap.\\
B02 / Negative & relevant layered structures are concealed, merged, distorted, or too poorly resolved to interpret. Apply the penalty in proportion to severity and affected relevant area.\\
B02 / Scoring & 90-100: relevant layered structure is clearly observable; 70-89: minor uncertainty; 40-69: notable local ambiguity; 0-39: structure is broadly uninterpretable.\\
\midrule
\multicolumn{2}{@{}p{\MDDefinitionWidth}@{}}{\textbf{B03}\quad \dimid{surface\_\allowbreak{}clarity}}\\*
B03 / Definition & Evaluate the visible clarity of relevant surfaces and their local patterns. A higher score means surface boundaries, textures, markings, and fine variations remain clear enough to inspect, while a lower score means haze, blur, shadow masking, noise, reflections, or other visible degradation makes those surface cues indistinct or difficult to separate. Judge primarily from the sharpness and continuity of surface patterns, local contrast, obscuring coverage, and the extent to which degradation affects relevant surface area. Weight the evidence by severity, affected relevant area, and task relevance. Do not penalize a naturally smooth, low-texture, or uniformly colored surface when its visible boundaries and relevant cues remain clear.\\
B03 / Positive & relevant surface boundaries, textures, markings, and local patterns are clear and inspectable. Visible evidence: pattern sharpness, contour continuity, local contrast, unobscured surface area, and separable fine variation.\\
B03 / Negative & haze, blur, shadow masking, noise, reflections, or other degradation makes relevant surface patterns indistinct, merged, or difficult to inspect. Apply the penalty in proportion to severity and affected relevant area.\\
B03 / Scoring & 90-100: relevant surfaces and local patterns are consistently clear; 70-89: minor local softness or obstruction; 40-69: substantial relevant areas have indistinct surface evidence; 0-39: most relevant surface cues are unclear or unusable.\\
\midrule
\multicolumn{2}{@{}p{\MDDefinitionWidth}@{}}{\textbf{B04}\quad \dimid{attribute\_\allowbreak{}observability}}\\*
B04 / Definition & Evaluate whether visible properties of clearly depicted entities can be determined directly from the image, separately from identifying the entity category itself. A higher score means color, material, state, pose, markings, and part properties of visually salient or inspectable entities are unambiguous. A lower score means those visibly presented properties are hidden, clipped, too small, color-distorted, saturated, blurred, or mutually confusable. Judge only properties supported by visible pixels, and do not assume any property that is not visibly presented. A recognizable silhouette or category alone is not positive evidence for this dimension.\\
B04 / Positive & visibly presented colors, materials, states, poses, markings, and parts of clear entities are directly observable\\
B04 / Negative & visibly presented entity properties are hidden, clipped, too small, color-distorted, saturated, blurred, or confusable\\
B04 / Scoring & 90-100 nearly all visibly presented properties of clear entities are direct and unambiguous; 70-89 most are observable with minor local uncertainty; 40-69 several visible properties remain ambiguous; 0-39 most visibly presented properties cannot be determined. Do not award points merely because an entity category is recognizable.\\
\midrule
\multicolumn{2}{@{}p{\MDDefinitionWidth}@{}}{\textbf{B05}\quad \dimid{background\_\allowbreak{}noninterference}}\\*
B05 / Definition & Evaluate whether surrounding content interferes with salient entities. A higher score means background does not conceal, mimic, or distract from important entities, while a lower score means clutter, overlap, or look-alike texture obscures or confuses important entities. Judge primarily from occlusion, clutter density, color and texture similarity, and distracting overlap. Weight the evidence by severity, affected relevant area, and task relevance. Do not treat ordinary subject matter, artistic style, or an unusual but still observable property as a failure unless it directly removes the stated visual evidence.\\
B05 / Positive & background does not conceal, mimic, or distract from important entities. Visible evidence: occlusion, clutter density, color and texture similarity, and distracting overlap.\\
B05 / Negative & clutter, overlap, or look-alike texture obscures or confuses important entities. Apply the penalty in proportion to severity and affected relevant area.\\
B05 / Scoring & 90-100 minimal interference; 70-89 modest clutter; 40-69 noticeable confusion; 0-39 background dominates evidence.\\
\midrule
\multicolumn{2}{@{}p{\MDDefinitionWidth}@{}}{\textbf{B06}\quad \dimid{boundary\_\allowbreak{}separability}}\\*
B06 / Definition & Evaluate separation of entities or regions from adjacent content. A higher score means important boundaries are visible, continuous, and distinguishable, while a lower score means important boundaries merge with adjacent regions or are weak, occluded, or fragmented. Judge primarily from edge contrast, contour continuity, adjacency, occlusion, and clutter. Weight the evidence by severity, affected relevant area, and task relevance. Do not treat ordinary subject matter, artistic style, or an unusual but still observable property as a failure unless it directly removes the stated visual evidence.\\
B06 / Positive & important boundaries are visible, continuous, and distinguishable. Visible evidence: edge contrast, contour continuity, adjacency, occlusion, and clutter.\\
B06 / Negative & important boundaries merge with adjacent regions or are weak, occluded, or fragmented. Apply the penalty in proportion to severity and affected relevant area.\\
B06 / Scoring & 90-100 consistently separable; 70-89 small local merges; 40-69 frequent ambiguity; 0-39 broadly unusable.\\
\midrule
\multicolumn{2}{@{}p{\MDDefinitionWidth}@{}}{\textbf{B07}\quad \dimid{brightness\_\allowbreak{}suitability}}\\*
B07 / Definition & Whether the image brightness is appropriate and well balanced for viewing, so the scene is neither underexposed nor overexposed. For this dimension, a higher score means the brightness is more appropriate, more comfortable, and better balanced for viewing.\\
B07 / Positive & an image with appropriate and balanced brightness, clear visibility, comfortable overall luminance, and no obvious underexposure or overexposure\\
B07 / Negative & an image with inappropriate brightness, obvious underexposure or overexposure, uncomfortable luminance, or lost visibility\\
B07 / Scoring & Dimension-specific score meaning:
For this dimension, the 0-100 score measures how good, appropriate, and visually successful the image is on the named dimension.
A higher score means the image is better on this dimension according to the dimension explanation and reference prompts.
A lower score means the image shows stronger visible weaknesses on this dimension.\\
\midrule
\multicolumn{2}{@{}p{\MDDefinitionWidth}@{}}{\textbf{B08}\quad \dimid{color\_\allowbreak{}harmony}}\\*
B08 / Definition & Evaluate whether the visible dominant, supporting, and accent colors form a coherent palette. A higher score means hue relations, saturation differences, and color accents establish a clear visual hierarchy and consistent atmosphere. A lower score means visible colors clash, compete without hierarchy, or form an incoherent palette. Judge visible color relationships rather than color richness, white balance, exposure, or subject appeal.\\
B08 / Positive & coherent visible dominant supporting and accent colors with stable hue and saturation relationships\\
B08 / Negative & clashing or incoherent color relationships with competing accents and weak palette hierarchy\\
B08 / Scoring & 90-100 the visible palette is exceptionally coherent; 70-89 minor local mismatch; 40-69 several competing or discordant color relations; 0-39 the visible palette is broadly incoherent.\\
\midrule
\multicolumn{2}{@{}p{\MDDefinitionWidth}@{}}{\textbf{B09}\quad \dimid{color\_\allowbreak{}richness}}\\*
B09 / Definition & Whether the image colorfulness is appropriate, natural, and visually suitable, rather than too dull, too weak, distorted, or unnaturally oversaturated. For this dimension, a higher score means the colors are more natural, more appropriate, and more visually pleasing for the image content.\\
B09 / Positive & an image with appropriate, natural, and visually pleasing colorfulness, with neither dull weak color nor unnatural oversaturation\\
B09 / Negative & an image with inappropriate colorfulness, such as dull faded color, weak color, distorted color, or unnaturally oversaturated color\\
B09 / Scoring & Dimension-specific score meaning:
For this dimension, the 0-100 score measures how good, appropriate, and visually successful the image is on the named dimension.
A higher score means the image is better on this dimension according to the dimension explanation and reference prompts.
A lower score means the image shows stronger visible weaknesses on this dimension.\\
\midrule
\multicolumn{2}{@{}p{\MDDefinitionWidth}@{}}{\textbf{B10}\quad \dimid{composition\_\allowbreak{}balance}}\\*
B10 / Definition & Evaluate whether the visible arrangement of subjects, visual masses, empty space, and directional lines forms a stable and coherent composition. A higher score means placement, spacing, scale, and visual weight create clear balance and visual flow. A lower score means the frame appears lopsided, cramped, fragmented, or weakly organized. Judge only visible spatial arrangement rather than subject attractiveness, technical sharpness, or exposure.\\
B10 / Positive & balanced visual weight, coherent subject placement, effective spacing, and stable directional flow\\
B10 / Negative & lopsided, cramped, fragmented, or weakly organized visible arrangement\\
B10 / Scoring & 90-100 visible spatial arrangement is exceptionally balanced and coherent; 70-89 minor imbalance or weak use of space; 40-69 several placement or visual-weight conflicts weaken the composition; 0-39 the visible arrangement lacks stable compositional structure.\\
\midrule
\multicolumn{2}{@{}p{\MDDefinitionWidth}@{}}{\textbf{B11}\quad \dimid{contrast\_\allowbreak{}suitability}}\\*
B11 / Definition & Whether the image contrast is appropriate and well balanced, providing clear tonal separation without looking either flat or overly harsh. For this dimension, a higher score means the tonal separation is more appropriate, clearer, and better balanced without excessive harshness or flatness.\\
B11 / Positive & an image with appropriate and balanced contrast, clear tonal separation, good visual depth, and well controlled light and dark regions\\
B11 / Negative & an image with inappropriate contrast, such as muddy weak separation, flat tones, or overly harsh imbalanced light and dark regions\\
B11 / Scoring & Dimension-specific score meaning:
For this dimension, the 0-100 score measures how good, appropriate, and visually successful the image is on the named dimension.
A higher score means the image is better on this dimension according to the dimension explanation and reference prompts.
A lower score means the image shows stronger visible weaknesses on this dimension.\\
\midrule
\multicolumn{2}{@{}p{\MDDefinitionWidth}@{}}{\textbf{B12}\quad \dimid{dense\_\allowbreak{}instance\_\allowbreak{}isolation}}\\*
B12 / Definition & Evaluate separability of individual instances in crowded scenes. A higher score means nearby instances retain individually traceable extents and cues, while a lower score means crowding, overlap, or small scale merges instances into indistinguishable groups. Judge primarily from instance gaps, overlapping contours, visible parts, and countable cues. Weight the evidence by severity, affected relevant area, and task relevance. Do not treat ordinary subject matter, artistic style, or an unusual but still observable property as a failure unless it directly removes the stated visual evidence.\\
B12 / Positive & nearby instances retain individually traceable extents and cues. Visible evidence: instance gaps, overlapping contours, visible parts, and countable cues.\\
B12 / Negative & crowding, overlap, or small scale merges instances into indistinguishable groups. Apply the penalty in proportion to severity and affected relevant area.\\
B12 / Scoring & 90-100 dense instances separable; 70-89 limited merges; 40-69 frequent ambiguity; 0-39 most collapse into groups.\\
\midrule
\multicolumn{2}{@{}p{\MDDefinitionWidth}@{}}{\textbf{B13}\quad \dimid{depth\_\allowbreak{}of\_\allowbreak{}field\_\allowbreak{}control}}\\*
B13 / Definition & Evaluate whether the visible focus plane, resolved depth range, and foreground-to-background blur pattern form a coherent depth-of-field treatment. A higher score means visually dominant subjects or planes are clearly resolved and blur transitions are smooth and consistent. A lower score means visibly dominant content is soft while less prominent planes receive focus, or depth blur changes abruptly and distractingly. Do not reward shallow depth of field by default; a consistently all-in-focus image can score highly.\\
B13 / Positive & clearly resolved visually dominant planes with smooth and coherent depth-blur transitions\\
B13 / Negative & visually dominant planes remain soft or depth blur changes abruptly and inconsistently\\
B13 / Scoring & 90-100 focus placement, resolved depth range, and blur transitions are exceptionally coherent; 70-89 minor local focus or transition mismatch; 40-69 several visible planes are inconsistently resolved; 0-39 the visible focus pattern lacks a coherent depth structure.\\
\midrule
\multicolumn{2}{@{}p{\MDDefinitionWidth}@{}}{\textbf{B14}\quad \dimid{depth\_\allowbreak{}structure\_\allowbreak{}observability}}\\*
B14 / Definition & Evaluate visibility of relative depth and 3D scene layout cues. A higher score means near-far ordering, support surfaces, occlusion, and geometry cues make layout observable, while a lower score means depth ordering and scene geometry are ambiguous, collapsed, or contradicted. Judge primarily from occlusion ordering, perspective, support contact, scale gradients, shading, and layout continuity. Weight the evidence by severity, affected relevant area, and task relevance. Do not treat ordinary subject matter, artistic style, or an unusual but still observable property as a failure unless it directly removes the stated visual evidence.\\
B14 / Positive & near-far ordering, support surfaces, occlusion, and geometry cues make layout observable. Visible evidence: occlusion ordering, perspective, support contact, scale gradients, shading, and layout continuity.\\
B14 / Negative & depth ordering and scene geometry are ambiguous, collapsed, or contradicted. Apply the penalty in proportion to severity and affected relevant area.\\
B14 / Scoring & 90-100 depth strongly observable; 70-89 minor ambiguity; 40-69 several uncertain regions; 0-39 layout broadly ambiguous.\\
\midrule
\multicolumn{2}{@{}p{\MDDefinitionWidth}@{}}{\textbf{B15}\quad \dimid{detail\_\allowbreak{}fidelity}}\\*
B15 / Definition & Whether the image sharpness is appropriate and visually suitable, with details clearly resolved rather than blurred, smeared, or unnaturally oversharpened. For this dimension, a higher score means the image details are more clearly resolved with more appropriate and natural sharpness.\\
B15 / Positive & an image with appropriate sharpness, crisp but natural edges, clear textures, and well resolved fine structures without obvious oversharpening\\
B15 / Negative & an image with inappropriate sharpness, such as blur, softness, smeared textures, weak detail definition, or obvious oversharpening artifacts\\
B15 / Scoring & Dimension-specific score meaning:
For this dimension, the 0-100 score measures how good, appropriate, and visually successful the image is on the named dimension.
A higher score means the image is better on this dimension according to the dimension explanation and reference prompts.
A lower score means the image shows stronger visible weaknesses on this dimension.\\
\midrule
\multicolumn{2}{@{}p{\MDDefinitionWidth}@{}}{\textbf{B16}\quad \dimid{layout\_\allowbreak{}coherence}}\\*
B16 / Definition & Evaluate whether visible blocks, regions, and repeated elements form a coherent spatial layout. A higher score means alignment, spacing, grouping, hierarchy, and boundaries follow a stable organizing system. A lower score means visible elements collide, drift, overlap, fragment, or use inconsistent alignment and spacing. Judge visible spatial organization rather than symbol recognition or the meaning of the depicted content.\\
B16 / Positive & coherent block and region organization with stable alignment, spacing, grouping, and hierarchy\\
B16 / Negative & fragmented or colliding visible elements with inconsistent alignment, grouping, boundaries, or spacing\\
B16 / Scoring & 90-100 spatial organization is stable and internally consistent; 70-89 minor local irregularity; 40-69 repeated layout conflicts; 0-39 the visible layout is broadly unusable.\\
\midrule
\multicolumn{2}{@{}p{\MDDefinitionWidth}@{}}{\textbf{B17}\quad \dimid{entity\_\allowbreak{}recognizability}}\\*
B17 / Definition & Evaluate how readily salient entities can be identified. A higher score means entities show distinctive shapes, parts, and cues for confident identification, while a lower score means entities are obscured, tiny, blurred, truncated, or ambiguous. Judge primarily from silhouette, discriminative parts, texture cues, occlusion, blur, and scale. Weight the evidence by severity, affected relevant area, and task relevance. Do not treat ordinary subject matter, artistic style, or an unusual but still observable property as a failure unless it directly removes the stated visual evidence.\\
B17 / Positive & entities show distinctive shapes, parts, and cues for confident identification. Visible evidence: silhouette, discriminative parts, texture cues, occlusion, blur, and scale.\\
B17 / Negative & entities are obscured, tiny, blurred, truncated, or ambiguous. Apply the penalty in proportion to severity and affected relevant area.\\
B17 / Scoring & 90-100 immediately identifiable; 70-89 minor ambiguity; 40-69 several uncertain entities; 0-39 most relevant entities unidentifiable.\\
\midrule
\multicolumn{2}{@{}p{\MDDefinitionWidth}@{}}{\textbf{B18}\quad \dimid{environmental\_\allowbreak{}occlusion\_\allowbreak{}visibility}}\\*
B18 / Definition & Evaluate visibility of relevant evidence through intervening media or surface obstruction. A higher score means veiling media, suspended particles, droplets, diffuse attenuation, or surface obstruction do not materially obscure relevant evidence, while a lower score means they substantially veil, mask, or distort it. Judge primarily from transmission loss, veil density, coverage, local contrast loss, and affected relevant regions. Weight the evidence by severity, affected relevant area, and task relevance. Do not infer the physical cause of an obstruction beyond what is visibly supported.\\
B18 / Positive & intervening media or surface obstruction do not materially obscure relevant evidence. Visible evidence: transmission loss, veil density, coverage, local contrast loss, and affected relevant regions.\\
B18 / Negative & intervening media or surface obstruction substantially veils, masks, or distorts relevant evidence. Apply the penalty in proportion to severity and affected relevant area.\\
B18 / Scoring & 90-100: environmental obstruction is negligible; 70-89: small affected areas; 40-69: significant local obstruction; 0-39: most relevant evidence is obscured.\\
\midrule
\multicolumn{2}{@{}p{\MDDefinitionWidth}@{}}{\textbf{B19}\quad \dimid{symbol\_\allowbreak{}form\_\allowbreak{}integrity}}\\*
B19 / Definition & Evaluate the geometric integrity of directly inspectable symbols, marks, or compact forms. A form is inspectable only when its strokes, contours, and interior gaps can be resolved from image pixels without relying on semantic context. A higher score means visible parts, joins, terminals, enclosed spaces, and separations retain complete and plausible geometry; a lower score means they are broken, fused, missing, duplicated, or malformed. Do not treat occlusion, fading, perspective, blur, or small size as form damage unless the geometry of an inspectable form is itself visibly deformed.\\
B19 / Positive & directly inspectable visible symbols or compact forms with complete plausible strokes, contours, joins, enclosed spaces, and separations\\
B19 / Negative & directly inspectable visible forms with broken, fused, missing, duplicated, or malformed geometry\\
B19 / Scoring & 90-100: nearly all relevant inspectable forms are intact; 70-89: minor local defects; 40-69: repeated visible geometry defects; 0-39: relevant form geometry is broadly unusable. Mark not applicable when no relevant inspectable form is present.\\
\midrule
\multicolumn{2}{@{}p{\MDDefinitionWidth}@{}}{\textbf{B20}\quad \dimid{lighting\_\allowbreak{}harmony}}\\*
B20 / Definition & Evaluate whether the visible direction, distribution, softness, and color of light form a coherent aesthetic treatment across the image. A higher score means highlights and shadows jointly reveal form and establish a consistent visual atmosphere without discordant light patches. A lower score means visible lighting direction, color, or local intensity conflicts across subjects and regions. Do not duplicate brightness suitability, clipping, localized glare, or simple visibility: a dark or bright image can still have harmonious lighting.\\
B20 / Positive & coherent direction, distribution, softness, and color of light supporting shape, mood, and attention\\
B20 / Negative & discordant visible lighting direction, color, or local intensity across image regions\\
B20 / Scoring & 90-100 visible lighting is exceptionally coherent across the image; 70-89 minor local mismatch; 40-69 multiple discordant lighting regions; 0-39 the visible lighting treatment is broadly incoherent.\\
\midrule
\multicolumn{2}{@{}p{\MDDefinitionWidth}@{}}{\textbf{B21}\quad \dimid{lighting\_\allowbreak{}Reasonableness}}\\*
B21 / Definition & Evaluate whether the visible lighting is reasonable for viewing the scene and interpreting its relevant content. A higher score means illumination is appropriately distributed and controlled: important regions are sufficiently lit, shadows retain useful evidence, highlights are not distracting or excessively clipped, and the lighting direction and intensity support natural, stable interpretation. A lower score means lighting is poorly placed, uneven, overly harsh, implausible, or otherwise makes relevant content difficult or uncomfortable to view. Judge primarily from illumination distribution, shadow detail, highlight control, lighting direction, and the effect on relevant evidence. Weight the evidence by severity, affected relevant area, and task relevance. Do not penalize a deliberately dark, bright, or dramatic scene when its lighting remains coherent and its relevant visual evidence is still interpretable.\\
B21 / Positive & illumination is appropriately distributed and controlled, with readable important regions, retained shadow detail, controlled highlights, and lighting that supports natural scene interpretation.\\
B21 / Negative & lighting is poorly placed, uneven, overly harsh, implausible, or obscures relevant evidence through unreadable shadows, distracting highlights, or unsuitable illumination.\\
B21 / Scoring & 90-100: lighting is highly appropriate, coherent, and supportive of relevant evidence; 70-89: minor local lighting imbalance or highlight/shadow issue; 40-69: noticeable lighting problems reduce interpretation; 0-39: lighting broadly prevents reliable viewing of relevant content.\\
\midrule
\multicolumn{2}{@{}p{\MDDefinitionWidth}@{}}{\textbf{B22}\quad \dimid{material\_\allowbreak{}cue\_\allowbreak{}observability}}\\*
B22 / Definition & Evaluate whether visible surfaces provide recoverable material cues through texture, granularity, reflectance, translucency, gloss, or repeated pattern. A higher score means surface appearance cues are resolved, coherent within surfaces, and differentiated across relevant surfaces. A lower score means visible surface evidence is smeared, clipped, aliased, homogenized, or too ambiguous to support a stable material appearance. Judge visible surface evidence rather than object shape, color richness, generic edge sharpness, or semantic identity.\\
B22 / Positive & recoverable visible material cues through coherent texture granularity reflectance translucency gloss and pattern\\
B22 / Negative & smeared clipped aliased homogenized or ambiguous visible surface appearance cues\\
B22 / Scoring & 90-100 visible material cues are exceptionally complete and coherent; 70-89 minor local ambiguity; 40-69 several surfaces lose distinctive appearance cues; 0-39 visible material evidence is broadly unrecoverable.\\
\midrule
\multicolumn{2}{@{}p{\MDDefinitionWidth}@{}}{\textbf{B23}\quad \dimid{microstructure\_\allowbreak{}resolvability}}\\*
B23 / Definition & Evaluate resolvability of relevant fine-scale repeated, layered, granular, or textured structures. A higher score means fine structures retain distinguishable local organization, while a lower score means they are blurred, aliased, compressed, merged, or undersampled so local organization cannot be resolved. Judge primarily from small-scale texture, repeated-element separation, fine boundaries, sampling density, and local blur. Weight the evidence by severity, affected relevant area, and task relevance. Do not infer the semantic identity or physical scale of fine structures.\\
B23 / Positive & fine repeated, layered, granular, or textured structures retain distinguishable local organization. Visible evidence: small-scale texture, repeated-element separation, fine boundaries, sampling density, and local blur.\\
B23 / Negative & fine structures are blurred, aliased, compressed, merged, or undersampled so local organization cannot be resolved. Apply the penalty in proportion to severity and affected relevant area.\\
B23 / Scoring & 90-100: relevant microstructure is clearly resolved; 70-89: minor local loss; 40-69: widespread uncertainty; 0-39: microstructure is largely unresolved. Use only where such structure is task-relevant.\\
\midrule
\multicolumn{2}{@{}p{\MDDefinitionWidth}@{}}{\textbf{B24}\quad \dimid{multiscale\_\allowbreak{}resolvability}}\\*
B24 / Definition & Evaluate whether visible content remains resolvable across at least two clearly present scale bands in the same image. A higher score means global layout or large structures and the smallest visibly meaningful instances or structures both retain sufficient pixel support. A lower score means one visible scale band, usually fine or distant content, collapses even though another scale band remains usable. Judge scale bands evident from the pixels, including smallest-instance detail, scale-dependent crowding, and preservation of global context. Do not use this dimension as a second generic sharpness score.\\
B24 / Positive & visible large-scale context and the smallest meaningful instances or structures are both resolved across multiple scale bands\\
B24 / Negative & one clearly visible scale band collapses especially fine or distant content while another scale band remains usable\\
B24 / Scoring & 90-100 global context and the smallest clearly visible evidence are both highly usable; 70-89 the smallest visible scale band has minor loss; 40-69 one clearly present scale band is substantially unresolved; 0-39 the smallest visibly meaningful content is effectively absent despite usable coarse context. Use only scale bands visible in the image and do not substitute a generic sharpness score.\\
\midrule
\multicolumn{2}{@{}p{\MDDefinitionWidth}@{}}{\textbf{B25}\quad \dimid{noise\_\allowbreak{}cleanliness}}\\*
B25 / Definition & Whether the image has an appropriate cleanliness level, meaning visible random noise, grain, and sensor artifacts are well controlled and not distracting. For this dimension, a higher score means lower visible noise and cleaner image quality.\\
B25 / Positive & a clean image with well controlled visible noise, low distracting grain, minimal sensor or compression artifacts, and broadly readable image structure. Smooth regions should look naturally clean rather than artificially smeared, and the absence of visible noise should not come from severe blur or loss of detail\\
B25 / Negative & an image with inappropriate visible noise, obvious distracting grain, random speckles, sensor noise, or visible compression artifacts. Large-area defocus blur, motion blur, smeared detail, or image-wide loss of readable structure should be considered a negative factor for this dimension when it prevents viewers from clearly perceiving the image content. The score penalty should depend on the severity, spatial extent, and impact on overall readability; minor local blur or small isolated soft regions should not by itself imply a low noisiness score\\
B25 / Scoring & Dimension-specific score meaning:
For this dimension, the 0-100 score measures how good, appropriate, and visually successful the image is on the named dimension.
A higher score means the image is better on this dimension according to the dimension explanation and reference prompts.
A lower score means the image shows stronger visible weaknesses on this dimension.\\
\midrule
\multicolumn{2}{@{}p{\MDDefinitionWidth}@{}}{\textbf{B26}\quad \dimid{oriented\_\allowbreak{}instance\_\allowbreak{}shape\_\allowbreak{}integrity}}\\*
B26 / Definition & Evaluate whether the principal axis and, when visible asymmetry permits, the front-to-back heading of each visually discrete, spatially bounded instance can be inferred from its own shape structure. Count a region only when it has a closed, finite extent and appears as one object-like instance. Do not use continuous scene-layout lines, extended surfaces, open boundaries, or general repeated alignment as substitutes for bounded-instance evidence. A higher score means visible endpoints, axial parts, asymmetry, and repeated within-instance directional cues agree on a stable angle or heading. A lower score means foreshortening, near-symmetry, tiny scale, blur, or missing directional parts makes the angle or heading ambiguous. Judge orientation-specific geometry only. Do not score generic edge contrast, separation from the background, semantic identity, instance density, or overall sharpness; a bounded instance may have a clearly separated outer boundary yet receive a low score when its orientation remains ambiguous.\\
B26 / Positive & stable visible principal axes of discrete bounded instances and, where asymmetry is visible, recoverable front-to-back headings supported by endpoints and within-instance directional parts\\
B26 / Negative & ambiguous axes or headings of discrete bounded instances caused by near-symmetry, foreshortening, tiny scale, blur, or missing directional parts, without substituting continuous layouts or open structures for instance evidence\\
B26 / Scoring & 90-100 the angles and visible headings of nearly all qualifying bounded instances are exceptionally stable; 70-89 most principal axes are recoverable with minor front-back ambiguity; 40-69 a substantial portion of bounded instances has uncertain axes or headings; 0-39 orientation-specific geometry of the bounded instances is broadly unusable.\\
\midrule
\multicolumn{2}{@{}p{\MDDefinitionWidth}@{}}{\textbf{B27}\quad \dimid{sequential\_\allowbreak{}layout\_\allowbreak{}traceability}}\\*
B27 / Definition & Evaluate whether a coherent sequence can be traced across visible spatially ordered elements. A higher score means transitions among aligned blocks, repeated groups, directional cues, and continuation links are visually unambiguous. A lower score means competing paths, detached elements, or broken continuation cues make the next step uncertain. Judge visible sequence cues rather than symbol recognition or general layout neatness.\\
B27 / Positive & an unambiguous visible sequence across ordered regions, groups, or directional elements\\
B27 / Negative & ambiguous visible sequence caused by competing paths, detached elements, or broken continuation cues\\
B27 / Scoring & 90-100 the complete visible sequence is unambiguous; 70-89 one or two minor transitions require care; 40-69 several order transitions are uncertain; 0-39 no reliable sequence can be reconstructed.\\
\midrule
\multicolumn{2}{@{}p{\MDDefinitionWidth}@{}}{\textbf{B28}\quad \dimid{region\_\allowbreak{}separability}}\\*
B28 / Definition & Evaluate whether semantically distinct regions are visually separable. A higher score means a relevant region has a distinguishable extent, coherent interior evidence, and separable adjacency, while a lower score means region membership is visually ambiguous because interiors blend with neighbors or relevant boundaries collapse. Judge primarily from region-to-region contrast, texture or appearance consistency, boundary continuity, occlusion, and local clutter. Weight the evidence by severity, affected relevant area, and task relevance. Do not treat ordinary subject matter, a valid style, or a property that remains visually observable as a failure unless it directly removes the stated evidence.\\
B28 / Positive & a relevant region has a distinguishable extent, coherent interior evidence, and separable adjacency. Visible evidence: region-to-region contrast, texture or appearance consistency, boundary continuity, occlusion, and local clutter.\\
B28 / Negative & region membership is visually ambiguous because interiors blend with neighbors or relevant boundaries collapse. Apply the penalty in proportion to severity and affected relevant area.\\
B28 / Scoring & 90-100: relevant regions are consistently distinguishable; 70-89: small ambiguous areas; 40-69: frequent local mixing; 0-39: relevant regions are broadly inseparable.\\
\midrule
\multicolumn{2}{@{}p{\MDDefinitionWidth}@{}}{\textbf{B29}\quad \dimid{surface\_\allowbreak{}region\_\allowbreak{}observability}}\\*
B29 / Definition & Evaluate observability of relevant surface regions and their local state. A higher score means surface extent, boundaries, condition cues, and continuity are visually clear, while a lower score means surface extent or state is concealed by darkness, weather, reflection, occlusion, shadow, or blending with surroundings. Judge primarily from edge visibility, surface texture, region continuity, reflections, and obstruction. Weight the evidence by severity, affected relevant area, and task relevance. Do not infer an unshown function or semantic category for a surface.\\
B29 / Positive & relevant surface extent, boundaries, condition cues, and continuity are visually clear. Visible evidence: edge visibility, surface texture, region continuity, reflections, and obstruction.\\
B29 / Negative & relevant surface extent or state is concealed by darkness, weather, reflection, occlusion, shadow, or blending with surroundings. Apply the penalty in proportion to severity and affected relevant area.\\
B29 / Scoring & 90-100: relevant surface regions are readily interpretable; 70-89: minor local ambiguity; 40-69: substantial ambiguous sections; 0-39: relevant surface regions are broadly unobservable.\\
\midrule
\multicolumn{2}{@{}p{\MDDefinitionWidth}@{}}{\textbf{B30}\quad \dimid{scene\_\allowbreak{}relation\_\allowbreak{}clarity}}\\*
B30 / Definition & Evaluate clarity of spatial, action, and interaction relations. A higher score means relative positions, contacts, containment, orientation, and interactions are unambiguous, while a lower score means relations are ambiguous due to occlusion, cropping, overlap, weak context, or unclear orientation. Judge primarily from relative position, contact, overlap, directed configuration, relative alignment, depth ordering, and context. Weight the evidence by severity, affected relevant area, and task relevance. Do not infer an interaction that is not supported by visible evidence.\\
B30 / Positive & relative positions, contacts, containment, orientation, and interactions are unambiguous. Visible evidence: relative position, contact, overlap, directed configuration, relative alignment, depth ordering, and context.\\
B30 / Negative & relations are ambiguous due to occlusion, cropping, overlap, weak context, or unclear orientation. Apply the penalty in proportion to severity and affected relevant area.\\
B30 / Scoring & 90-100 relations directly observable; 70-89 small ambiguity; 40-69 several uncertain; 0-39 broadly ambiguous.\\
\midrule
\multicolumn{2}{@{}p{\MDDefinitionWidth}@{}}{\textbf{B31}\quad \dimid{semantic\_\allowbreak{}content\_\allowbreak{}appeal}}\\*
B31 / Definition & Evaluate the visual and semantic interest expressed by the depicted subjects, actions, expressions, events, or visible ideas, independently of rendering quality and composition. A higher score means the visible content contains a distinctive moment, expressive interaction, unusual subject, or clearly engaging visual idea. A lower score means the visible content is generic, repetitive, emotionally flat, or lacks a discernible point of interest. Judge only what is depicted in the image rather than sharpness, color treatment, or composition.\\
B31 / Positive & engaging subject matter, moment, expression, event, or visual idea with sustained semantic interest\\
B31 / Negative & generic, repetitive, emotionally flat content with little discernible semantic interest\\
B31 / Scoring & 90-100 the depicted content contains exceptionally distinctive and compelling visible interest; 70-89 the visible content is clearly engaging; 40-69 visible interest is limited or inconsistent; 0-39 little discernible semantic point of interest is visible.\\
\midrule
\multicolumn{2}{@{}p{\MDDefinitionWidth}@{}}{\textbf{B32}\quad \dimid{spatial\_\allowbreak{}topology\_\allowbreak{}continuity}}\\*
B32 / Definition & Evaluate continuity and connectivity evidence for relevant linear or branching networks. A higher score means network segments and junctions can be traced through their visible extent, while a lower score means they are broken, occluded, merged, or ambiguous. Judge primarily from line continuity, junction visibility, crossing geometry, occlusion, and gaps. Weight the evidence by severity, affected relevant area, and task relevance. Do not infer a network's semantic type from its appearance.\\
B32 / Positive & relevant linear or branching networks can be traced through continuous segments and junctions. Visible evidence: line continuity, junction visibility, crossing geometry, occlusion, and gaps.\\
B32 / Negative & network structures are broken, occluded, merged, or ambiguous. Apply the penalty in proportion to severity and affected relevant area.\\
B32 / Scoring & 90-100 topology easy to trace; 70-89 small gaps; 40-69 repeated ambiguous connections; 0-39 connectivity unusable.\\
\midrule
\multicolumn{2}{@{}p{\MDDefinitionWidth}@{}}{\textbf{B33}\quad \dimid{structural\_\allowbreak{}coherence}}\\*
B33 / Definition & Evaluate coherence of spatial structures and object shapes. A higher score means lines, surfaces, and object parts form geometrically consistent structures, while a lower score means relevant structures are warped, broken, duplicated, or internally inconsistent. Judge primarily from line continuity, shape consistency, perspective, repeated patterns, and region adjacency. Weight the evidence by severity, affected relevant area, and task relevance. Do not treat ordinary subject matter, artistic style, or an unusual but still observable property as a failure unless it directly removes the stated visual evidence.\\
B33 / Positive & lines, surfaces, and object parts form geometrically consistent structures. Visible evidence: line continuity, shape consistency, perspective, repeated patterns, and region adjacency.\\
B33 / Negative & relevant structures are warped, broken, duplicated, or internally inconsistent. Apply the penalty in proportion to severity and affected relevant area.\\
B33 / Scoring & 90-100 coherent; 70-89 small irregularities; 40-69 clear disruption; 0-39 pervasive incoherence.\\
\midrule
\multicolumn{2}{@{}p{\MDDefinitionWidth}@{}}{\textbf{B34}\quad \dimid{structured\_\allowbreak{}pattern\_\allowbreak{}parseability}}\\*
B34 / Definition & Evaluate whether the internal organization of visible structured patterns can be parsed from the image. A higher score means repeated units, ordered groups, bounded subregions, branches, separators, and associations are visually recoverable. A lower score means alignment, grouping, separators, or associations collapse. Judge internal organization rather than semantic interpretation or overall composition.\\
B34 / Positive & internally parseable structured patterns with recoverable repeated units, ordered groups, bounded subregions, separators, and associations\\
B34 / Negative & structured patterns whose separators, alignment, grouping, or associations collapse\\
B34 / Scoring & 90-100 all relevant internal relations are recoverable; 70-89 minor local ambiguity; 40-69 several visible units, groups, or associations are uncertain; 0-39 the structured pattern cannot be reliably parsed.\\
\midrule
\multicolumn{2}{@{}p{\MDDefinitionWidth}@{}}{\textbf{B35}\quad \dimid{subject\_\allowbreak{}emphasis\_\allowbreak{}clarity}}\\*
B35 / Definition & Evaluate whether the visible image establishes an unambiguous dominant subject or focal hierarchy. A higher score means framing, scale, contrast, isolation, pose, or directional cues consistently concentrate attention on one subject or an ordered set of subjects. A lower score means competing elements, weak hierarchy, awkward cropping, or background competition leave the focal structure unclear. Judge visible emphasis rather than category recognizability, semantic appeal, or generic background cleanliness.\\
B35 / Positive & an unambiguous visually dominant subject supported by coherent framing, scale, isolation, and attention cues\\
B35 / Negative & weak or conflicting visible focal hierarchy with competing elements and unclear emphasis\\
B35 / Scoring & 90-100 the visible focal hierarchy is immediate and coherent; 70-89 minor competition; 40-69 several elements compete without a stable order; 0-39 no reliable dominant subject or focal hierarchy is visible.\\
\midrule
\multicolumn{2}{@{}p{\MDDefinitionWidth}@{}}{\textbf{B36}\quad \dimid{foreground\_\allowbreak{}background\_\allowbreak{}separability}}\\*
B36 / Definition & Evaluate visual separation of relevant foreground marks, objects, or regions from their immediate background. A higher score means foreground evidence remains distinct from the surface behind it, while a lower score means it blends into similarly colored, textured, reflective, or cluttered surroundings. Judge primarily from local luminance and color contrast, texture competition, reflections, and boundary visibility. Weight the evidence by severity, affected relevant area, and task relevance.\\
B36 / Positive & relevant foreground evidence remains distinct from the surface behind it. Visible evidence: local luminance and color contrast, texture competition, reflections, and boundary visibility.\\
B36 / Negative & relevant foreground evidence blends into similarly colored, textured, reflective, or cluttered background. Apply the penalty in proportion to severity and affected relevant area.\\
B36 / Scoring & 90-100 strongly separable; 70-89 modest competition; 40-69 frequent blending; 0-39 foreground and background are broadly merged.\\
\midrule
\multicolumn{2}{@{}p{\MDDefinitionWidth}@{}}{\textbf{B37}\quad \dimid{symbol\_\allowbreak{}geometric\_\allowbreak{}regularity}}\\*
B37 / Definition & Evaluate geometric stability of visible symbols, marks, or repeated compact forms. A higher score means alignment, proportions, spacing, and projection are stable enough for visual interpretation, while a lower score means warp, curvature, skew, stretch, or irregular spacing impairs interpretation. Judge primarily from alignment continuity, orientation, aspect ratio, spacing, and perspective distortion. Weight the evidence by severity, affected relevant area, and task relevance.\\
B37 / Positive & alignment, proportions, spacing, and perspective are stable enough for visual interpretation. Visible evidence: alignment continuity, orientation, aspect ratio, spacing, and perspective distortion.\\
B37 / Negative & severe warp, curvature, skew, stretch, or irregular spacing impairs visual interpretation. Apply the penalty in proportion to severity and affected relevant area.\\
B37 / Scoring & 90-100 stable geometry; 70-89 mild effects; 40-69 noticeable distortion; 0-39 severe geometry.\\
\midrule
\multicolumn{2}{@{}p{\MDDefinitionWidth}@{}}{\textbf{B38}\quad \dimid{symbol\_\allowbreak{}legibility}}\\*
B38 / Definition & Evaluate interpretability of visible symbols, marks, and compact graphical forms. A higher score means their strokes, contours, or distinctive parts are sharp, sufficiently sampled, and discriminable, while a lower score means they are too small, blurred, distorted, occluded, or low contrast to distinguish. Judge primarily from stroke or contour clarity, separation, resolution, perspective, blur, and occlusion. Weight the evidence by severity, affected relevant area, and task relevance.\\
B38 / Positive & relevant symbols, marks, or compact forms are sharp, sufficiently sampled, and distinguishable. Visible evidence: stroke or contour clarity, separation, resolution, perspective, blur, and occlusion.\\
B38 / Negative & relevant symbols or compact forms are too small, blurred, distorted, occluded, or low contrast to distinguish. Apply the penalty in proportion to severity and affected relevant area.\\
B38 / Scoring & 90-100 most relevant forms are readily distinguishable; 70-89 minor uncertainty; 40-69 only some are distinguishable; 0-39 relevant forms are largely uninterpretable.\\
\midrule
\multicolumn{2}{@{}p{\MDDefinitionWidth}@{}}{\textbf{B39}\quad \dimid{thin\_\allowbreak{}linear\_\allowbreak{}structure\_\allowbreak{}traceability}}\\*
B39 / Definition & Evaluate traceability of relevant thin and elongated structures. A higher score means relevant narrow lines, paths, markings, or strokes can be followed continuously through their extent, while a lower score means they are broken, merged, occluded, blurred, or too weak to trace reliably. Judge primarily from line continuity, local contrast, width support, junction visibility, crossings, and gap severity. Weight the evidence by severity, affected relevant area, and task relevance. Do not infer the semantic type of a thin structure from its appearance.\\
B39 / Positive & relevant narrow lines, paths, markings, or strokes can be followed continuously through their extent. Visible evidence: line continuity, local contrast, width support, junction visibility, crossings, and gap severity.\\
B39 / Negative & relevant thin structures are broken, merged, occluded, blurred, or too weak to trace reliably. Apply the penalty in proportion to severity and affected relevant area.\\
B39 / Scoring & 90-100: relevant linear structures are readily traceable; 70-89: minor short gaps; 40-69: repeated ambiguous segments; 0-39: paths cannot be followed reliably.\\
\midrule
\multicolumn{2}{@{}p{\MDDefinitionWidth}@{}}{\textbf{B40}\quad \dimid{visual\_\allowbreak{}symbol\_\allowbreak{}recognizability}}\\*
B40 / Definition & Evaluate recognizability of relevant visual symbols, icons, signs, signals, and non-text graphical indicators. A higher score means relevant symbols have sufficient scale, contrast, shape integrity, and visibility for confident visual interpretation, while a lower score means they are too small, blurred, occluded, overexposed, distorted, or ambiguous to interpret. Judge primarily from symbol shape, distinctive internal cues, color state where relevant, scale, occlusion, blur, and local contrast. Weight the evidence by severity, affected relevant area, and task relevance.\\
B40 / Positive & relevant visual symbols have sufficient scale, contrast, shape integrity, and visibility for confident visual interpretation. Visible evidence: symbol shape, distinctive internal cues, color state where relevant, scale, occlusion, blur, and local contrast.\\
B40 / Negative & relevant visual symbols are too small, blurred, occluded, overexposed, distorted, or ambiguous to interpret. Apply the penalty in proportion to severity and affected relevant area.\\
B40 / Scoring & 90-100: relevant symbols are immediately interpretable; 70-89: minor uncertainty; 40-69: several relevant symbols are uncertain; 0-39: most relevant symbols are unusable.\\
\midrule

\multicolumn{2}{@{}l}{\textbf{MD61-Open: Autonomous driving}}\\*
\multicolumn{2}{@{}p{\MDDefinitionWidth}@{}}{\textbf{O01}\quad \dimid{driving\_\allowbreak{}perception\_\allowbreak{}evidence\_\allowbreak{}mos}}\\*
O01 / Definition & Evaluate the joint visibility of evidence needed to interpret a road scene: visible road users, drivable surfaces, lane markings, and their spatial boundaries. A higher score means that these elements are simultaneously resolvable, separable, and spatially coherent across the image, while a lower score means that blur, darkness, glare, noise, weather, occlusion, or weak contrast materially removes one or more kinds of evidence. Judge the joint clarity of visible road-scene elements, weight a severe bottleneck more than a small cosmetic defect, and do not reward an empty or simple road merely for containing fewer elements.\\
O01 / Positive & Visible road users, drivable surfaces, lane markings, and spatial boundaries are jointly clear, separable, and coherent.\\
O01 / Negative & One or more major kinds of road-scene evidence are unresolved, merged, concealed, or spatially ambiguous over consequential regions.\\
O01 / Scoring & 90-100: all major visible road-scene evidence is strong. 75-89: broadly clear with minor local limitations. 50-74: usable but at least one evidence type is materially weak. 25-49: several evidence types are difficult to recover. 0-24: the road scene is broadly uninterpretable.\\
\midrule
\multicolumn{2}{@{}p{\MDDefinitionWidth}@{}}{\textbf{O02}\quad \dimid{road\_\allowbreak{}user\_\allowbreak{}instance\_\allowbreak{}resolvability}}\\*
O02 / Definition & Evaluate whether every visible road user, including vehicles, riders, cyclists, and pedestrians, retains enough shape, extent, local contrast, and separation to be individually resolved. A higher score means that both large and small road users have visible instance structure and recoverable extents, while a lower score means that they collapse into indistinct marks, merge with nearby objects, or lose defining parts through blur, occlusion, darkness, glare, or background blending. Judge all visible road users and weight the fraction and severity of affected instances. If no road user is visible, mark the dimension not applicable.\\
O02 / Positive & Visible road users retain individual shape, extent, local contrast, and separation, including small or distant instances.\\
O02 / Negative & Visible road users are blurred, merged, hidden, undersampled, or blended so that individual instances and extents are difficult to resolve.\\
O02 / Scoring & 90-100: nearly every visible road user is readily resolved. 75-89: most are clear with limited difficult instances. 50-74: several instances are marginal. 25-49: most instances are poorly resolved. 0-24: visible road users cannot be individually recovered. Use 0 only as the score placeholder when not applicable.\\
\midrule
\multicolumn{2}{@{}p{\MDDefinitionWidth}@{}}{\textbf{O03}\quad \dimid{drivable\_\allowbreak{}surface\_\allowbreak{}boundary\_\allowbreak{}clarity}}\\*
O03 / Definition & Evaluate whether visible road-like traversable surfaces form coherent regions with traceable boundaries against sidewalks, curbs, shoulders, medians, obstacles, and non-road surroundings. A higher score means that surface interiors and outer limits remain visually distinct and continuous, while a lower score means that shadow, reflection, glare, weather, occlusion, weak contrast, or texture loss makes the surface extent ambiguous. Judge all visible road-surface regions from their pixels alone. Do not assume a hidden route or vehicle-specific driving policy.\\
O03 / Positive & Visible road-surface interiors are coherent and their boundaries against surrounding regions are continuous and distinct.\\
O03 / Negative & Road-surface extent is visually ambiguous because interiors fragment or boundaries disappear into adjacent regions.\\
O03 / Scoring & 90-100: surface extent and boundaries are unambiguous. 75-89: minor localized uncertainty. 50-74: repeated ambiguous sections remain. 25-49: large surface regions are difficult to separate. 0-24: road-surface extent is broadly unrecoverable.\\
\midrule
\multicolumn{2}{@{}p{\MDDefinitionWidth}@{}}{\textbf{O04}\quad \dimid{lane\_\allowbreak{}marking\_\allowbreak{}traceability}}\\*
O04 / Definition & Evaluate whether every visible lane marking can be followed as a thin linear structure through its visible extent. A higher score means that lane strokes retain width, contrast, continuity, orientation, and separation from road texture, while a lower score means that they fade, blur, break, merge with glare or shadows, or become confused with surface patterns. Judge only visible painted or physically marked lane evidence. If no lane marking is visible, mark the dimension not applicable.\\
O04 / Positive & Visible lane markings retain continuous strokes, clear orientation, stable width, and separation from the road surface.\\
O04 / Negative & Visible lane markings fade, fragment, blur, merge with surface texture, or lose a traceable path.\\
O04 / Scoring & 90-100: nearly all visible markings are continuously traceable. 75-89: minor gaps or weak segments. 50-74: several markings are intermittently traceable. 25-49: most markings are fragmented or ambiguous. 0-24: visible markings cannot be followed. Use 0 only as the score placeholder when not applicable.\\
\midrule
\multicolumn{2}{@{}p{\MDDefinitionWidth}@{}}{\textbf{O05}\quad \dimid{road\_\allowbreak{}scene\_\allowbreak{}exposure\_\allowbreak{}evidence\_\allowbreak{}preservation}}\\*
O05 / Definition & Evaluate whether the visible road scene preserves structural evidence across shadows, midtones, and highlights. A higher score means that road users, surface boundaries, and lane details remain visible without consequential black crush, highlight clipping, flare, or local glare, while a lower score means that exposure loss erases these structures. Weight the affected visible area and the number of evidence types lost rather than the global mean brightness. Do not penalize a naturally dark or bright scene when its structures remain observable.\\
O05 / Positive & Shadows, midtones, and highlights preserve visible road users, surface boundaries, and lane structure without consequential clipping or glare.\\
O05 / Negative & Blocked shadows, blown highlights, flare, or glare erase visible road users, surface boundaries, or lane structure.\\
O05 / Scoring & 90-100: exposure preserves nearly all visible road-scene structure. 75-89: minor localized loss. 50-74: several regions lose useful evidence. 25-49: major structures are clipped or blocked. 0-24: exposure failure removes most road-scene evidence.\\
\midrule
\multicolumn{2}{@{}p{\MDDefinitionWidth}@{}}{\textbf{O06}\quad \dimid{localized\_\allowbreak{}road\_\allowbreak{}glare\_\allowbreak{}nonobstruction}}\\*
O06 / Definition & Evaluate how fully visible road users, road-surface boundaries, and lane markings remain readable inside and around localized bright veils, flare, reflections, or glare patches. A higher score means that bright interference is absent or preserves underlying shape, edge, and texture evidence, while a lower score means that one or more bright regions wash out consequential road-scene structure. Judge the visible overlap between bright interference and road-scene evidence, weighting both opacity and affected area. Do not penalize ordinary bright objects, lamps, sky, or highlights when their pixels do not conceal surrounding structure.\\
O06 / Positive & Localized bright regions are absent or preserve the underlying shapes, boundaries, textures, and lane strokes of the visible road scene.\\
O06 / Negative & Glare, flare, reflection, or bright veil washes out visible road users, road-surface boundaries, or lane markings over consequential areas.\\
O06 / Scoring & 90-100: no consequential glare obstruction and underlying road evidence is fully preserved. 75-89: small or translucent bright interference with minor evidence loss. 50-74: one or more localized regions partially erase road evidence. 25-49: large or opaque glare removes major structures. 0-24: bright interference broadly prevents interpretation of the road scene.\\
\midrule

\multicolumn{2}{@{}l}{\textbf{MD61-Open: Remote sensing}}\\*
\multicolumn{2}{@{}p{\MDDefinitionWidth}@{}}{\textbf{O07}\quad \dimid{aerial\_\allowbreak{}segmentation\_\allowbreak{}evidence\_\allowbreak{}mos}}\\*
O07 / Definition & Evaluate the joint visibility of region interiors, object footprints, and boundaries in overhead or near-orthographic imagery. A higher score means that visible ground regions and structures retain coherent appearance, distinct adjacency, traceable outlines, and usable spatial sampling, while a lower score means that haze, cloud, shadow, compression, blur, mixed pixels, or sensor artifacts cause regions to merge, fragment, or disappear. Judge the complete visible footprint and protect small structures from being ignored by large uniform areas. Base the judgment entirely on visible region interiors, footprints, adjacency, outlines, and spatial detail.\\
O07 / Positive & Ground regions and visible structures have coherent interiors, separable appearance, traceable outlines, and sufficient spatial detail.\\
O07 / Negative & Ground regions or structures merge, fragment, disappear, or become poorly bounded because visible evidence is degraded.\\
O07 / Scoring & 90-100: nearly all visible regions and structures are clearly separable. 75-89: reliable with minor local ambiguity. 50-74: usable but repeated region or boundary difficulty. 25-49: major areas or many small structures are ambiguous. 0-24: spatial partition evidence is broadly absent.\\
\midrule
\multicolumn{2}{@{}p{\MDDefinitionWidth}@{}}{\textbf{O08}\quad \dimid{aerial\_\allowbreak{}small\_\allowbreak{}structure\_\allowbreak{}resolvability}}\\*
O08 / Definition & Evaluate whether the smallest visible man-made or natural structures in overhead imagery retain coherent footprints, edges, local contrast, and separation from surrounding texture. A higher score means that small structures remain distinct spatial entities, while a lower score means that they collapse into mixed pixels, aliasing, blur, compression blocks, or background texture. Judge the smallest recurring visible structure band rather than overall sharpness. Do not require knowing a structure's semantic class.\\
O08 / Positive & Small visible overhead structures retain coherent footprints, local contrast, and separable spatial extent.\\
O08 / Negative & Small overhead structures collapse into mixed pixels, blur, aliasing, compression blocks, or surrounding texture.\\
O08 / Scoring & 90-100: the smallest visible structures are consistently resolved. 75-89: minor uncertainty. 50-74: several are marginal. 25-49: most small structures are unresolved. 0-24: small-structure evidence is effectively absent.\\
\midrule
\multicolumn{2}{@{}p{\MDDefinitionWidth}@{}}{\textbf{O09}\quad \dimid{aerial\_\allowbreak{}region\_\allowbreak{}boundary\_\allowbreak{}clarity}}\\*
O09 / Definition & Evaluate the visibility and continuity of boundaries between adjacent ground regions and visible object footprints in overhead imagery. A higher score means that outlines remain spatially stable, locally contrasted, and traceable around corners and narrow sections, while a lower score means that boundaries soften, staircase, break, or merge because of blur, haze, shadow, compression, or mixed pixels. Judge boundary evidence only, not region identity or aesthetic neatness.\\
O09 / Positive & Adjacent aerial regions and object footprints have stable, locally distinct, and continuously traceable boundaries.\\
O09 / Negative & Aerial boundaries soften, break, staircase, or merge so that region extents become uncertain.\\
O09 / Scoring & 90-100: nearly all consequential boundaries are precise and continuous. 75-89: minor local uncertainty. 50-74: repeated weak or broken sections. 25-49: major outlines are difficult to follow. 0-24: region boundaries are broadly unrecoverable.\\
\midrule
\multicolumn{2}{@{}p{\MDDefinitionWidth}@{}}{\textbf{O10}\quad \dimid{road\_\allowbreak{}network\_\allowbreak{}traceability}}\\*
O10 / Definition & Evaluate whether every visible road-like linear surface in overhead imagery can be followed through segments, bends, intersections, crossings, and partial obstructions. A higher score means that road width, local contrast, continuity, and junction connections remain visually recoverable, while a lower score means that segments fade, merge with surroundings, break, or form ambiguous connections. Weight topology-critical gaps and junction ambiguity more than small edge roughness. If no road-like network is visible, mark the dimension not applicable.\\
O10 / Positive & Visible road-like segments remain distinct and continuous, and their bends, branches, crossings, and junction connections are traceable.\\
O10 / Negative & Road-like segments fade, merge, break, or form ambiguous junctions that prevent continuous visual tracing.\\
O10 / Scoring & 90-100: the visible network and junctions are almost completely traceable. 75-89: minor gaps or local ambiguity. 50-74: repeated gaps or uncertain connections. 25-49: major branches are disconnected or confused. 0-24: visible network structure is unrecoverable. Use 0 only as the score placeholder when not applicable.\\
\midrule
\multicolumn{2}{@{}p{\MDDefinitionWidth}@{}}{\textbf{O11}\quad \dimid{atmospheric\_\allowbreak{}ground\_\allowbreak{}evidence\_\allowbreak{}preservation}}\\*
O11 / Definition & Evaluate how well visible ground texture, region boundaries, and small structures survive atmospheric veil, haze, cloud, smoke, or broad low-frequency obscuration in overhead imagery. A higher score means that surface contrast and spatial evidence remain recoverable across the footprint, while a lower score means that the obscuring layer erases or homogenizes ground evidence. Weight severity and affected area. Do not penalize naturally low-contrast terrain when its local structures remain visible.\\
O11 / Positive & Ground textures, region boundaries, and small structures remain visible through minimal atmospheric or broad veiling interference.\\
O11 / Negative & Haze, cloud, smoke, or broad veil suppresses ground contrast and erases visible spatial structure over consequential areas.\\
O11 / Scoring & 90-100: ground evidence is almost entirely preserved. 75-89: mild localized veil. 50-74: repeated loss across visible regions. 25-49: large portions are obscured. 0-24: ground evidence is almost entirely concealed.\\
\midrule

\multicolumn{2}{@{}l}{\textbf{MD61-Open: Medical imaging}}\\*
\multicolumn{2}{@{}p{\MDDefinitionWidth}@{}}{\textbf{O12}\quad \dimid{medical\_\allowbreak{}structure\_\allowbreak{}evidence\_\allowbreak{}mos}}\\*
O12 / Definition & Evaluate the joint visibility of anatomical shape, tissue organization, local texture, boundaries, and intensity structure in a medical image. A higher score means that these visible structures are simultaneously coherent, resolved, and minimally obscured, while a lower score means that blur, noise, clipping, weak contrast, artifacts, or spatial distortion materially removes structural evidence. Judge only visible pixels and weight losses within the depicted anatomy more than empty borders or presentation background. Base the judgment entirely on visible anatomy, tissue organization, local texture, boundaries, and intensity structure.\\
O12 / Positive & Visible anatomy, tissue organization, local texture, boundaries, and intensity structure are jointly coherent and well preserved.\\
O12 / Negative & Visible medical structure is materially obscured, unresolved, clipped, distorted, or contaminated across consequential anatomical regions.\\
O12 / Scoring & 90-100: visible medical structure is exceptionally well preserved. 75-89: strong evidence with minor local limitations. 50-74: usable but visibly degraded. 25-49: substantial structural evidence is lost. 0-24: the depicted anatomy is broadly uninterpretable.\\
\midrule
\multicolumn{2}{@{}p{\MDDefinitionWidth}@{}}{\textbf{O13}\quad \dimid{anatomical\_\allowbreak{}boundary\_\allowbreak{}visibility}}\\*
O13 / Definition & Evaluate whether visible boundaries between anatomical structures, tissue layers, lesions-like regions, cavities, or specimen components remain locally distinct and spatially traceable. A higher score means that boundaries retain contrast, continuity, and stable position, while a lower score means that they blur, merge, fragment, or become hidden by noise, clipping, glare, or artifacts. Judge boundaries that are visibly present without deciding what they represent medically.\\
O13 / Positive & Visible anatomical and tissue boundaries retain local contrast, continuity, and traceable spatial extent.\\
O13 / Negative & Visible anatomical or tissue boundaries blur, merge, fragment, or disappear into adjacent structure.\\
O13 / Scoring & 90-100: nearly all visible boundaries are distinct and continuous. 75-89: minor local uncertainty. 50-74: several boundaries are weak or intermittent. 25-49: major boundaries are difficult to trace. 0-24: boundary evidence is broadly absent.\\
\midrule
\multicolumn{2}{@{}p{\MDDefinitionWidth}@{}}{\textbf{O14}\quad \dimid{tissue\_\allowbreak{}texture\_\allowbreak{}discriminability}}\\*
O14 / Definition & Evaluate whether visibly different tissue or specimen textures remain distinguishable from one another by local pattern, granularity, orientation, color, or intensity variation. A higher score means that texture families preserve separable internal statistics, while a lower score means that blur, noise, compression, oversmoothing, or contrast collapse makes different regions look alike. Judge texture distinction only where multiple visible textures are present; otherwise mark the dimension not applicable.\\
O14 / Positive & Visible tissue or specimen textures retain distinct local patterns, granularity, orientation, color, or intensity variation.\\
O14 / Negative & Different visible textures become confounded because their local patterns are blurred, noisy, oversmoothed, or contrast-collapsed.\\
O14 / Scoring & 90-100: visible texture families are readily distinguishable. 75-89: mostly distinct with minor overlap. 50-74: several regions are difficult to distinguish. 25-49: most textures are confounded. 0-24: visible texture distinction is lost. Use 0 only as the score placeholder when not applicable.\\
\midrule
\multicolumn{2}{@{}p{\MDDefinitionWidth}@{}}{\textbf{O15}\quad \dimid{medical\_\allowbreak{}microstructure\_\allowbreak{}preservation}}\\*
O15 / Definition & Evaluate whether the finest visible structures in the medical image retain separable edges, internal pattern, and spatial continuity at the displayed resolution. A higher score means that fine layers, vessels, fibers, cells, pores, nodules, or similarly small visible structures remain resolved, while a lower score means that they collapse through undersampling, blur, noise, compression, or oversmoothing. Judge the finest actually visible structure band and do not assume structures that cannot be seen.\\
O15 / Positive & The finest visible medical structures retain separable edges, internal pattern, and spatial continuity.\\
O15 / Negative & Fine visible medical structures collapse into blur, noise, compression texture, or oversmoothed regions.\\
O15 / Scoring & 90-100: fine visible structures are consistently resolved. 75-89: minor loss. 50-74: several fine structures are marginal. 25-49: most fine structure is unresolved. 0-24: visible microstructural evidence is absent.\\
\midrule
\multicolumn{2}{@{}p{\MDDefinitionWidth}@{}}{\textbf{O16}\quad \dimid{medical\_\allowbreak{}intensity\_\allowbreak{}structure\_\allowbreak{}separation}}\\*
O16 / Definition & Evaluate whether visible structures remain separated across the image's intensity or color range. A higher score means that dark, midtone, and bright regions retain internal variation and do not clip or compress into indistinguishable masses, while a lower score means that black crush, highlight saturation, weak contrast, color collapse, or uneven illumination merges visible structures. Judge structural separation rather than aesthetic contrast and ignore empty presentation borders.\\
O16 / Positive & Dark, midtone, bright, or differently colored medical structures retain internal variation and visible separation.\\
O16 / Negative & Clipping, compressed range, color collapse, or uneven illumination merges visible medical structures into indistinguishable regions.\\
O16 / Scoring & 90-100: intensity and color range preserve nearly all visible structure. 75-89: minor local compression. 50-74: several regions lose separation. 25-49: major structures merge or clip. 0-24: intensity structure is broadly unusable.\\
\midrule

\multicolumn{2}{@{}l}{\textbf{MD61-Open: Depth estimation}}\\*
\multicolumn{2}{@{}p{\MDDefinitionWidth}@{}}{\textbf{O17}\quad \dimid{monocular\_\allowbreak{}depth\_\allowbreak{}evidence\_\allowbreak{}mos}}\\*
O17 / Definition & Evaluate the joint visibility and consistency of depth-ordering evidence in a single image, including occlusion boundaries, perspective convergence, relative scale, surface gradients, texture changes, and contact relationships. A higher score means that near-far ordering and surface layout are visually coherent across the scene, while a lower score means that blur, clipping, darkness, glare, texture loss, reflection, transparency, or structural ambiguity removes or contradicts these cues. Judge depth ordering entirely from the listed geometric and appearance cues visible in the image.\\
O17 / Positive & Occlusion, perspective, relative scale, surface gradients, texture changes, and contact relationships provide coherent visible depth ordering.\\
O17 / Negative & Visible depth cues are erased, contradictory, or spatially ambiguous across consequential surfaces and boundaries.\\
O17 / Scoring & 90-100: depth ordering and surface layout are strongly supported. 75-89: mostly coherent with minor ambiguous regions. 50-74: usable but several surfaces lack stable cues. 25-49: major surfaces or orderings are ambiguous. 0-24: visible depth structure is broadly unrecoverable.\\
\midrule
\multicolumn{2}{@{}p{\MDDefinitionWidth}@{}}{\textbf{O18}\quad \dimid{occlusion\_\allowbreak{}boundary\_\allowbreak{}depth\_\allowbreak{}clarity}}\\*
O18 / Definition & Evaluate whether visible contours where one surface or object interrupts another provide clear near-far ordering. A higher score means that occluding edges are locally distinct, continuous, and consistently attached to the foreground surface, while a lower score means that blur, low contrast, transparency, glare, or texture confusion makes ownership and ordering ambiguous. Judge only visible overlap boundaries; do not use semantic assumptions about which object should be nearer.\\
O18 / Positive & Visible overlap boundaries are distinct, continuous, and provide consistent foreground-background ordering.\\
O18 / Negative & Overlap boundaries are blurred, broken, transparent, or locally confused so that edge ownership and depth ordering are ambiguous.\\
O18 / Scoring & 90-100: nearly all consequential occlusion boundaries give clear ordering. 75-89: minor local uncertainty. 50-74: several ambiguous boundaries. 25-49: major ordering edges are unclear. 0-24: occlusion-based ordering is broadly unavailable.\\
\midrule
\multicolumn{2}{@{}p{\MDDefinitionWidth}@{}}{\textbf{O19}\quad \dimid{perspective\_\allowbreak{}scale\_\allowbreak{}cue\_\allowbreak{}consistency}}\\*
O19 / Definition & Evaluate whether visible perspective convergence, repeated-pattern scaling, foreshortening, and relative-size changes form a consistent spatial progression. A higher score means that these geometric image cues agree and remain observable across the frame, while a lower score means that distortion, blur, crop, low detail, or contradictory structure weakens the progression. Judge only the relative geometric progression directly visible among structures in the image.\\
O19 / Positive & Perspective convergence, repeated-pattern scaling, foreshortening, and relative-size changes form a clear and consistent spatial progression.\\
O19 / Negative & Perspective or scale progression is weak, erased, distorted, or internally contradictory across visible structures.\\
O19 / Scoring & 90-100: geometric progression is strong and consistent. 75-89: mostly clear with minor local weakness. 50-74: partial or intermittent cues. 25-49: cues are weak or contradictory. 0-24: perspective and scale progression is absent or unusable.\\
\midrule
\multicolumn{2}{@{}p{\MDDefinitionWidth}@{}}{\textbf{O20}\quad \dimid{surface\_\allowbreak{}gradient\_\allowbreak{}depth\_\allowbreak{}observability}}\\*
O20 / Definition & Evaluate whether visible surfaces retain gradual shading, texture-density, focus, and orientation changes that reveal their shape and depth variation. A higher score means that gradients are smooth enough to follow yet locally detailed enough to distinguish plane changes, while a lower score means that clipping, flat illumination, blur, noise, or texturelessness erases surface variation. Judge visible surface evidence without assuming material identity or a light-source model.\\
O20 / Positive & Visible surfaces retain coherent shading, texture-density, focus, and orientation gradients that reveal shape variation.\\
O20 / Negative & Surface gradients are clipped, flattened, blurred, noisy, or textureless so that shape variation becomes ambiguous.\\
O20 / Scoring & 90-100: surface shape gradients are consistently observable. 75-89: minor local ambiguity. 50-74: several surfaces have weak gradients. 25-49: major surfaces appear spatially indeterminate. 0-24: surface-gradient evidence is broadly absent.\\
\midrule
\multicolumn{2}{@{}p{\MDDefinitionWidth}@{}}{\textbf{O21}\quad \dimid{localized\_\allowbreak{}highlight\_\allowbreak{}depth\_\allowbreak{}evidence\_\allowbreak{}preservation}}\\*
O21 / Definition & Evaluate whether localized bright, veiled, reflective, or clipped regions preserve visible evidence of surface shape and near-far ordering. A higher score means that contours, occlusion edges, texture gradients, and contact relationships remain readable within and around bright regions, while a lower score means that highlight saturation or veiling removes these cues and creates spatially ambiguous patches. Weight the opacity, area, and geometric importance of the affected visible regions. Judge only contours, gradients, contacts, and near-far relationships directly visible within and around the bright regions.\\
O21 / Positive & Localized bright or veiled regions preserve visible contours, surface gradients, contacts, and near-far ordering.\\
O21 / Negative & Highlight clipping or bright veil erases contours, surface gradients, contacts, or depth ordering over consequential regions.\\
O21 / Scoring & 90-100: bright regions do not remove consequential depth evidence. 75-89: minor localized cue loss. 50-74: several bright regions make surface layout partly ambiguous. 25-49: major contours or surfaces are washed out. 0-24: highlight interference broadly destroys visible depth structure.\\
\end{longtable}
}
\FloatBarrier

\FloatBarrier
\subsection{Similarity to Base Dimensions}

Table~\ref{tab:dimension_mapping} relates the 21 held-out dimensions to the most similar base dimensions by evaluation scope, visible evidence, and scoring direction. Composite criteria may correspond to multiple base dimensions. IDs follow Table~\ref{tab:ontology}.

{\normalsize\rmfamily
\renewcommand{\dimid}[1]{{\rmfamily #1}}
\setlength{\tabcolsep}{3pt}
\setlength{\LTpre}{6pt}
\setlength{\LTpost}{6pt}
\renewcommand{\arraystretch}{1.0}
\setlength{\LTcapwidth}{\linewidth}
\begin{longtable}{@{}>{\raggedright\arraybackslash}p{0.43\linewidth}>{\raggedright\arraybackslash}p{0.17\linewidth}>{\raggedright\arraybackslash}p{\dimexpr0.40\linewidth-4\tabcolsep\relax}@{}}
\caption{Semantic correspondence between held-out and similar base dimensions.}\label{tab:dimension_mapping}\\
\toprule
Held-out dimension & Similar base IDs & Evaluation focus\\
\midrule
\endfirsthead
\multicolumn{3}{l}{Table~\thetable\ (continued)}\\
\toprule
Held-out dimension & Similar base IDs & Evaluation focus\\
\midrule
\endhead
\midrule
\multicolumn{3}{r}{Continued on next page}\\
\endfoot
\bottomrule
\endlastfoot
\textbf{O01}\quad \dimid{driving\_\allowbreak{}perception\_\allowbreak{}evidence\_\allowbreak{}mos} & B29, B17, B39 & Joint road-scene evidence.\\
\textbf{O02}\quad \dimid{road\_\allowbreak{}user\_\allowbreak{}instance\_\allowbreak{}resolvability} & B17, B12, B24 & Road-user scope and instance separation.\\
\textbf{O03}\quad \dimid{drivable\_\allowbreak{}surface\_\allowbreak{}boundary\_\allowbreak{}clarity} & B29, B28, B06 & Road-surface extent and boundaries.\\
\textbf{O04}\quad \dimid{lane\_\allowbreak{}marking\_\allowbreak{}traceability} & B39, B29 & Lane-specific thin-line tracing.\\
\textbf{O05}\quad \dimid{road\_\allowbreak{}scene\_\allowbreak{}exposure\_\allowbreak{}evidence\_\allowbreak{}preservation} & B07, B11, B21 & Exposure-related structural evidence.\\
\textbf{O06}\quad \dimid{localized\_\allowbreak{}road\_\allowbreak{}glare\_\allowbreak{}nonobstruction} & B21, B29 & Localized glare over road evidence.\\
\textbf{O07}\quad \dimid{aerial\_\allowbreak{}segmentation\_\allowbreak{}evidence\_\allowbreak{}mos} & B28, B06, B24, B03 & Joint aerial region and boundary evidence.\\
\textbf{O08}\quad \dimid{aerial\_\allowbreak{}small\_\allowbreak{}structure\_\allowbreak{}resolvability} & B24, B15, B26 & Smallest visible aerial structures.\\
\textbf{O09}\quad \dimid{aerial\_\allowbreak{}region\_\allowbreak{}boundary\_\allowbreak{}clarity} & B06, B28 & Aerial boundaries and footprint outlines.\\
\textbf{O10}\quad \dimid{road\_\allowbreak{}network\_\allowbreak{}traceability} & B32, B39 & Road-network connectivity and junctions.\\
\textbf{O11}\quad \dimid{atmospheric\_\allowbreak{}ground\_\allowbreak{}evidence\_\allowbreak{}preservation} & B03, B18 & Ground evidence under atmospheric obscuration.\\
\textbf{O12}\quad \dimid{medical\_\allowbreak{}structure\_\allowbreak{}evidence\_\allowbreak{}mos} & B02, B23, B11 & Joint anatomical and tissue evidence.\\
\textbf{O13}\quad \dimid{anatomical\_\allowbreak{}boundary\_\allowbreak{}visibility} & B02, B06 & Visible anatomical and tissue boundaries.\\
\textbf{O14}\quad \dimid{tissue\_\allowbreak{}texture\_\allowbreak{}discriminability} & B22, B23, B28 & Separation between tissue textures.\\
\textbf{O15}\quad \dimid{medical\_\allowbreak{}microstructure\_\allowbreak{}preservation} & B23, B15, B39 & Finest visible medical structures.\\
\textbf{O16}\quad \dimid{medical\_\allowbreak{}intensity\_\allowbreak{}structure\_\allowbreak{}separation} & B11, B07, B28 & Medical structure across intensity and color ranges.\\
\textbf{O17}\quad \dimid{monocular\_\allowbreak{}depth\_\allowbreak{}evidence\_\allowbreak{}mos} & B14, B33, B30 & Joint monocular depth cues.\\
\textbf{O18}\quad \dimid{occlusion\_\allowbreak{}boundary\_\allowbreak{}depth\_\allowbreak{}clarity} & B14, B06, B30 & Occlusion ordering and edge ownership.\\
\textbf{O19}\quad \dimid{perspective\_\allowbreak{}scale\_\allowbreak{}cue\_\allowbreak{}consistency} & B14, B33 & Perspective and scale progression.\\
\textbf{O20}\quad \dimid{surface\_\allowbreak{}gradient\_\allowbreak{}depth\_\allowbreak{}observability} & B14, B22, B15 & Surface gradients supporting depth.\\
\textbf{O21}\quad \dimid{localized\_\allowbreak{}highlight\_\allowbreak{}depth\_\allowbreak{}evidence\_\allowbreak{}preservation} & B21, B14 & Depth cues within and around bright regions.\\
\end{longtable}
}
\FloatBarrier

\end{document}